%% file: paper.tex
\documentclass{article}
\usepackage{iclr2027_conference,times}

\usepackage{amsmath,amssymb,amsthm}
\usepackage{thm-restate}
\usepackage{algorithm}
\usepackage[noend]{algpseudocode}
\usepackage{booktabs}
\usepackage{array}
\usepackage{float}
\usepackage{wrapfig}
\usepackage{enumitem}
\setlist[itemize]{itemsep=2pt, parsep=0pt, topsep=3pt, partopsep=0pt, leftmargin=1.5em}
\usepackage[font=small]{caption}
\usepackage{xcolor}
\usepackage{tikz}
\usetikzlibrary{arrows.meta,positioning,calc,backgrounds,fit}
\usepackage{pgfplots}
\pgfplotsset{compat=1.18}
\usepgfplotslibrary{groupplots,fillbetween}
\pgfplotsset{discard if not/.style 2 args={x filter/.append code={%
\edef\tempa{\thisrow{#1}}\edef\tempb{#2}\ifx\tempa\tempb\else\fi}}}
\usepackage{titletoc}
\usepackage{hyperref}
\definecolor{linkink}{rgb}{0,0.08,0.45}
\hypersetup{colorlinks=true, linkcolor=linkink, citecolor=linkink, urlcolor=linkink}

\newtheorem{proposition}{Proposition}
\newtheorem{corollary}[proposition]{Corollary}
\newtheorem{theorem}[proposition]{Theorem}

\definecolor{vfill}{HTML}{CFE7FF}
\definecolor{efill}{HTML}{FFD6C2}
\definecolor{editfill}{HTML}{FFF3B0}
\definecolor{positive}{HTML}{1A7F37}
\definecolor{negative}{HTML}{C43838}
\definecolor{walkfill}{HTML}{E4D4F4}
\definecolor{walkink}{HTML}{6A3D9A}
\definecolor{attrfill}{HTML}{E2E2E2}
\tikzset{
  every picture/.style={font=\small,line cap=round,line join=round},
  edge/.style={draw=black,line width=0.8pt},
  positive edge/.style={draw=positive,line width=1.2pt},
  negative edge/.style={draw=negative,line width=1.2pt,dashed},
  walk edge/.style={draw=walkink,line width=1.2pt},
  vertex/.style={circle,edge,fill=vfill,minimum size=5.5mm,inner sep=1pt},
  edge vertex/.style={rectangle,edge,fill=efill,minimum width=5.5mm,minimum height=5mm,inner sep=1pt},
  query vertex/.style={vertex,fill=editfill},
  query edge vertex/.style={edge vertex,fill=editfill,draw=positive,line width=1.2pt},
}

\title{Links Are Tokens as Nodes Are:\\Incidence-Graph Transformers with Editable Walk Encodings for Link Prediction}
\newcommand{\seeds}[2]{\ensuremath{\{#1,\ifnum\numexpr#2-#1\relax>1 \ldots,\fi #2\}}}  %
\newcommand{\keywords}[1]{}
\newcommand{\tldr}[1]{}
\keywords{
  graph representation learning, link prediction, graph transformers, positional encodings,
  random-walk positional encodings, structural encodings, incidence graph, edge tokens, low-rank updates, data leakage
}
\tldr{
  Random-walk encodings on the incidence graph make every edge, the query link included,
  a token as vertices are, exact per query by a rank-two edit of once-per-graph tables;
  a plain transformer over them leads ogbl-ppa at under 5M parameters.
}

\author{Chih-chan Tien \& Rick Stevens \\
Department of Computer Science, University of Chicago, Chicago, IL, USA \\
Argonne National Laboratory, Lemont, IL, USA \\
\texttt{cctien@uchicago.edu}, \texttt{stevens@cs.uchicago.edu}
}

\iclrfinalcopy

\begin{document}

\maketitle
\lhead{Accepted at ICLR 2027}

\begin{abstract}
  \input{sections/abstract}
\end{abstract}

\input{figures/method_overview}  %
\input{sections/introduction}
\input{sections/background}
\input{figures/directed_incidence}
\input{sections/incidence_rwpe}
\input{sections/editable_rwpe}
\input{figures/incidence_ball}
\input{sections/vephormer}
\input{sections/experiments}
\input{sections/related_work}
\input{sections/conclusion}
\input{sections/statements}

\bibliography{references}
\bibliographystyle{iclr2027_conference}

\clearpage
\titlecontents{section}[1.5em]{\addvspace{0.35em}\bfseries}{\contentslabel{1.5em}}{}{\hfill\contentspage}
\titlecontents{part}[0pt]{\addvspace{0.8em}\scshape\bfseries}{}{}{\hfill\contentspage}[\addvspace{0.2em}]
\newcommand{\appendixpart}[1]{%
  \addcontentsline{toc}{part}{#1}%
  \noindent{\Large\scshape #1}\par\vspace{0.6\baselineskip}%
}
\appendix
\raggedbottom
\startcontents[appendix]
\section*{Contents of the appendix}
{\setlength{\parskip}{0pt}%
\printcontents[appendix]{}{-1}{\setcounter{tocdepth}{2}}}
\clearpage
\appendixpart{Theory}
\input{sections/appendix_incidence_walk}
\input{sections/appendix_heuristics_from_encodings}
\input{sections/appendix_transformer_computes_heuristics}
\input{sections/appendix_depth_three_separates}
\input{sections/appendix_shortcut}

\input{sections/appendix_gcn}
\input{sections/appendix_rank_two_correction}
\input{sections/appendix_walk_polynomials}
\input{sections/appendix_query_tokens}
\clearpage
\appendixpart{Experiments}
\input{sections/appendix_datasets_and_protocols}
\input{sections/appendix_main_results}

\input{sections/appendix_graph_dropout}
\input{sections/appendix_compared_methods}

\input{sections/appendix_heterophilic_graphs}

\input{sections/appendix_ablations}
\input{sections/appendix_probe}
\input{sections/appendix_size_and_cost}
\input{sections/appendix_architecture}
\clearpage
\appendixpart{Further related work}
\input{sections/appendix_earlier_walk_heuristics}

\end{document}

%% file: sections/abstract.tex
Random-walk positional encodings (RWPE) are widely used in graph transformers for vertex and graph tasks, but not yet for link prediction.
Two gaps have kept them out.
First, a link predictor scores a candidate edge, so it needs a positional encoding for that edge.
But RWPE are defined on the vertices, not the edges.
Second, the walk probabilities around a pair of vertices depend on whether the pair itself is an edge of the graph.
Thus, encodings on the given graph reveal whether the query edge is present.
A model trained on them can learn this shortcut and fail to generalize.
Yet recomputing the encodings for every query becomes prohibitively expensive on large graphs.
We close both gaps with incidence RWPE and editable RWPE, respectively.
On the directed incidence graph, we define RWPE for vertex and edge tokens, which coincide with the original RWPE at the vertices and extend them to the edges, all computed from the original graph's walk matrix alone.
We prove that the degree-weighted common-neighbor heuristics are closed-form functions of incidence RWPE.
To close the second gap, we observe that adding the query edge changes the walk matrix only by a rank-two term.
We derive a closed-form correction that turns encodings computed once per graph into exact encodings on the graph with the query edge added, at a cost per token quadratic in the walk depth and independent of the graph's size.
With both, edges become tokens alongside vertices, and a standard transformer, with no message passing or vertex identifiers, scores the query edge's token.
With fewer than five million parameters, the resulting model, Vephormer, exceeds every published result on ogbl-ppa.
Among graph transformers, it comes first on five of six benchmarks and matches the best otherwise.
Ablations show that both contributions matter.
And interleaving message passing with self-attention adds little over attention alone.

%% file: figures/method_overview.tex
\begin{wrapfigure}{r}{0.5\textwidth}
  \vspace{-4.0\baselineskip}
  \centering
  \begin{tikzpicture}[x=1cm,y=0.76cm,
      small vertex/.style={vertex,minimum size=4.2mm,font=\scriptsize},
      small query vertex/.style={query vertex,minimum size=4.2mm,font=\scriptsize},
      small edge vertex/.style={edge vertex,minimum width=3.2mm,minimum height=2.6mm},
      stage/.style={draw=walkink,fill=walkfill,rounded corners=2pt,font=\scriptsize,align=center,
      minimum height=7.5mm,inner sep=2pt},
      flow/.style={-{Stealth[length=1.6mm]},black!70,line width=0.6pt},
      panel/.style={font=\scriptsize,anchor=north,align=center},
    ]
    \node[small query vertex] (u) at (0.25,0) {$u$};
    \node[small query vertex] (v) at (2.25,0) {$v$};
    \node[small vertex] (c) at (0.95,1.05) {$c$};
    \node[small vertex] (w) at (2.25,1.05) {$p$};
    \draw[edge] (u)--(c)--(v)--(w) (c)--(w);
    \draw[negative edge] (u)--(v);
    \node[panel] at (1.25,-0.3) {graph $G$, query $(u, v)$};
    \begin{scope}[xshift=3.15cm]
      \node[small query vertex] (iu) at (0.25,0) {$u$};
      \node[small query vertex] (iv) at (2.25,0) {$v$};
      \node[small vertex] (ic) at (0.95,1.05) {$c$};
      \node[small vertex] (iw) at (2.25,1.05) {$p$};
      \foreach \a/\b in {iu/ic,ic/iv,iv/iw,ic/iw} {
        \node[small edge vertex] (e\a\b) at ($(\a)!0.5!(\b)$) {};
        \draw[edge] (\a)--(e\a\b)--(\b);
      }
      \node[query edge vertex,minimum width=3.6mm,minimum height=3mm] (euv) at (1.25,0) {};
      \draw[edge,draw=positive] (iu)--(euv)--(iv);
      \node[panel] (ilabel) at (1.25,-0.3) {incidence graph of $G^{+}$};
    \end{scope}
    \draw[flow] (2.65,0.55) -- (3.1,0.55);
    \node[stage] (tables) at (0.75,-1.55) {walk encodings\\on $G$};
    \node[circle,draw=positive,fill=editfill,inner sep=0.6pt,font=\footnotesize,text=positive] (plus) at (2.3,-1.55) {$+$};
    \node[stage] (exact) at (3.85,-1.55) {tokens encoded\\on $G^{+}$};
    \node[draw=black,fill=white,rounded corners=2pt,font=\scriptsize,align=center,minimum height=7.5mm,
    inner sep=2pt] (model) at (5.75,-1.55) {Transformer};
    \node[stage,fill=editfill,draw=positive,minimum height=6mm] (corr) at (2.3,-2.6) {rank-two correction\\for adding $e_{uv}$};
    \draw[flow] (tables) -- (plus);
    \draw[flow] (plus) -- (exact);
    \draw[flow,draw=positive] (corr) -- (plus);
    \draw[flow] (exact) -- (model);
    \draw[flow] ([yshift=-1pt]exact.north |- ilabel.south) -- (exact.north);
    \draw[-{Stealth[length=1.6mm]},positive,line width=1pt] (model.south) -- ++(0,-0.3)
    node[anchor=north,font=\scriptsize,text=positive,inner sep=1pt] {score of $(u, v)$};
  \end{tikzpicture}
  \caption{Vephormer on one query.
    $G^{+}$ is $G$ with the query edge added if it is absent from $G$.
    Both the vertices and edges of $G^{+}$ in the neighborhood of the query are the transformer's tokens.
    Their walk encodings are computed once on $G$ and corrected for each query onto $G^{+}$ by a rank-two term, at a cost independent of the graph's size.}
  \label{fig:overview}
  \vspace{-0.5\baselineskip}  %
\end{wrapfigure}
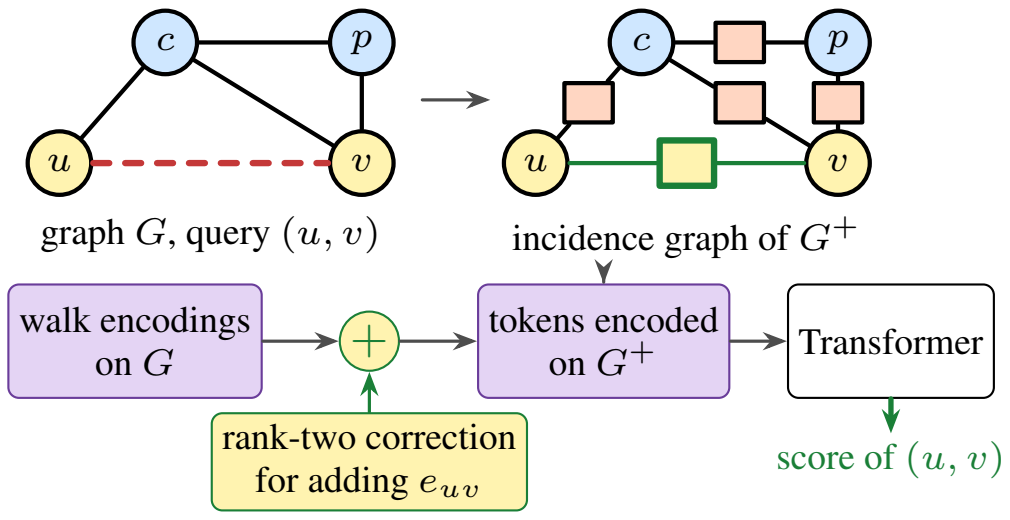

%% file: sections/introduction.tex
\section{Introduction}
Random-walk positional encodings (RWPE) are widely used in graph transformers for vertex and graph tasks \citep{graphgps2022,mueller2024attending,black2024comparing}.
RWPE consist of the diagonal entries of successive walk matrices, which give each vertex the probabilities that a random walk from it returns after each number of steps up to a chosen depth \citep{rwpe,graphgps2022}.
Yet link prediction has not adopted them.
A link predictor decides whether a query pair of vertices should be joined by an edge, the query edge, and the structure around the pair is often its strongest evidence.
Some predictors that had led the benchmarks read this structure through hand-designed heuristics, such as common-neighbor counts, or through labeled subgraphs around the pair (Section~\ref{sec:related}).
RWPE supply this structure, since they contain the heuristics (Section~\ref{sec:contain}), but two gaps keep them out.

\paragraph{Gap 1: edges have no encoding.}
A link predictor must locate the candidate edge it scores.
A message-passing model locates it through the embeddings of its endpoints, which the graph's structure shapes.
By contrast, a graph transformer locates each token only through its positional encoding, so it needs one for the edge.
But RWPE are defined on the vertices, so they do not directly provide encodings for edges.
Indeed, LPFormer concludes that random-walk encodings ``are only designed for use on the node-level and are unable to be used for link-level tasks'' \citep{lpformer2024}.

\paragraph{Incidence RWPE gives every edge an encoding from the vertices' walks.}
We close Gap 1 with incidence RWPE, which takes RWPE on the incidence graph of the given graph $G = (V, E)$, also known as its Levi graph.
The incidence graph of $G$ has the vertex set $V \sqcup E$, as it subdivides each edge of $G$ by a vertex adjacent to both of the edge's endpoints (Figure~\ref{fig:overview}).
On a directed form of it, two steps of the walk reproduce one step of the walk on $G$ (Section~\ref{sec:walk}, Figure~\ref{fig:directed}).
As a result, a vertex keeps exactly the RWPE the literature already uses.
And an edge gets a return probability of its own, a walk of $G$ between its two endpoints, which the walks that encode the vertices already give.
Thus, all vertices and edges around the query, including the query edge, can be tokens of a transformer.

\paragraph{The encodings contain the heuristics, and more.}
Many of the leading predictors build on simple heuristics that count the pair's common neighbors, such as common neighbors (CN), Adamic--Adar (AA), and resource allocation (RA), which predict links well on their own \citep{libennowell2007,adamicadar2003,zhou2009local} (Appendix~\ref{app:heuristic-defs}).
All three are degree-weighted common-neighbor heuristics, and every such heuristic is a closed-form function of the tokens' encodings (Section~\ref{sec:contain}).
Yet we show that the encodings hold more than these heuristics, since the query edge's return at depth 3 separates queries that no such score can tell apart (Proposition~\ref{prop:strict}).

\paragraph{Gap 2: encodings reveal the query edge.}
The walk probabilities around a pair of vertices depend on whether or not the pair is an edge of the graph.
Thus, encodings on the given graph can reveal whether the query edge is present.
A model trained on them can learn this shortcut and therefore fail to generalize to candidate edges absent from the training graph (Appendix~\ref{sec:leak}).
To avoid it, each query's encodings must be read with the query edge in one fixed state, for instance on $G^{+}$, the given graph with the query edge added.
But $G^{+}$ is a different graph for every query, and recomputing the encodings on each becomes prohibitively expensive on large graphs.
Existing methods recompute them for each extracted subgraph or for each fold of the training links \citep{walkpool2022,pmlr-v198-dong22a,peg2022}.

\paragraph{Editable RWPE is exact and efficient.}
We close Gap 2 with editable RWPE, which reads every token's encodings on $G^{+}$.
A training positive, whose edge $G$ already has, and a held-out pair, whose edge it lacks, are then encoded alike.
We observe that adding the query edge changes the walk matrix only by a rank-two term.
From this edit we derive a closed-form correction that carries every encoding from $G$ onto $G^{+}$ without recomputing it (Proposition~\ref{prop:correction}).
The walks thus fall from one per token of every query to one per vertex of $G$, from billions to about 576,000 on ogbl-ppa, and each token adds only a few arithmetic operations (Corollary~\ref{cor:cost}).
There the encodings of a training run's 68 million query pairs take 11 minutes in total, less than one 20-minute epoch (Appendix~\ref{app:efficiency}).

\paragraph{Structure enters only at the input.}
With these encodings, a standard transformer, with no message passing, topological attention mask, or vertex identifiers, reads the tokens around a query and scores the query edge's token (Figures~\ref{fig:overview} and~\ref{fig:ball}c).
Like SEAL and PENCIL, it reads each query's own neighborhood \citep{zhang2018link,pencil2026}, and editable RWPE complements that local reading with the whole graph's walks, which the neighborhood alone does not hold.
We call the model Vephormer, for Vertex-Edge Graph Transformer.
Our contributions are the following:
\begin{itemize}
  \item We define incidence RWPE, which encodes vertex and edge tokens alike by one walk on the incidence graph (Section~\ref{sec:method}).
    We prove that its encodings contain the degree-weighted common-neighbor heuristics, and trained probes recover the heuristics from the encodings (Section~\ref{sec:method} and Appendix~\ref{app:probe}).
  \item We derive editable RWPE, a rank-two correction that carries walks computed once on $G$ exactly onto each query's $G^{+}$ (Section~\ref{sec:canonical}).
    Its arithmetic per token is quadratic in the walk depth and independent of the graph's size.
  \item We build Vephormer, a standard transformer over these tokens (Section~\ref{sec:vephormer}).
    With fewer than five million parameters, it exceeds every published result on ogbl-ppa.
    Among graph transformers it is first on five of six benchmarks and matches the best otherwise, and across all methods it ranks first or second on every benchmark (Section~\ref{sec:results}).
  \item We show by ablation that each contribution helps, since edge tokens improve on vertex tokens alone, and walks on the whole graph improve on walks on each query's subgraph (Section~\ref{sec:buy}).
    Adding message passing after every block changes the scores little.
\end{itemize}

%% file: sections/background.tex
\section{Background and notation}
\label{sec:background}

A simple undirected graph $G = (V, E)$ has $n$ vertices and $m$ edges, adjacency matrix $A$, neighborhoods $N(x)$, degrees $d_x = |N(x)|$, and degree matrix $D$.
Its random-walk operator is $P = D^{-1} A$, with $D^{-1}_{xx}=0$ at isolated vertices, so that $(P^k)_{xy}$ is the probability that a $k$-step walk from $x$ is at $y$.
The operator is reversible with respect to the degrees, which means $d_x (P^k)_{xy} = d_y (P^k)_{yx}$.
The random-walk positional encoding of a vertex is the sequence of its returns, $((P^k)_{xx})_{k}$ \citep{rwpe}.
The relative encoding of a pair is the sequence of its walk probabilities, $((P^k)_{xy})_{k}$ \citep{pmlr-v202-ma23c}.

The incidence graph $\mathcal{L}(G)$, also called the Levi graph, has vertex set $V \sqcup E$ and joins a vertex $x$ to an edge $e$ when $x \in e$.

A query is a pair $(u, v)$ of distinct vertices, scored as a candidate edge, the query edge $e_{uv}$.
We write $G^{-}$ and $G^{+}$ for $G$ without and with the query edge, and $d^{+}$ and $P^{+}$ for the degrees and the walk operator of $G^{+}$.
A query's tokens are vertices and edges of $G^{+}$ around the query edge, the query edge among them, and Section~\ref{sec:tokens} says which.
The \emph{query tokens} are $u$, $v$, and the query edge $e_{uv}$, whose own token is the \emph{query-edge token}.
Every other token is a \emph{context token}.

%% file: figures/directed_incidence.tex
\begin{figure}[t]
  \centering
  \begin{tikzpicture}[x=1cm,y=1cm,
      arc/.style={edge vertex,minimum width=8mm,minimum height=4.0mm,font=\scriptsize},
      hop/.style={edge,-{Stealth[length=1.8mm]}},
    wt/.style={font=\scriptsize,fill=white,inner sep=1pt}]
    \begin{scope}
      \node[vertex] (a) at (0,0) {$a$};
      \node[vertex] (b) at (0.95,0) {$b$};
      \node[vertex] (c) at (1.9,0) {$c$};
      \draw[edge] (a)--(b)--(c);
      \node[font=\footnotesize,anchor=west] at (2.35,0)
      {$P =
        \begin{pmatrix} 0 & 1 & 0 \\ \tfrac12 & 0 & \tfrac12 \\ 0 & 1 & 0
      \end{pmatrix}$};
      \node[font=\small,anchor=north] at (2.1,-0.62) {(a) $G$ and its walk operator $P$};
    \end{scope}
    \begin{scope}[xshift=5.7cm]
      \node[vertex] (a) at (0,0) {$a$};
      \node[vertex] (b) at (3.4,0) {$b$};
      \node[vertex] (c) at (6.8,0) {$c$};
      \node[arc] (ab) at (1.7,0.36) {$a \to b$};
      \node[arc] (ba) at (1.7,-0.36) {$b \to a$};
      \node[arc] (bc) at (5.1,0.36) {$b \to c$};
      \node[arc] (cb) at (5.1,-0.36) {$c \to b$};
      \draw[hop] (a) -- (ab) node[wt,midway] {$1$};
      \draw[hop] (ab) -- (b) node[wt,midway] {$1$};
      \draw[hop] (b) -- (ba) node[wt,midway] {$\tfrac12$};
      \draw[hop] (ba) -- (a) node[wt,midway] {$1$};
      \draw[hop] (b) -- (bc) node[wt,midway] {$\tfrac12$};
      \draw[hop] (bc) -- (c) node[wt,midway] {$1$};
      \draw[hop] (c) -- (cb) node[wt,midway] {$1$};
      \draw[hop] (cb) -- (b) node[wt,midway] {$1$};
      \node[font=\small,anchor=north] at (3.4,-0.62) {(b) its directed incidence graph,
      with the transition probabilities of $\vec{M}$};
    \end{scope}
  \end{tikzpicture}
  \captionsetup{skip=3pt}
  \caption{The directed incidence walk on a path graph, where each edge of $G$ expands into two arcs.
  Proposition~\ref{prop:incidence} gives every walk probability on the directed incidence graph in terms of $P$.}
  \label{fig:directed}
  \vspace{-0.5\baselineskip}
\end{figure}
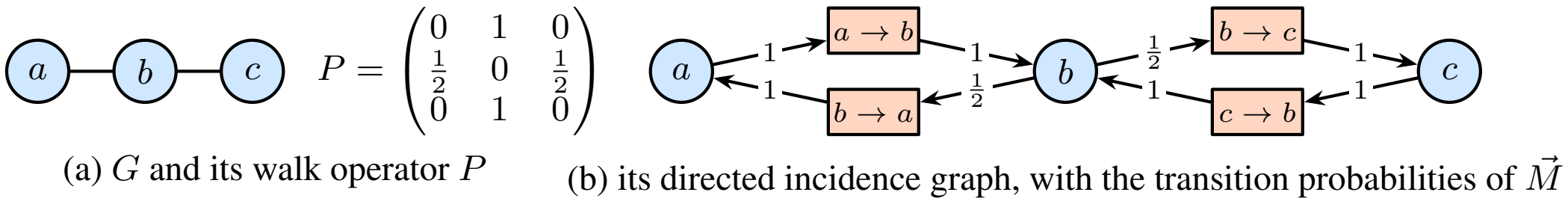

%% file: sections/incidence_rwpe.tex
\section{Incidence RWPE: one walk for vertices and edges}
\label{sec:method}

A vertex has a positional encoding, its RWPE \citep{rwpe}, but an edge has none, because a walk on $G$ is a sequence of vertices.
On the incidence graph, however, an edge is a state of the walk, so it has a return probability and probabilities of reaching the endpoints, as a vertex does.

\subsection{Two directed steps are one step of \texorpdfstring{$P$}{P}}
\label{sec:walk}

Read at the vertices, a walk on the undirected incidence graph does not reproduce the walk on $G$.
This is because an edge does not record which endpoint the walk entered it from, so the walk leaves it to either endpoint with probability $1/2$, and half the time it steps back to where it started.
Two of its steps are therefore the lazy walk $(I + P)/2$, not one step of $P$ (Appendix~\ref{app:incidence}).
The directed incidence graph removes the step back by giving each edge a direction of travel.
It replaces each edge $\{a, b\}$ by two arcs, $(a \to b)$ and $(b \to a)$, each a vertex of its own, and the arc $(a \to b)$ leads from its tail $a$ to its head $b$.
A walk at a vertex moves to one of its outgoing arcs uniformly at random, and a walk at an arc moves on to its head (Figure~\ref{fig:directed}).
On the state space $V \sqcup \vec{E}$ of vertices and arcs, the operator is
\begin{equation}
  \vec{M} =
  \begin{pmatrix} 0 & D^{-1} T \\ H^{\top} & 0
  \end{pmatrix},
  \qquad
  T_{a, (a \to b)} = H_{b, (a \to b)} = 1,
  \label{eq:directed}
\end{equation}
where $T$ and $H$ are the $n \times 2m$ tail and head incidence matrices of the arcs and every other entry is zero.
Two steps from a vertex $a$ pass through an arc $(a \to b)$, chosen with probability $1 / d_a$, and land on $b$, which is exactly one step of $P$.
Likewise, two steps from an arc move to its head and then onto one of the head's outgoing arcs, the same step of $P$ read at the arcs.
Proposition~\ref{prop:incidence} extends this to every depth.

\begin{restatable}[The incidence walk is the walk on $G$]{proposition}{propincidence}
  \label{prop:incidence}
  For vertices $x, y$, arcs $(a \to b)$ and $(a' \to b')$, and $k \ge 0$,
  \begin{equation}
    \begin{aligned}
      (\vec{M}^{2k})_{xy} &= (P^{k})_{xy}, &\qquad
      (\vec{M}^{2k+1})_{x, (a' \to b')} &= \frac{(P^{k})_{xa'}}{d_{a'}}, \\
      (\vec{M}^{2k+1})_{(a \to b), y} &= (P^{k})_{by}, &\qquad
      (\vec{M}^{2k+2})_{(a \to b), (a' \to b')} &= \frac{(P^{k})_{ba'}}{d_{a'}}.
    \end{aligned}
    \label{eq:incidence-entries}
  \end{equation}
\end{restatable}
In words, a walk leaves an arc from its head and enters an arc at its tail, paying a factor $1 / d$ there (proof in Appendix~\ref{app:incidence}).
Every entry on the right is an entry of a power of $P$.
Therefore, the incidence walk need not be run, because the powers of $P$ that encode the vertices encode the arcs too.

\paragraph{Orienting loses nothing and gains three things.}
Directing the edges loses no information, since the lazy powers of $\tilde{P} = (I + P)/2$ are binomial mixtures of the plain powers of $P$.
First, a vertex token carries exactly the encoding of \citet{rwpe}, so the model without its edge tokens is the standard RWPE model rather than a variant of it.
Second, an edge's return is a walk between its endpoints alone, whereas the undirected return adds a term in the endpoints' own returns (Appendix~\ref{app:incidence}).
Third, each coordinate is a walk of one length, so the formulas of Section~\ref{sec:contain} read single coordinates rather than binomial mixtures of them.

\subsection{Every encoding is an entry of a power of \texorpdfstring{$P$}{P}}
\label{sec:cells}

A token's encoding has two kinds of coordinate, both read from its row of Equation~\eqref{eq:incidence-entries} over a window of depths $k$.
The first is its return probability $r_k(\tau)$, the probability that the walk is back at the token $\tau$.
The second is its relative walk probability $\rho_k(\tau, t)$ to each endpoint $t$ of the query, the probability that the walk is at $t$ after $k$ steps of $P$.
We call them the token's return and its relative encoding for short.
The returns, which are the literature's RWPE at a vertex and its counterpart at an edge, form incidence RWPE.
An edge's two arcs have the same return, and their relative encodings are averaged.
Throughout, $(u, v)$ is the query, $t \in \{u, v\}$ is one of its endpoints, $\bar{t}$ is the other, and $[\cdot]$ is the indicator of a condition.

\begin{corollary}[The encodings of vertices and edges]
  \label{cor:cells}
  \begin{enumerate}[label=(\roman*),nosep,leftmargin=*]

    \item A vertex $x$ has
      \begin{equation*}
        r_k(x) = (\vec{M}^{2k})_{xx} = (P^{k})_{xx},
        \qquad
        \rho_k(x, t) = (\vec{M}^{2k})_{xt} = (P^{k})_{xt},
      \end{equation*}
      the return being standard RWPE.
    \item An edge $e = \{a, b\}$ has
      \begin{align*}
        r_k(e) &= (\vec{M}^{2k+2})_{(a \to b), (a \to b)} = \frac{(P^{k})_{ba}}{d_a} = \frac{(P^{k})_{ab}}{d_b}, \\
        \rho_k(e, t) &= \tfrac{1}{2}\big((\vec{M}^{2k+1})_{(a \to b), t} + (\vec{M}^{2k+1})_{(b \to a), t}\big)
        = \tfrac{1}{2}\big((P^{k})_{at} + (P^{k})_{bt}\big),
      \end{align*}
      the return being the same in either orientation, since $d_a (P^{k})_{ab} = d_b (P^{k})_{ba}$.
  \end{enumerate}
\end{corollary}

An edge's return is a walk of $G$ between its endpoints, divided by a degree.
At $k = 1$ it is $1 / (d_a d_b)$, at $k = 2$ it is $\mathrm{RA}(a, b) / (d_a d_b)$, and at $k = 3$ it also weighs the three-step paths between the endpoints.
The relative walk probabilities extend the landing probabilities of distance encoding \citep{distance-encoding} to edges as well.
The first depth at which one of them is nonzero is the distance to that endpoint in the graph the walk is read on, measured from an edge's nearer end.
A token's input is its returns over one window of depths and its two relative sequences over another (Appendix~\ref{app:runs}).
The two relative sequences are ordered lexicographically, the larger first, so the input does not change when $u$ and $v$ are swapped (Appendix~\ref{app:heuristic-proofs}).

\subsection{The encodings hold the heuristics, and more}
\label{sec:contain}

Every probability below is on $G^{+}$, with degrees $d^{+}$ and operator $P^{+}$ (Section~\ref{sec:background}), for the reason Section~\ref{sec:canonical} gives.
Since the query edge changes only the degrees of $u$ and $v$, a common neighbor's degree $d_c$ is the same on $G$ and on $G^{+}$.
Let $N_{uv} = N(u) \cap N(v)$ and $h_f(u, v) = \sum_{c \in N_{uv}} f(d_c)$.
The weight $f(d) = 1$ gives the common-neighbor count (CN), $f(d) = 1 / \log d$ gives Adamic--Adar (AA), and $f(d) = 1 / d$ gives resource allocation (RA) (Appendix~\ref{app:heuristic-defs}).
Proposition~\ref{prop:heuristics} divides these heuristics between the two kinds of token.
RA is read from the query-edge token alone, whereas every $h_f$, CN and AA among them, is a sum over the context tokens.
The reason is that a two-step walk from $u$ to $v$ passes through a common neighbor $c$ with probability $1/(d_u^{+} d_c)$, so the query edge's depth-2 return already weights each common neighbor by its inverse degree, which is RA's weight.
Any other weight $f$ needs each common neighbor's own degree, which only a token of that neighbor, or of its edges to $u$ and $v$, carries.

\begin{restatable}[The heuristics are functions of the encodings]{proposition}{propheuristics}
  \label{prop:heuristics}
  Write $r_k(e_{uv}) = ((P^{+})^{k})_{uv} / d_v^{+}$ for the query edge's return.
  \begin{enumerate}[label=(\roman*),nosep,leftmargin=*]
    \item The query-edge token itself gives resource allocation, with $\mathrm{RA}(u, v) = r_2(e_{uv}) / r_1(e_{uv})$.
    \item Suppose the token set keeps either (a) the vertex token of every common neighbor $c$ of $u$ and $v$, as every token set of Section~\ref{sec:tokens} with $\delta \ge 3$ does where no budget cuts the ball, or (b) both edges $\{u, c\}$ and $\{c, v\}$ of every common neighbor, as every one with $\delta \ge 2$ does there.
      Then for every weight $f$,
      \begin{equation*}
        h_f(u, v) = \sum_{\tau \text{ context}} \phi_f(\tau),
      \end{equation*}
      where $\phi_f$ is a function of a token's class and its own encodings alone, the same function for every graph and every query.
      Under (a) it reads a vertex token's depth-1 relative encoding, and under (b) it reads an edge token's relative encodings to depth 1 and its depth-1 return.
  \end{enumerate}
\end{restatable}
(Appendix~\ref{app:heuristic-proofs} gives the proof.)
An unmasked transformer of the form in Section~\ref{sec:model} approximates any finite set of $h_f$ on graphs of a fixed size through uniform attention, with no vertex identifiers, mask, or supplied token count (Theorem~\ref{thm:transformer}).
The walk identities themselves are classical (Appendix~\ref{app:prior-heuristics}).
What is new here is that each term is a function of one token's own encodings, so the sum holds under any cut of the token set that keeps the common neighbors.
Trained probes read RA almost exactly from the query tokens on every graph, whereas on the Planetoid graphs they read CN well only with the context tokens (Appendix~\ref{app:probe}).

\begin{restatable}[Depth 3 refines the heuristics]{proposition}{propstrict}
  \label{prop:strict}
  Two queries with equal endpoint degrees and equal $h_f$ for every $f$ can differ in $r_3(e_{uv})$.
\end{restatable}
(Appendix~\ref{app:strict-proof} proves it by an example, which Figure~\ref{fig:heuristic-separation} draws.)
In practice too, each step up to depth 3 raises the score on ogbl-ppa (Figure~\ref{fig:depth}).

%% file: sections/editable_rwpe.tex
\section{Editable RWPE: exact and efficient}
\label{sec:canonical}

On the training graph, $P_{uv} = [(u, v) \in E] / d_u$ is nonzero exactly for the pairs that are edges.
The deeper walk probabilities change with the edge's state too.
Therefore, a model can read the edge off its encodings.
Indeed, models trained on encodings read on $G$ drive their training loss to nearly zero and score lower on held-out pairs than the same models trained on the corrected encodings (Appendices~\ref{sec:leak} and~\ref{app:gcn}).
To remove this shortcut, we read every query's encodings on $G^{+} = G^{-} + (u, v)$, the given graph with the query edge added, whether or not $G$ has it.
As a result, a training positive and the same pair held out read one graph.
FakeEdge's Edge Plus forces this state on each extracted subgraph, and WalkPool reads it beside $G^{-}$ \citep{walkpool2022,pmlr-v198-dong22a}, whereas here it holds for the whole graph.
Recomputing the encodings on each query's $G^{+}$ would be costly, but we observe that a rank-two edit carries the walks on $G$ onto it.

\begin{restatable}[Rank-two correction]{proposition}{propcorrection}
  \label{prop:correction}
  Let $(u, v) \notin E$, so that $G = G^{-}$ and $G^{+} = G + (u, v)$, and let $\Delta = P^{+} - P$.
  Then $\Delta$ vanishes outside the rows $u$ and $v$, where, with $\mathbf{1}_{\bar{t}}$ the indicator vector of the other endpoint, $\Delta_{t \cdot} = (\mathbf{1}_{\bar{t}}^{\top} - P_{t \cdot}) / (d_t + 1)$, and for all $x, y \in V$ and $k \ge 1$
  \begin{equation}
    \big((P^{+})^{k}\big)_{xy} = (P^{k})_{xy} + \sum_{j=0}^{k-1} \sum_{t \in \{u, v\}}
    \big((P^{+})^{k-1-j}\big)_{xt}\, (\Delta P^{j})_{ty},
    \quad
    (\Delta P^{j})_{ty} = \frac{(P^{j})_{\bar{t} y} - (P^{j+1})_{ty}}{d_t + 1}.
    \label{eq:correction}
  \end{equation}
  Hence the corrected entry at depth $k$ is a function of $(P^k)_{xy}$ and the uncorrected entries $(P^{j})_{xt}$, $(P^{j})_{ty}$, and $(P^{j})_{st}$ for $s, t \in \{u, v\}$ and $j \le k$ and of $d_u, d_v$ alone, and all corrected entries of a pair through depth $K$ cost $O(K^{2})$ operations given them.
\end{restatable}
The proof is the discrete Duhamel formula, the telescoping identity for matrix powers (Appendix~\ref{app:correction}).
This correction is editable RWPE.
By linearity it extends to every polynomial in the walk operator, so encodings such as Chebyshev polynomials, a truncated personalized PageRank, or a truncated heat kernel are editable at the same cost (Appendix~\ref{app:walk-alternatives}).

The correction is what makes exact encodings affordable.
Consider a run of $Q$ queries of $s$ tokens each, on a graph of $n$ vertices and $m$ edges.
Recomputing the encodings on each query's $G^{+}$ takes a walk of length $K$ from every token of every query, which is $Q s$ walks, because a token's return comes from its own walk and no two queries share a graph.
Instead, editing reads every entry it needs from walks on $G$ itself.
It needs at most one walk from each vertex, $n$ walks in all, which give every entry the correction reads, plus $O(K^{2})$ arithmetic per token.
Since a walk costs $O(K m)$ with sparse matrices and $O(K n^{2})$ with dense ones, counting walks gives the cost of a run.

\begin{corollary}[The cost of exact encodings]
  \label{cor:cost}
  Over $Q$ queries of $s$ tokens each at depth $K$, on a graph of $n$ vertices and $m$ edges, the encodings on every query's $G^{+}$ cost
\begin{center}
  \small\upshape
  \begin{tabular}{lcc}
    \toprule
    over $Q$ queries           & sparse                 & dense \\
    \midrule
    a walk per token on each $G^{+}$ & $O(Q s K m)$           & $O(Q s K n^{2})$ \\
    edited from $G$ (ours)     & $O(n K m + Q s K^{2})$ & $O(K n^{3} + Q s K^{2})$ \\
    \bottomrule
  \end{tabular}
\end{center}
\end{corollary}
Thus, editing trades each token's walk for $O(K^{2})$ arithmetic, and the $Q s$ walks for at most $n$.
It divides the sparse cost by about $\min(Q s / n,\, m / K)$ and the dense cost by $\min(Q s / n,\, n^{2} / K)$.
Both factors are large, since usually $K \ll s \ll n \ll Q$ and $K \ll m$.
On ogbl-ppa, $K = 3$, $m = 21$ million edges, $n = 0.58$ million vertices, $Q = 68$ million pairs, and the median $s$ is about 166 tokens for a training edge and 108 for a random pair.
There the smaller factor, $Q s / n$, is over 10,000 (Appendix~\ref{app:efficiency} gives the measured times).

%% file: figures/incidence_ball.tex
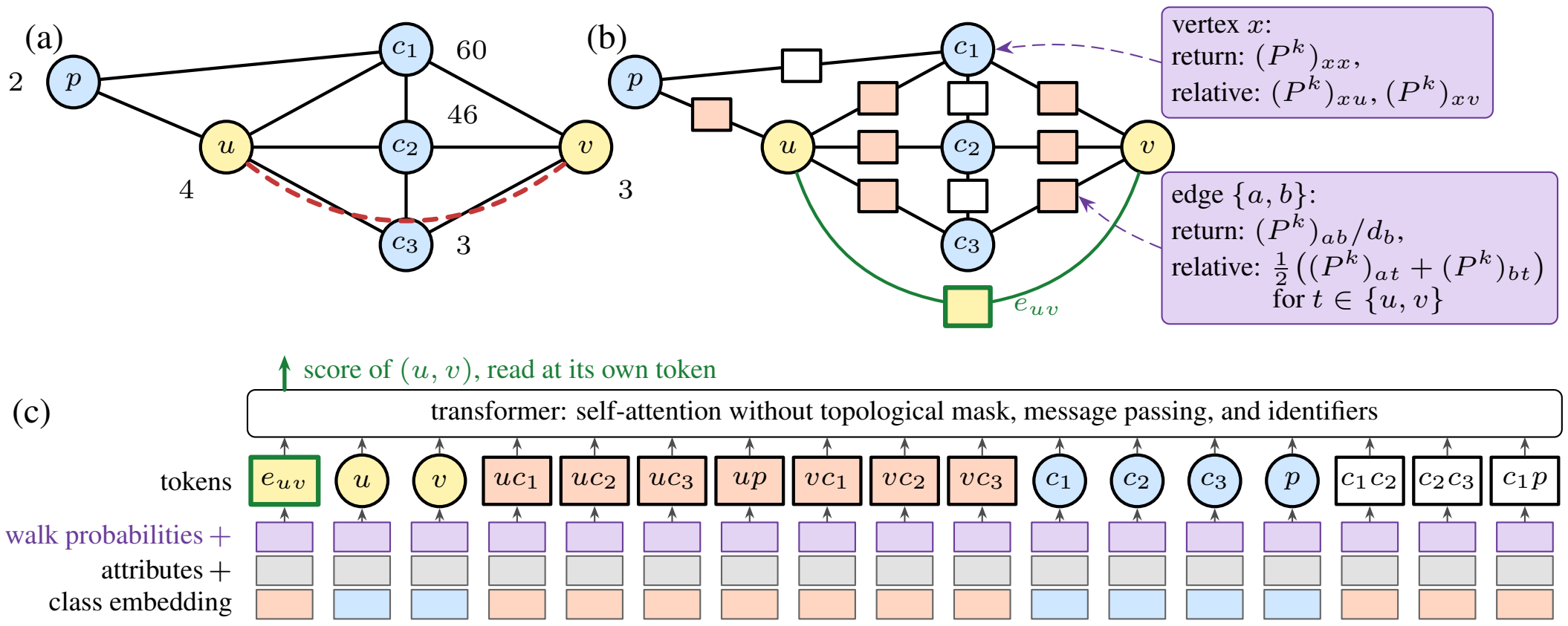
\begin{figure}[t]
  \centering
  \begin{tikzpicture}[x=0.8cm,y=0.58cm,
      vertex/.append style={minimum size=4.6mm,font=\scriptsize},
      edge vertex/.append style={minimum width=3.4mm,minimum height=2.8mm}]
    \begin{scope}
      \node[query vertex] (u) at (0,0) {$u$};
      \node[query vertex] (v) at (4,0) {$v$};
      \node[vertex] (c1) at (2,1.5) {$c_1$};
      \node[vertex] (c2) at (2,0) {$c_2$};
      \node[vertex] (c3) at (2,-1.5) {$c_3$};
      \node[vertex] (p) at (-1.7,1.0) {$p$};
      \draw[edge] (u)--(c1) (u)--(c2) (u)--(c3) (u)--(p) (v)--(c1) (v)--(c2) (v)--(c3) (c1)--(c2) (c2)--(c3) (c1)--(p);
      \draw[negative edge] (u) to[bend right=38] (v);
      \node[font=\scriptsize,anchor=north east] at (-0.2,-0.3) {$4$};
      \node[font=\scriptsize,anchor=north west] at (4.2,-0.3) {$3$};
      \node[font=\scriptsize,anchor=west] at (2.4,1.5) {$60$};
      \node[font=\scriptsize,anchor=south west] at (2.3,0.15) {$46$};
      \node[font=\scriptsize,anchor=west] at (2.4,-1.5) {$3$};
      \node[font=\scriptsize,anchor=east] at (-2.1,1.0) {$2$};
      \node[font=\small,anchor=north west] at (-2.4,2.1) {(a)};
    \end{scope}
    \begin{scope}[xshift=5.0cm]
      \node[query vertex] (u) at (0,0) {$u$};
      \node[query vertex] (v) at (4,0) {$v$};
      \node[vertex] (c1) at (2,1.5) {$c_1$};
      \node[vertex] (c2) at (2,0) {$c_2$};
      \node[vertex] (c3) at (2,-1.5) {$c_3$};
      \node[vertex] (p) at (-1.7,1.0) {$p$};
      \foreach \a/\b in {u/c1,u/c2,u/c3,u/p,v/c1,v/c2,v/c3} {
        \node[edge vertex,minimum width=3.4mm,minimum height=2.8mm] (e\a\b) at ($(\a)!0.5!(\b)$) {};
        \draw[edge] (\a)--(e\a\b)--(\b);
      }
      \foreach \a/\b in {c1/c2,c2/c3,c1/p} {
        \node[edge vertex,minimum width=3.4mm,minimum height=2.8mm,fill=white] (e\a\b) at ($(\a)!0.5!(\b)$) {};
        \draw[edge] (\a)--(e\a\b)--(\b);
      }
      \node[query edge vertex,minimum width=4mm,minimum height=3.4mm] (euv) at (2,-2.45) {};
      \draw[edge,draw=positive] (u) to[bend right=30] (euv);
      \draw[edge,draw=positive] (euv) to[bend right=30] (v);
      \node[font=\scriptsize,anchor=west,text=positive] at (2.35,-2.45) {$e_{uv}$};
      \node[font=\small,anchor=north west] at (-2.4,2.1) {(b)};
    \end{scope}
    \begin{scope}[xshift=5.0cm]
      \node[draw=walkink,fill=walkfill,rounded corners=2pt,font=\scriptsize,align=left,inner sep=2.5pt,
      anchor=west] (vread) at (4.15,1.3)
      {vertex $x$:\\ return: $(P^{k})_{xx}$,\\ relative: $(P^{k})_{xu}$, $(P^{k})_{xv}$};
      \node[draw=walkink,fill=walkfill,rounded corners=2pt,font=\scriptsize,align=left,inner sep=2.5pt,
      anchor=west] (eread) at (4.15,-1.55)
      {edge $\{a,b\}$:\\ return: $(P^{k})_{ab}/d_b$,\\ relative: $\tfrac{1}{2}\big((P^{k})_{at} + (P^{k})_{bt}\big)$\\ \hspace{3.4em} for $t \in \{u, v\}$};
      \draw[walkink,densely dashed,-{Stealth[length=1.6mm]}] (vread.west) to[bend right=12] (c1.east);
      \draw[walkink,densely dashed,-{Stealth[length=1.6mm]}] (eread.west) to[bend left=10] (evc3.east);
    \end{scope}
  \end{tikzpicture}

  \smallskip

  \begin{tikzpicture}[x=1cm,y=1cm]
    \tikzset{
      tok vertex/.style={vertex,minimum size=4.6mm,font=\scriptsize},
      tok edge/.style={edge vertex,minimum width=6.0mm,minimum height=4.2mm,font=\scriptsize},
      walk cell/.style={draw=walkink,fill=walkfill,minimum width=5mm,minimum height=2.6mm,inner sep=0pt},
      attr cell/.style={draw=black!60,fill=attrfill,minimum width=5mm,minimum height=2.6mm,inner sep=0pt},
      class cell/.style={draw=black!60,minimum width=5mm,minimum height=2.6mm,inner sep=0pt},
    }
    \def\dx{0.69}
    \node[tok edge,fill=editfill,draw=positive,line width=1.2pt] (t0) at (0*\dx,0) {$e_{uv}$};
    \node[tok vertex,fill=editfill] (t1) at (1*\dx,0) {$u$};
    \node[tok vertex,fill=editfill] (t2) at (2*\dx,0) {$v$};
    \node[tok edge] (t3) at (3*\dx,0) {$uc_1$};
    \node[tok edge] (t4) at (4*\dx,0) {$uc_2$};
    \node[tok edge] (t5) at (5*\dx,0) {$uc_3$};
    \node[tok edge] (t6) at (6*\dx,0) {$up$};
    \node[tok edge] (t7) at (7*\dx,0) {$vc_1$};
    \node[tok edge] (t8) at (8*\dx,0) {$vc_2$};
    \node[tok edge] (t9) at (9*\dx,0) {$vc_3$};
    \node[tok vertex] (t10) at (10*\dx,0) {$c_1$};
    \node[tok vertex] (t11) at (11*\dx,0) {$c_2$};
    \node[tok vertex] (t12) at (12*\dx,0) {$c_3$};
    \node[tok vertex] (t13) at (13*\dx,0) {$p$};
    \node[tok edge,fill=white] (t14) at (14*\dx,0) {$c_1c_2$};
    \node[tok edge,fill=white] (t15) at (15*\dx,0) {$c_2c_3$};
    \node[tok edge,fill=white] (t16) at (16*\dx,0) {$c_1p$};
    \foreach \i in {0,...,16} {
      \node[walk cell] (w\i) at (\i*\dx,-0.5) {};
      \node[attr cell] (a\i) at (\i*\dx,-0.8) {};
      \draw[-{Stealth[length=1.1mm]},black!70] (w\i.north) -- (t\i.south);
    }
    \foreach \i in {1,2,10,11,12,13} {\node[class cell,fill=vfill] at (\i*\dx,-1.1) {};}
    \foreach \i in {0,3,4,5,6,7,8,9,14,15,16} {\node[class cell,fill=efill] at (\i*\dx,-1.1) {};}
    \node[font=\scriptsize,anchor=east,text=walkink] at (-0.34,-0.5) {walk probabilities\,$+$};
    \node[font=\scriptsize,anchor=east] at (-0.34,-0.8) {attributes\,$+$};
    \node[font=\scriptsize,anchor=east] at (-0.34,-1.1) {class embedding};
    \node[font=\scriptsize,anchor=east] at (-0.34,0) {tokens};
    \node[draw=black,fill=white,rounded corners=2pt,minimum width=11.7cm,minimum height=4.2mm,inner sep=1pt,
    font=\scriptsize] (tr) at (8*\dx,0.6)
    {transformer: self-attention without topological mask, message passing, and identifiers};
    \foreach \i in {0,...,16} {
      \draw[-{Stealth[length=1.1mm]},black!70] (t\i.north) -- (\i*\dx,0.39);
    }
    \draw[-{Stealth[length=1.4mm]},positive,line width=1pt] (0,0.81) -- (0,1.12) node[anchor=west,
    font=\scriptsize,text=positive,xshift=1pt,yshift=-4pt] {score of $(u,v)$, read at its own token};
    \node[font=\small,anchor=west] at (-2.55,0.6) {(c)};
  \end{tikzpicture}
  \caption{A query pair from ogbl-ppa and the model over it.
    (a) Its one-hop ball, each vertex marked with its degree in the whole graph.
    The dashed query edge is absent from the training graph.
    (b) The incidence graph of the ball with the query edge added.
    Each edge of the ball is a vertex of the incidence graph, drawn as a box joined to its two endpoints, and every vertex of the incidence graph carries walk probabilities (Corollary~\ref{cor:cells}).
    (c) Each token's input is the sum of projections of its walk probabilities and its attributes, an edge's attributes lifted from its endpoints, and a class embedding.
    Attention over the tokens is unmasked.
  }
  \label{fig:ball}
  \vspace{-0.5\baselineskip}
\end{figure}

%% file: sections/vephormer.tex
\section{Vephormer: a standard transformer over vertices and edges}
\label{sec:vephormer}

Sections~\ref{sec:method} and~\ref{sec:canonical} give every vertex and edge of $G$ an encoding that is exact on each query's $G^{+}$.
Vephormer reads a set of vertices and edges as tokens and scores the query edge's token (Figure~\ref{fig:ball}).

\subsection{The query's tokens}
\label{sec:tokens}

For a radius $\gamma \ge 1$, the ball $\mathcal{B}_{\gamma}(u, v)$ of a query $(u, v)$ is the subgraph of $G^{+}$ induced by the vertices within distance $\gamma$ of $u$ or $v$, its $\gamma$-hop enclosing subgraph.
Within the ball, for a distance $\delta \ge 1$, the query's tokens are the vertices and edges within distance $\delta$ of the query edge in the incidence graph,
\begin{equation*}
  \mathcal{T}_{\gamma, \delta}(u, v) = \big\{\tau \in V(\mathcal{B}_{\gamma}) \sqcup E(\mathcal{B}_{\gamma}) : \operatorname{dist}_{\mathcal{L}(G^{+})}(e_{uv}, \tau) \le \delta\big\}.
\end{equation*}
The token set is thus the intersection of two neighborhoods of the query, the ball around the pair in $G^{+}$ and the vertices and edges near the query edge in the incidence graph.
The radius $\gamma$ counts hops in $G$, whereas $\delta$ counts hops in the incidence graph, where one hop in $G$ becomes two, from a vertex to an edge and from the edge to the next vertex.
For example, with $\gamma = 1$, $\delta = 1$ keeps the query tokens, $\delta = 2$ adds the edges incident to $u$ or $v$, $\delta = 3$ the neighbors, and $\delta = 4$ the edges among the neighbors, the whole ball.
The two parameters act one at a time, since the ball cuts nothing below $\delta = 2\gamma + 2$, and from that distance on the token set is the whole ball.
So the token sets form one nested sequence, in which the neighborhoods of the query edge alternate with the balls (Appendix~\ref{app:token-chain} and Figure~\ref{fig:token-chain}).
Each ball holds the edges among its farthest vertices, but not the edges that leave them.

When the one-hop ball holds more vertices than a budget allows, as around a high-degree pair, its vertices are ranked by their walk mass (Appendix~\ref{app:token-budget}).
The walk mass of a vertex $x$ is the random-walk probability of the short walks that leave an endpoint, pass through $x$, and return to it.
This mass is $1/d_x$, the resource-allocation weight, on a neighbor of one endpoint with no edge to the other endpoint or its neighbors.
A common neighbor adds the triangle $u, x, v, u$, counted once, to the walk out and back from each endpoint, so its mass is at least three times that of such a neighbor of the same degree, with no hand-written rule.
Evaluation keeps the top of this ranking, whereas training samples from it without replacement in proportion to the mass.
Every encoding is read on $G^{+}$ (Section~\ref{sec:canonical}), and the ball and its mass do not depend on whether the query edge is in the graph.
Thus, a pair gets the same input whether its edge is in the graph, as for a training positive, or held out of it, as for a test positive (Proposition~\ref{prop:invariance}).

\subsection{A standard transformer, with structure only at its input}
\label{sec:model}

Each token's input is the sum of a class embedding, one for vertices and one for edges, and a linear projection of its encodings, one projection per class (Figure~\ref{fig:ball}c).
Where a dataset's vertices carry attributes, a vertex token adds a projection of its attribute row, and an edge token adds a projection of its endpoints' attribute embeddings that does not depend on their order.
The trunk is a stack of standard transformer blocks, and attention is unmasked within each query's tokens.
No block carries a message-passing step, a mask, or an attention bias, and no token carries a vertex identifier.
The encodings give every token its position on the whole graph and its relation to the query.
The score is a linear head on the query-edge token, trained to separate the training positives from uniformly drawn non-edges.
(Appendix~\ref{app:architecture} gives the architecture and training choices.)

%% file: sections/experiments.tex
\section{Experiments}
\label{sec:results}
\input{figures/ppa_time}

\begin{table}[t]
  \input{tables/results}
\end{table}

We evaluate on the Planetoid graphs \citep{planetoid2016}, cora, citeseer, and pubmed, under HeaRT's protocol \citep{heart2023}, and on ogbl-collab, ogbl-ppa, and ogbl-citation2 under the original OGB protocol \citep{ogb2020} (Appendix~\ref{app:data}).
We also report results on two heterophilic Wikipedia graphs \citep{musae2021} (Appendix~\ref{app:wikipedia}).
Every result is the mean over consecutive seeds from seed 0 (Table~\ref{tab:seeds}).

\subsection{Main results}

Each method in Table~\ref{tab:results} shows the better of its variants with and without vertex attributes.
Among the graph transformers, LPFormer, GraphGPT, PENCIL, and Vephormer, Vephormer is first on five of six benchmarks and matches GraphGPT on ogbl-citation2, within the seed spread.
Across all methods it is first on pubmed and ogbl-ppa and second on the other four.
In the table's last group, which reads neither heuristics nor vertex identifiers (Appendix~\ref{app:groups}), it leads every column but cora.
The lead is widest on ogbl-ppa (Figure~\ref{fig:ppa-time}), where Vephormer, with 4.4 million parameters, is above every published result, even the identifier-based models with hundreds of millions of parameters in their per-vertex embeddings (Figure~\ref{fig:ppa-params}).
Where Vephormer is second, it follows GAE on cora, NCN on citeseer, and, on ogbl-collab, Link-MoE, an ensemble of eight predictors whose gate is fitted on validation pairs \citep{linkmoe2024}.
On ogbl-citation2 it is 0.07 points behind GraphGPT, well within GraphGPT's spread of 0.20, with a thirtieth of its parameters (Appendix~\ref{app:params}).

The models that encode the whole graph once score the test set faster (Figure~\ref{fig:ppa-time}), since its millions of pairs share that one pass.
But this advantage vanishes when only a few pairs are asked about, and to score a single pair on ogbl-ppa, the networks of these models all spend more operations than Vephormer's (Appendix~\ref{app:cost-one-pair}).

\subsection{Ablations}
\label{sec:buy}

\begin{table}[t]  %
  \input{tables/ablations}
  \input{figures/depth}
  \vspace{-1.0\baselineskip}
\end{table}

Through ablations, we find that both contributions matter, but to different degrees on different graphs (Table~\ref{tab:ablations}).
Removing the edge tokens, and with them incidence RWPE, leaves a transformer over vertex tokens with standard RWPE, which scores the pair through a symmetric head over the two vertex tokens incident to the query edge.
Its vertex tokens fill the same token budget and so see more of the graph around the query (Appendix~\ref{app:ablations}), yet every score falls, by about a fifth on cora and a third on citeseer, the two smallest graphs, and by much less elsewhere.
Reading each query's walks only on the small subgraph its tokens span rather than on the whole graph ($\to$ subgraph walks) loses the structure beyond that subgraph, and it also lowers every score, most on ogbl-ppa, by 35.1 points.
On the Planetoid graphs the edge tokens matter more.
On ogbl-collab the two contributions matter about equally.
On ogbl-ppa the whole graph's walks, which editable RWPE makes exact per query, matter far more.
Removing both ($-$ edge tokens, $\to$ subgraph walks) leaves the most direct application of a graph transformer with RWPE to link prediction, vertex tokens with standard RWPE recomputed on each query's subgraph, and Vephormer improves on it on every graph, by 15.39 points on ogbl-ppa.

Removing the context tokens, which leaves the three query tokens $u$, $v$, and $e_{uv}$, lowers every score, most on ogbl-ppa, by nearly a quarter (Table~\ref{tab:ablations}).

The walk encodings themselves matter on every graph.
Without them (depth 0 in Figure~\ref{fig:depth}) every score falls, and on ogbl-ppa it halves.
Past depth 2 the depth matters little on ogbl-collab and the Planetoid graphs, whereas on ogbl-ppa each step up to depth 3 gains.
Yet these gains depend on reading the encodings on $G^{+}$, since reading them on $G$ instead leaves Vephormer's test score on every Planetoid graph level with or below its score with no walk encoding (Appendix~\ref{sec:leak}).

RWPE is not the only choice, since editable RWPE extends to every polynomial in the walk operator (Section~\ref{sec:canonical}).
In its place, Chebyshev polynomials, a truncated personalized PageRank, and a truncated random-walk heat kernel of the same depth score within 1.8 points of it on every Planetoid graph, on validation and on test, mostly within the spread over seeds (Appendix~\ref{app:walk-alternatives}).

The attributes are the vertices' attributes on every graph except ogbl-collab, where they are the edges' attributes (Appendix~\ref{app:collab-history}).
While removing the attributes ($-$ attributes in Table~\ref{tab:ablations}) lowers every score, on ogbl-ppa the model with the encodings alone still exceeds every published result.

Finally, adding a learned message-passing step at every layer of Vephormer moves every score by under one point (Table~\ref{tab:ablations}), whereas removing PENCIL's message-passing branch costs it 18 to 44 percent of its score \citep[Table~9]{pencil2026}.

\begin{wraptable}{r}{0.47\textwidth}
  \vspace{-3.0\baselineskip}
\input{tables/gcn_main}
  \vspace{-0.5\baselineskip}
\end{wraptable}
\subsection{Editable RWPE for GCN}
\label{sec:gcn}

Editable RWPE applies to models other than transformers.
Table~\ref{tab:gcn-main} feeds the query pair's walk encodings to the decoder of a GCN link predictor (Appendix~\ref{app:gcn}).
The uncorrected encodings, read on $G$, lower its test score on every graph, and on ogbl-ppa they destroy it, from 26.83 to 1.19, as the GCN learns the shortcut of Section~\ref{sec:canonical}.
Editable RWPE, by contrast, raises the score substantially on pubmed and ogbl-ppa and slightly on ogbl-collab, and leaves it within one standard deviation on cora and citeseer.
Thus, walk encodings computed once on the whole graph can benefit link predictors beyond transformers, provided that editable RWPE makes them exact on each query's graph.

%% file: figures/ppa_time.tex
\begin{wrapfigure}{r}{0.43\textwidth}
  \vspace{-4.5\baselineskip}
  \centering
  \def\ppaplotwidth{4.8cm}\def\ppaplotheight{3.7cm}
  \input{figures/ppa_time_plot}
  \captionsetup{skip=3pt}
  \caption{Metric on ogbl-ppa against the inference time. (Appendix~\ref{app:cost-models}; Figure~\ref{fig:ppa-params} for training time.)}
  \label{fig:ppa-time}
  \vspace{-3.0\baselineskip}
\end{wrapfigure}
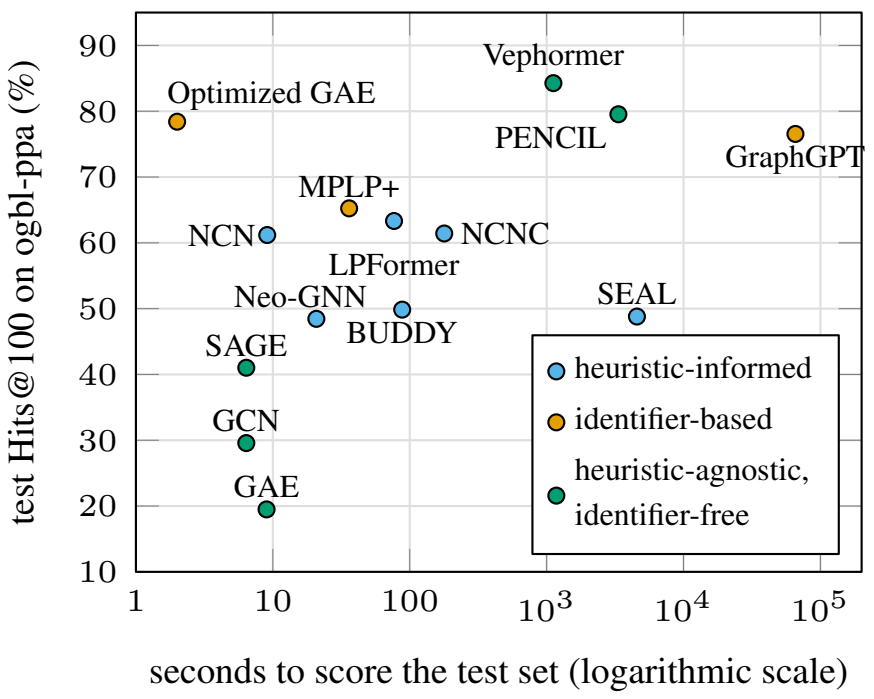

%% file: figures/ppa_time_plot.tex
\definecolor{okabesky}{HTML}{56B4E9}
\definecolor{okabeorange}{HTML}{E69F00}
\definecolor{okabegreen}{HTML}{009E73}
\begin{tikzpicture}
  \begin{axis}[
      scale only axis, width=\ppaplotwidth, height=\ppaplotheight,
      xmode=log, log basis x=10, xmin=1, xmax=200000,
      xtick={1,10,100,1000,10000,100000},
      xticklabels={$1$,$10$,$100$,$10^{3}$,$10^{4}$,$10^{5}$},
      ymin=10, ymax=95, ytick={10,20,30,40,50,60,70,80,90},
      grid=both, grid style={draw=gray!25}, minor grid style={draw=gray!12},
      tick label style={font=\fontsize{6}{7}\selectfont}, label style={font=\scriptsize},
      xlabel={seconds to score the test set (logarithmic scale)}, ylabel={test Hits@100 on ogbl-ppa (\%)},
      nodes near coords, point meta=explicit symbolic,
      visualization depends on={value \thisrow{anchor} \as \labelanchor},
      visualization depends on={value \thisrow{yshift} \as \labelyshift},
      visualization depends on={value \thisrow{xshift} \as \labelxshift},
      every node near coord/.append style={font=\fontsize{6}{7}\selectfont, anchor=\labelanchor, xshift=\labelxshift,
      yshift=\labelyshift, inner sep=2pt},
      clip=false,
      legend style={at={(0.97,0.03)}, anchor=south east, font=\fontsize{6}{7}\selectfont, cells={anchor=west}},
      legend cell align=left,
      informed/.style={only marks, mark=*, mark size=1.5pt, color=black, fill=okabesky},
      idbased/.style={only marks, mark=*, mark size=1.5pt, color=black, fill=okabeorange},
      plain/.style={only marks, mark=*, mark size=1.5pt, color=black, fill=okabegreen},
      table/ppa time/.style={x=seconds, y expr=100*\thisrow{hits}, meta=method, col sep=tab, comment chars={\#}},
    ]
\ifdefined\ppanolegend\else
    \addlegendimage{informed}\addlegendentry{heuristic-informed}
    \addlegendimage{idbased}\addlegendentry{identifier-based}
    \addlegendimage{plain}\addlegendentry{\shortstack[l]{heuristic-agnostic,\\identifier-free}}
\fi
    \addplot[informed, forget plot] table[ppa time, discard if not={group}{informed}] {figures/ppa_time.tsv};
    \addplot[idbased, forget plot] table[ppa time, discard if not={group}{id}] {figures/ppa_time.tsv};
    \addplot[plain, forget plot] table[ppa time, discard if not={group}{plain}] {figures/ppa_time.tsv};
  \end{axis}
\end{tikzpicture}

%% file: tables/results.tex
  \centering
  \footnotesize
  \setlength{\tabcolsep}{3pt}
  \caption{Test results as mean$_{\pm\text{std}}$ over seeds.
    (Appendix~\ref{app:main-results} details each benchmark's protocol, its seeds, and the hyperparameters.
    And Appendix~\ref{app:methods} gives the groups of methods and the source of every baseline result.)
  }
  \label{tab:results}
  \begin{tabular}{lcccccc}
    \toprule
                     & \multicolumn{3}{c}{Planetoid}         & \multicolumn{3}{c}{OGB} \\
                     & \multicolumn{3}{c}{(HeaRT protocol)}  & \multicolumn{3}{c}{(original protocol)} \\
    \cmidrule(lr){2-4}\cmidrule(lr){5-7}
                     & cora                         & citeseer                     & pubmed                      & ogbl-collab                       & ogbl-ppa                          & ogbl-citation2 \\
    method           & MRR (\%)                     & MRR (\%)                     & MRR (\%)                    & Hits@50 (\%)                 & Hits@100 (\%)                & MRR (\%) \\
    \midrule
    \multicolumn{7}{l}{\emph{heuristic-informed}} \\
    SEAL             & 10.67$_{\pm\!3.46}$             & 13.16$_{\pm\!1.66}$             & 5.88$_{\pm\!0.53}$             & 63.37$_{\pm\!0.69}$             & 48.80$_{\pm\!5.61}$             & 86.93$_{\pm\!0.43}$ \\
    Neo-GNN          & 13.95$_{\pm\!0.39}$             & 17.34$_{\pm\!0.84}$             & 7.74$_{\pm\!0.30}$             & 66.13$_{\pm\!0.61}$             & 48.45$_{\pm\!1.01}$             & 83.54$_{\pm\!0.32}$ \\
    BUDDY            & 13.71$_{\pm\!0.59}$             & 22.84$_{\pm\!0.36}$             & 7.56$_{\pm\!0.18}$             & 65.94$_{\pm\!0.58}$             & 49.85$_{\pm\!0.20}$             & 87.56$_{\pm\!0.11}$ \\
    NCN              & 14.66$_{\pm\!0.95}$             & \textbf{28.65}$_{\pm\!1.21}$    & 5.84$_{\pm\!0.22}$             & 64.76$_{\pm\!0.87}$             & 61.19$_{\pm\!0.85}$             & 88.64$_{\pm\!0.14}$ \\
    NCNC             & 14.98$_{\pm\!1.00}$             & 24.10$_{\pm\!0.65}$             & 8.58$_{\pm\!0.59}$             & 66.61$_{\pm\!0.71}$             & 61.42$_{\pm\!0.73}$             & 89.12$_{\pm\!0.40}$ \\
    LPFormer         & 16.80$_{\pm\!0.52}$             & 26.34$_{\pm\!0.67}$             & \underline{9.99}$_{\pm\!0.52}$ & 68.14$_{\pm\!0.51}$             & 63.32$_{\pm\!0.63}$             & 89.81$_{\pm\!0.13}$ \\
    Link-MoE         &                              &                              &                             & \textbf{71.32}$_{\pm\!0.99}$    & 69.39$_{\pm\!0.61}$             & 91.25$_{\pm\!0.02}$ \\
    \addlinespace
    \multicolumn{7}{l}{\emph{identifier-based}} \\
    MPLP+            & 13.36$_{\pm\!1.39}$             & 17.62$_{\pm\!7.53}$             & 9.41$_{\pm\!0.28}$          & 66.99$_{\pm\!0.40}$             & 65.24$_{\pm\!1.50}$             & 90.72$_{\pm\!0.12}$ \\
    Optimized GAE    & 13.89$_{\pm\!0.64}$             & 21.12$_{\pm\!0.53}$             & 6.70$_{\pm\!0.16}$          & 66.11$_{\pm\!0.35}$             & 78.41$_{\pm\!0.83}$             & 88.74$_{\pm\!0.06}$ \\
    GraphGPT         &                              &                              &                             &                              & 76.55$_{\pm\!0.67}$             & \textbf{93.05}$_{\pm\!0.20}$ \\
    \addlinespace
    \multicolumn{7}{l}{\emph{heuristic-agnostic, identifier-free}} \\
    GCN              & 16.61$_{\pm\!0.30}$             & 21.09$_{\pm\!0.88}$             & 7.13$_{\pm\!0.27}$             & 54.96$_{\pm\!3.18}$             & 29.57$_{\pm\!2.90}$             & 84.85$_{\pm\!0.07}$ \\
    SAGE             & 14.74$_{\pm\!0.69}$             & 21.09$_{\pm\!1.15}$             & 9.40$_{\pm\!0.70}$             & 59.44$_{\pm\!1.37}$             & 41.02$_{\pm\!1.94}$             & 83.06$_{\pm\!0.09}$ \\
    GAE              & \textbf{18.32}$_{\pm\!0.41}$    & 25.25$_{\pm\!0.82}$             & 5.27$_{\pm\!0.25}$             & 36.96$_{\pm\!0.95}$ & 19.49$_{\pm\!0.75}$ & 79.95$_{\pm\!0.09}$ \\
    PENCIL           & 14.63$_{\pm\!0.52}$             & 16.80$_{\pm\!1.43}$             & 8.88$_{\pm\!0.49}$             & 66.88$_{\pm\!0.34}$             & \underline{79.54}$_{\pm\!0.07}$ & 86.86$_{\pm\!0.20}$ \\
    Vephormer        & \underline{17.48}$_{\pm\!0.85}$ & \underline{27.29}$_{\pm\!0.70}$ & \textbf{11.46}$_{\pm\!0.57}$   & \underline{70.96}$_{\pm\!0.43}$ & \textbf{84.27}$_{\pm\!0.45}$    & \underline{92.98}$_{\pm\!0.05}$ \\
    \bottomrule
  \end{tabular}

%% file: tables/ablations.tex
  \centering
  \small
  \setlength{\tabcolsep}{2pt}
  \caption{Ablations of the reported configuration, in the format of Table~\ref{tab:results}.
    In the row names, $-$ removes, $+$ adds, and $\to$ replaces the walks on the whole graph with walks on each query's subgraph.
    On ogbl-collab, $-$ attributes removes the edges' history, the only attributes read there.
    (Appendix~\ref{app:ablations} gives each row's construction and more detailed results.)}
  \label{tab:ablations}
  \begin{tabular}{lr@{}lr@{}lr@{}lr@{}lr@{}l}
    \toprule
                                   & \multicolumn{6}{c}{Planetoid} & \multicolumn{4}{c}{OGB} \\
                                   & \multicolumn{6}{c}{(HeaRT protocol)} & \multicolumn{4}{c}{(original protocol)} \\
    \cmidrule(lr){2-7}\cmidrule(lr){8-11}
                                   & \multicolumn{2}{c}{cora} & \multicolumn{2}{c}{citeseer} & \multicolumn{2}{c}{pubmed} & \multicolumn{2}{c}{ogbl-collab} & \multicolumn{2}{c}{ogbl-ppa} \\
                                   & \multicolumn{2}{c}{MRR (\%)} & \multicolumn{2}{c}{MRR (\%)} & \multicolumn{2}{c}{MRR (\%)} & \multicolumn{2}{c}{Hits@50 (\%)} & \multicolumn{2}{c}{Hits@100 (\%)} \\
    \midrule
    Vephormer (as in Table~\ref{tab:results}) & 17.48 & $_{\pm\!0.85}$ & 27.29 & $_{\pm\!0.70}$ & 11.46 & $_{\pm\!0.57}$ & 70.96 & $_{\pm\!0.43}$ & 84.27 & $_{\pm\!0.45}$ \\
    \hspace{1em}$-$ attributes & 14.38 & $_{\pm\!0.50}$ & 15.42 & $_{\pm\!0.48}$ & 7.50 & $_{\pm\!0.20}$ & 67.69 & $_{\pm\!0.46}$ & 82.83 & $_{\pm\!0.39}$ \\
    \hspace{1em}$-$ context tokens & 16.69 & $_{\pm\!0.60}$ & 26.06 & $_{\pm\!0.92}$ & 9.08 & $_{\pm\!0.57}$ & 66.35 & $_{\pm\!0.18}$ & 65.12 & $_{\pm\!0.91}$ \\
    \hspace{1em}$-$ edge tokens & 14.12 & $_{\pm\!0.37}$ & 18.86 & $_{\pm\!1.11}$ & 10.51 & $_{\pm\!0.39}$ & 67.42 & $_{\pm\!0.53}$ & 83.29 & $_{\pm\!0.52}$ \\
    \hspace{1em}$\to$ subgraph walks & 17.22 & $_{\pm\!0.96}$ & 25.52 & $_{\pm\!0.89}$ & 11.11 & $_{\pm\!0.43}$ & 66.63 & $_{\pm\!0.25}$ & 49.15 & $_{\pm\!1.15}$ \\
    \hspace{1em}$-$ edge tokens, $\to$ subgraph walks & 14.03 & $_{\pm\!0.78}$ & 18.60 & $_{\pm\!1.27}$ & 10.56 & $_{\pm\!0.32}$ & 67.56 & $_{\pm\!0.52}$ & 68.88 & $_{\pm\!0.52}$ \\
    \hspace{1em}$+$ message passing & 17.29 & $_{\pm\!0.63}$ & 26.93 & $_{\pm\!0.93}$ & 11.79 & $_{\pm\!0.55}$ & 70.98 & $_{\pm\!0.52}$ & 84.74 & $_{\pm\!0.08}$ \\
    \bottomrule
  \end{tabular}

%% file: figures/depth.tex
  \centering
  \definecolor{okabeblue}{HTML}{0072B2}
  \definecolor{okabevermilion}{HTML}{D55E00}
  \pgfplotsset{
    test line/.style={color=okabevermilion, mark=*, mark size=1.2pt, line width=0.8pt},
    valid line/.style={color=okabeblue, dashed, mark=o, mark size=1.2pt, line width=0.6pt},
    band edge/.style={draw=none, forget plot},
    depth panel/.style={scale only axis, width=2.2cm, xmin=-0.5, xmax=9.5, xtick={0,3,6,9},
      grid=major, grid style={draw=gray!20}, tick label style={font=\scriptsize}, label style={font=\scriptsize},
      title style={font=\scriptsize, yshift=-1.2ex}, anchor=north west},
    table/depth table/.style={x=depth, col sep=tab, comment chars={\#}},
    upper strip/.style={depth panel, separate axis lines, axis x line*=top, axis y line*=box, xticklabels={},
      x axis line style={draw=none}},
    lower strip/.style={depth panel, separate axis lines, axis x line*=bottom, axis y line*=box, xlabel={walk depth}}}
  \newcommand{\depthpanel}[1]{%
    \addplot[band edge, name path=vl] table[depth table, y=validlo, discard if not={graph}{#1}] {figures/depth.tsv};
    \addplot[band edge, name path=vh] table[depth table, y=validhi, discard if not={graph}{#1}] {figures/depth.tsv};
    \addplot[okabeblue, fill opacity=0.2, draw=none, forget plot] fill between[of=vl and vh];
    \addplot[band edge, name path=tl] table[depth table, y=testlo, discard if not={graph}{#1}] {figures/depth.tsv};
    \addplot[band edge, name path=th] table[depth table, y=testhi, discard if not={graph}{#1}] {figures/depth.tsv};
    \addplot[okabevermilion, fill opacity=0.2, draw=none, forget plot] fill between[of=tl and th];
    \addplot[valid line] table[depth table, y=valid, discard if not={graph}{#1}] {figures/depth.tsv};
    \addplot[test line] table[depth table, y=test, discard if not={graph}{#1}] {figures/depth.tsv};
  }
  \newcommand{\breakmarks}[1]{%
    \foreach \side in {west, east} {
      \draw[black, line width=0.4pt] ([xshift=-2pt, yshift=-1.5pt]#1-up.south \side) -- ([xshift=2pt, yshift=1.5pt]#1-up.south \side);
      \draw[black, line width=0.4pt] ([xshift=-2pt, yshift=-1.5pt]#1-low.north \side) -- ([xshift=2pt, yshift=1.5pt]#1-low.north \side);
    }
  }
  \begin{tikzpicture}
    \begin{axis}[depth panel, at={(0cm,0cm)}, height=2.2cm, title={cora}]
      \depthpanel{cora}
    \end{axis}
    \begin{axis}[depth panel, at={(2.8cm,0cm)}, height=2.2cm, title={citeseer}]
      \depthpanel{citeseer}
    \end{axis}
    \begin{axis}[depth panel, at={(5.6cm,0cm)}, height=2.2cm, title={pubmed}, xlabel={walk depth}]
      \depthpanel{pubmed}
    \end{axis}
    \begin{axis}[upper strip, name=collab-up, at={(8.4cm,0cm)}, height=1.64cm, ymin=64.5, ymax=72.5, title={ogbl-collab},
        legend to name=depthlegend, legend columns=2, legend style={font=\scriptsize, draw=none}]
      \depthpanel{collab}
      \addlegendentry{validation}
      \addlegendentry{test}
    \end{axis}
    \begin{axis}[lower strip, name=collab-low, at={(8.4cm,-1.79cm)}, height=0.41cm, ymin=48.25, ymax=50.25, ytick={49}, xlabel={}]
      \depthpanel{collab}
    \end{axis}
    \breakmarks{collab}
    \begin{axis}[upper strip, name=ppa-up, at={(11.2cm,0cm)}, height=0.62cm, xmin=-0.3, xmax=3.3, xtick={0,1,2,3},
        ymin=80, ymax=88, ytick={80,88}, title={ogbl-ppa}]
      \depthpanel{ppa}
    \end{axis}
    \begin{axis}[lower strip, name=ppa-low, at={(11.2cm,-0.75cm)}, height=1.45cm, xmin=-0.3, xmax=3.3, xtick={0,1,2,3},
        ymin=40, ymax=61, ytick={40,50,60}, xlabel={}]
      \depthpanel{ppa}
    \end{axis}
    \breakmarks{ppa}
    \node[anchor=north] at (10.5cm,-2.5cm) {\ref*{depthlegend}};
  \end{tikzpicture}

  \captionof{figure}{Scores of the reported configuration against the walk depth, as the mean over seeds with a band of one standard deviation.
    Depth 0 reads no walk encoding.
    (Appendix~\ref{app:ablations} gives the full results.)}
  \label{fig:depth}

%% file: tables/gcn_main.tex
  \centering
  \footnotesize
  \setlength{\tabcolsep}{2pt}
  \caption{Test score (\%) of the GCN with the query pair's walk encodings (summarized from Table~\ref{tab:gcn}).}
  \label{tab:gcn-main}
  \begin{tabular}{lccccc}
    \toprule
    RWPE          & cora  & citeseer & pubmed & collab & ppa \\
    \midrule
    none                    & 17.17 & 21.54    & 7.15   & 53.09       & 26.83 \\
    uncorrected & 5.87  & 6.32     & 4.22   & 49.58       & 1.19 \\
    editable    & 16.67 & 21.30    & 12.62  & 54.20       & 38.64 \\
    \bottomrule
  \end{tabular}

%% file: sections/related_work.tex
\section{Related work}
\label{sec:related}

For link prediction, the classical heuristics score a pair by its common neighbors, weighted uniformly, by inverse log degree, or by inverse degree, and their walk forms are classical \citep{zhou2009local,liu2010localwalk}.
The strongest neural predictors build on these scores.
NCN aggregates the common neighbors' representations \citep{ncn2024}, BUDDY sketches the endpoints' neighborhoods \citep{subgraphsketching2023}, and MPLP propagates quasi-orthogonal vectors \citep{mplp2024}.
HL-GNN uses products of normalized adjacency matrices \citep{hlgnn2024}, and PENCIL propagates random token vectors through its message-passing branch \citep[Proposition~4.5]{pencil2026}.
Each computes or approximates the heuristics beside its model, whereas in Vephormer they are closed-form functions of each token's own encodings (Proposition~\ref{prop:heuristics}).

The subgraph methods describe the pair by its extracted neighborhood.
SEAL labels each vertex by its distances to the two endpoints \citep{zhang2018link}, and distance encoding generalizes the label to the landing probabilities of walks from the endpoints \citep{distance-encoding}.
WalkPool computes walk profiles on each enclosing subgraph, with the query edge added and with it removed \citep{walkpool2022}.
LGLP makes the query edge a vertex of the line graph of SEAL's subgraph, with a distance label but no encoding of its own \citep{lglp2022}.
All of them compute their encodings on each extracted subgraph, whereas Vephormer reads its encodings from walks on the whole graph, carried exactly onto each query's $G^{+}$ (Section~\ref{sec:canonical}).

Among the transformers for link prediction, LPFormer attends over vertices with a pairwise encoding built from personalized PageRank and the heuristic counts \citep{lpformer2024}.
PENCIL attends over a sampled subgraph's vertices, each with its adjacency row and a random one-hot identifier, and reads no positional encoding, which it judges too costly for link prediction \citep{pencil2026}.
Neither has a token for the query edge itself, since PENCIL's two task tokens stand for the endpoints, whereas Vephormer scores the query-edge token.
GraphGPT serializes sampled subgraphs along Eulerian paths, spells each vertex's identity in tokens, and pretrains on the graph itself by masked-token prediction \citep{graphgpt}.

Beyond link prediction, graph transformers have also tokenized edges.
TokenGT makes every vertex and edge a token, marked by its vertices' fixed orthonormal identifiers and a trained type identifier \citep{tokengt2022}.
ESA places edge tokens through a mask of the edges' adjacency, as GAT \citep{gat2018} and Exphormer \citep{exphormer2023} place vertices, and ESA+ adds the vertices' random-walk encodings \citep{edgesetattention2025}.
Neither gives an edge a walk encoding of its own, and Vephormer has no mask, since every token's position is in its input.
Random-walk encodings give a vertex its returns \citep{rwpe,graphgps2022}, and GRIT gives a pair of vertices their relative walk probabilities, the off-diagonal entries \citep{pmlr-v202-ma23c}.
Incidence RWPE joins the two lines (Proposition~\ref{prop:incidence}).
One incidence walk gives every vertex and edge its encodings and its position relative to the query, so an edge needs neither an identifier nor a line graph.

FakeEdge identifies the shift between a training edge and a held-out one, and closes it by editing each extracted subgraph \citep{pmlr-v198-dong22a}, as WalkPool also does.
PEG, a positional encoding, addresses the shift by recomputing its encodings with each of 10 folds of the training links removed \citep{peg2022}.
All three recompute encodings, whereas editable RWPE carries the whole graph's walks onto $G^{+}$ in closed form (Proposition~\ref{prop:correction}).

%% file: sections/conclusion.tex
\section{Conclusion}
\label{sec:conclusion}

Incidence RWPE gives every edge an encoding from the vertices' walks, and editable RWPE makes the encodings exact on each query's graph at the cost of a rank-two correction.
Since editable RWPE does not depend on the model that reads it, other link predictors could adopt it.
And since it updates the encodings of a graph that gains or loses a few edges without recomputing its walks, it could extend to dynamic link prediction, where edges arrive over time.
More broadly, Vephormer's strong performance on large graphs suggests that some of the structure that graph models have in their neural architectures could instead be given at the input, by walk encodings.

%% file: sections/statements.tex
\subsection*{AI use statement}

We used generative AI tools, Claude and Codex, in the following ways, under the authors' direction and review.
Among the tasks with required disclosure, the tools implemented methods, writing much of the code base, its tests, and its experiment tooling to the authors' design.
They also assisted in formulating the theoretical statements and their proofs, gave feedback on the design of the experiments, and assisted in refining hypotheses and in interpreting the results.
They were not used to generate synthetic data, to clean or reformat a dataset, for translation, or for qualitative analysis.
Among the tasks with recommended disclosure, they drafted and edited parts of the text, produced the figures and the tables from the run records, wrote and edited software, and searched and summarized the literature.
The authors are responsible for checking every proof, testing the generated code, verifying published numbers against their sources, and reviewing all AI-assisted work before submission.
We take responsibility for the final content of this work, including text, claims, or artifacts produced with the aid of generative AI.

\subsection*{Reproducibility statement}

Propositions~\ref{prop:heuristics} and~\ref{prop:strict}, which relate the encodings to the heuristics, are in Section~\ref{sec:contain} and proved in Appendices~\ref{app:heuristic-proofs} and~\ref{app:strict-proof}.
Every encoding is defined by Propositions~\ref{prop:incidence} and~\ref{prop:correction} and computed by Algorithm~\ref{alg:query}.
Section~\ref{sec:model} and Appendix~\ref{app:architecture} give the model and its objective, and Section~\ref{sec:results} the protocols and their checkpoint selection.
Appendix~\ref{app:runs} gives the modeling and training hyperparameters and the hardware, Appendix~\ref{app:probe} the probe, and Appendix~\ref{app:sources} the source of every published number.
Our code is open source at \url{https://github.com/cctien/vephormer}, with a configuration and a script for every result of Tables~\ref{tab:results} to~\ref{tab:gcn-main} and Figure~\ref{fig:depth}, and with \texttt{check\_heuristic\_identities.py}, which checks Proposition~\ref{prop:heuristics} in exact arithmetic on every simple graph of up to five vertices.
The datasets are the public Planetoid and OGB releases, under the splits of \citet{heart2023} and of OGB, and the Chameleon and Squirrel graphs of \citet{musae2021}, on a split we draw (Appendix~\ref{app:data}).

%% file: sections/appendix_incidence_walk.tex
\section{The incidence walk is the walk on \texorpdfstring{$G$}{G}}
\label{app:incidence}

This appendix proves Proposition~\ref{prop:incidence}, which gives every entry of the directed incidence walk as an entry of a power of $P$, so that the walks on $G$ encode the edge tokens as well as the vertex tokens.
Then it works out the undirected incidence walk, to show what orienting the edges changes and what it keeps.

\propincidence*

\begin{proof}[Proof of Proposition~\ref{prop:incidence}]
  Since $T H^{\top} = A$, the diagonal blocks of $\vec{M}^{2}$ are $D^{-1} T H^{\top} = P$ and $H^{\top} D^{-1} T$.
  Hence, for $k \ge 1$, $\vec{M}^{2k}$ has the blocks $P^{k}$ and $H^{\top} P^{k-1} D^{-1} T$, and one more factor of $\vec{M}$ gives the odd powers.
  A factor $D^{-1} T$ on the right reads a matrix at column $a'$ and divides by $d_{a'}$, and a factor $H^{\top}$ on the left reads it at row $b$.
\end{proof}
In graph-theoretic terms, the directed incidence graph is the subdivision of the symmetric digraph of $G$.
Its two-step chain on the arcs is the walk on that digraph's line digraph, which is the backtracking counterpart of the non-backtracking walk.

\paragraph{The undirected incidence walk.}
With $R$ the $n \times m$ incidence matrix of $G$, the undirected incidence graph has the adjacency and walk operators
\begin{equation}
  A_{\mathcal{L}} =
  \begin{pmatrix} 0 & R \\ R^\top & 0
  \end{pmatrix},
  \qquad
  P_{\mathcal{L}} =
  \begin{pmatrix} 0 & D^{-1} R \\ R^\top / 2 & 0
  \end{pmatrix},
  \qquad
  P_{\mathcal{L}}^{2} =
  \begin{pmatrix} D^{-1} R R^\top / 2 & 0 \\ 0 & R^\top D^{-1} R / 2
  \end{pmatrix},
  \label{eq:levi}
\end{equation}
where $D^{-1}_{xx}=0$ at an isolated vertex.
Since $R R^\top = D + A$, the vertex block of two steps is $(J+P)/2$, where $J$ is the diagonal matrix with $J_{xx}=[d_x>0]$.
Hence it is the lazy walk $(I+P)/2$ on the vertices that are not isolated.
From a vertex, one step goes to an incident edge, and the next either returns to the vertex or moves on to the edge's other endpoint, with equal probability.
Orienting each edge removes this forced step back and recovers the non-lazy walk $P$.
The edge block iterates the same way.
Since $R R^\top D^{-1} = D (I + P) D^{-1}$, its powers are
\begin{equation}
  \big(R^\top D^{-1} R / 2\big)^{k} = \tfrac{1}{2}\, R^\top \tilde{P}^{k-1} D^{-1} R,
  \qquad \tilde{P} = (I + P) / 2,
  \label{eq:lazy-edge-block}
\end{equation}
and the diagonal entry at $e = \{a, b\}$, the probability that the undirected walk returns to the edge in $2k$ steps, is
\begin{equation}
  \tfrac{1}{2}\big((\tilde{P}^{k-1})_{aa} / d_a + (\tilde{P}^{k-1})_{bb} / d_b\big) + (\tilde{P}^{k-1})_{ab} / d_b,
  \label{eq:lazy-edge-return}
\end{equation}
where reversibility merges the two crossing terms $(\tilde{P}^{k-1})_{ab} / d_b$ and $(\tilde{P}^{k-1})_{ba} / d_a$.
Thus, the undirected edge return mixes the endpoints' own returns with the crossing term, whereas the oriented walk's arc return in the same $2k$ steps, $(P^{k-1})_{ba} / d_a$, is the crossing term alone.

Yet the choice of walk loses no information in the powers, because the lazy powers are binomial mixtures of the plain ones, $\tilde{P}^{k} = 2^{-k} \sum_{j \le k} \binom{k}{j} P^{j}$.
Therefore, the plain powers up to a depth $K$ and the lazy ones up to the same depth determine each other.
What changes is what one coordinate means.
A plain entry is a walk of length exactly $k$, whereas a lazy entry averages the walks of every length up to $k$.
Thus, a quantity that one plain coordinate holds is spread over several lazy ones.

%% file: sections/appendix_heuristics_from_encodings.tex
\section{CN, AA, and RA as functions of the walk encodings}
\label{app:heuristic-proofs}

This appendix proves Proposition~\ref{prop:heuristics}.
It defines the three heuristics and the inputs the proof reads, derives the vertex and incident-edge formulas the proof rests on, gives the proof, and closes with the degree-normalized scores that the endpoint tokens determine.
Theorem~\ref{thm:transformer} builds its transformer on these formulas.

\propheuristics*

\paragraph{The heuristics.}
\label{app:heuristic-defs}
For a pair $(u, v)$ with common neighbors $N_{uv} = N(u) \cap N(v)$, the common-neighbor count is $\mathrm{CN}(u, v) = |N_{uv}|$, Adamic--Adar is $\mathrm{AA}(u, v) = \sum_{c \in N_{uv}} 1 / \log d_c$ \citep{adamicadar2003}, and resource allocation is $\mathrm{RA}(u, v) = \sum_{c \in N_{uv}} 1 / d_c$ \citep{zhou2009local}.
Each is $h_f(u, v) = \sum_{c \in N_{uv}} f(d_c)$ for $f(d) = 1$, $1 / \log d$, and $1 / d$ respectively, the degree-weighted family of Section~\ref{sec:contain}.
Each scores a pair by the paths of length two between its endpoints, weighted by the degree of the vertex in the middle.
Thus, each is nonzero exactly when the pair has a common neighbor.

\paragraph{The graph and the inputs.}
All identities in Appendices~\ref{app:heuristic-proofs} to~\ref{app:strict-proof} use the simple undirected graph $G^+=G^-+(u,v)$ and its walk operator $P^+$.
A context vertex's degree is unchanged by the insertion, and an endpoint's degree increases by one.
The identities read the raw walk probabilities, which the model receives after a fixed injective preprocessing.
Every coordinate but the vertex return is passed through $\rho \mapsto \log(1 + n\rho)$, which reads $\rho$ in multiples of the uniform mass $1/n$.
The vertex return enters raw, as the literature's RWPE does.
Then every coordinate is standardized by the training split's mean and standard deviation.
For a fixed graph size, both maps are invertible wherever the standardization's scale is nonzero.
The lexicographic ordering exchanges whole endpoint sequences, so it preserves the alignment of depths within each sequence.
The formulas below respect that exchange.

\subsection{The vertex formula and the incident-edge formula}

The proof reads each common neighbor's contribution off one context token, a vertex token under construction (a) and an edge token under construction (b).

\paragraph{The vertex formula.}
A context vertex $c$ has $\rho_0(c, u) = \rho_0(c, v) = 0$, $\rho_1(c, u) = [c \sim u] / d_c$, and $\rho_1(c, v) = [c \sim v] / d_c$.
Both depth-1 entries are nonzero exactly when $c$ is a common neighbor, and in that case their reciprocal is its degree.
Hence
\begin{equation}
  \phi_f(c) = [\rho_1(c, u)\, \rho_1(c, v) > 0]\, f\big(1 / \rho_1(c, u)\big),
  \label{eq:vertex-contribution}
\end{equation}
with zero assigned when the indicator vanishes, and $\phi_f$ is zero on every edge token.
The formula is symmetric in $u$ and $v$, so the ordering of the endpoint sequences does not affect it.
Each common neighbor contributes $f(d_c)$ once, and every other context token contributes zero.

\paragraph{The incident-edge formula.}
Consider an incident edge $e=\{t,c\}$, where $t\in\{u,v\}$, $c\notin\{u,v\}$, and $\bar t$ is the other query endpoint.
Its depth-0 relative walk probabilities are $\rho_0(e,t)=1/2$ and $\rho_0(e,\bar t)=0$, so its column toward $t$ sorts first.
This identifies the incident column locally, without matching an endpoint's identity across tokens.
Write
\begin{equation}
  a_e=2\rho_1(e,t)=\frac{1}{d_c},\qquad
  b_e=2\rho_1(e,\bar t)=\frac{1}{d_t^+}+\frac{[c\sim\bar t]}{d_c},\qquad
  r_1(e)=\frac{(P^+)_{tc}}{d_c}=\frac{1}{d_t^+d_c}.
  \label{eq:incident-readout}
\end{equation}
The return $r_1(e)$ belongs to this edge token, not to the query-edge token.
Consequently
\begin{equation}
  \chi_e=\frac{b_e-r_1(e)/a_e}{a_e}=[c\sim\bar t],
  \qquad
  \phi_f(e)=\frac12\chi_e f(1/a_e).
  \label{eq:incident-contribution}
\end{equation}
When $\chi_e=0$ we define the contribution as zero, without evaluating $f$ at degree one.
Every common neighbor supplies two such edges, each contributing $f(d_c)/2$, whereas a private neighbor supplies one edge, which contributes zero.
Every other token contributes zero, and $\phi_f$ is zero on every vertex token.
The formula holds at $\delta = 2$, the smallest distance with context tokens, and after the endpoint sequences have been sorted.
The edge return is essential to this local decoder, since it supplies the incident endpoint's reciprocal degree without an ambiguous alignment across tokens.

\begin{proof}[Proof of Proposition~\ref{prop:heuristics}]
  Inserting the query edge changes neither the common neighbors nor their degrees.
  Hence the classical identity $\mathrm{RA}(u, v) = d_u^{+} ((P^{+})^{2})_{uv}$ \citep[Eq.~8]{liu2010localwalk}, together with $r_1(e_{uv}) = 1 / (d_u^{+} d_v^{+})$, gives the ratio of (i).
  Under (a), summing the vertex formula \eqref{eq:vertex-contribution} over the context tokens counts each common neighbor once, which gives (ii)(a).
  Under (b), summing the incident-edge formula \eqref{eq:incident-contribution} counts each common neighbor's two halves, which gives (ii)(b).
\end{proof}
Under either construction, deleting every token associated with a context vertex deletes that vertex's contribution.
Therefore, keeping every common neighbor suffices for exact recovery, even when private neighbors are dropped.

\subsection{Degree-normalized scores}

An endpoint token $t$ has relative walk probabilities $(1,0)$ at depth 0 after ordering and $(0,1/d_t^+)$ at depth 1 in the same columns, since $\rho_0(t,t)=1$, $\rho_1(t,t)=0$, $\rho_0(t,\bar t)=0$ and $\rho_1(t, \bar t)=1/d_t^+$.
Thus, the pair of endpoint tokens recovers the unordered degrees $d_u^-=d_u^+-1$ and $d_v^-=d_v^+-1$ on $G^-$.
Therefore, given $\mathrm{CN}=\mathrm{CN}(u,v)$, the following scores are fixed functions of the endpoint tokens' encodings:
\begin{equation}
  \mathrm{Jaccard}=\frac{\mathrm{CN}}{d_u^-+d_v^--\mathrm{CN}},\quad
  \mathrm{Salton}=\frac{\mathrm{CN}}{\sqrt{d_u^-d_v^-}},\quad
  \text{S\o rensen}=\frac{2\,\mathrm{CN}}{d_u^-+d_v^-},\quad
  \mathrm{PA}=d_u^-d_v^-,
\end{equation}
with zero assigned when a denominator vanishes.
On graphs of a fixed size these conventions extend continuously from the admissible inputs, as the common-neighbor indicators do.
The transformer can collect functions of the endpoint degrees along with the heuristic contributions.
For example, the sum and the product of the two degrees are determined by the sums of the degrees and of their squares.
Therefore, Theorem~\ref{thm:transformer} extends to these scores.

%% file: sections/appendix_transformer_computes_heuristics.tex
\section{An unmasked transformer computes the heuristics}
\label{app:transformer-proof}

Proposition~\ref{prop:heuristics} writes every $h_f$ as a sum over the context tokens, but a sum over a variable number of tokens is not obviously what an unmasked transformer computes.
This appendix shows that the model of Section~\ref{sec:model} can compute every $h_f$ from the tokens with no vertex identifiers, mask, or supplied token count, as Section~\ref{sec:contain} states.
We state the claim as a theorem, sketch the construction, and prove it, first for a plain transformer and then for the pre-norm architecture with RMS normalization and gated feed-forward layers.

\begin{theorem}[Transformer realization]
  \label{thm:transformer}
  Fix $n$, the invertible preprocessing of the walk probabilities, and a finite set $\mathcal{F}$ of weight functions.
  On simple undirected $n$-vertex graphs, retain the query edge, its endpoints, and either token coverage in Proposition~\ref{prop:heuristics}.
  For every $\epsilon>0$, a sufficiently wide unmasked transformer of the form in Section~\ref{sec:model}, in real arithmetic, with $|\mathcal{F}|$ output coordinates at the query-edge token approximates every $h_f$, $f \in \mathcal{F}$, uniformly to error at most $\epsilon$, and a scalar head selects any one score.
  No vertex identifiers, attention mask or bias, or supplied token count are required.
  RA alone requires no context tokens.
\end{theorem}

\paragraph{The construction in brief.}
A tokenwise network computes each token's heuristic contribution $\phi_f$ (Appendix~\ref{app:heuristic-proofs}) and the query indicator $q$.
The query edge is identifiable from its class and its depth-0 relative walk probabilities $(1/2,1/2)$, which no other edge token has.
With the attention logits set to zero, uniform attention over the $\ell$ tokens reads
\begin{equation}
  (\overline\phi_f,\overline q)
  =\left(\frac{1}{\ell}\sum_\tau\phi_f(\tau),\frac{1}{\ell}\right),
  \qquad h_f=\frac{\overline\phi_f}{\overline q},
  \label{eq:attention-sum}
\end{equation}
and a subsequent tokenwise network recovers the sum.
But the theorem guarantees that the model can represent the sums, not that training finds them at the experimental width or in finite precision.
Moreover, with a truncated context the sums recover the retained contributions alone, whereas RA and the depth-3 separation survive in the query-edge token.

\paragraph{Proof.}

The theorem quantifies over every simple undirected graph on a fixed number $n$ of vertices, every allowed query, and every retained token set that satisfies the coverage assumption.
The preprocessing is fixed across this domain rather than refitted for each graph.
We ignore the attributes by setting their projections to zero.
In a sufficiently wide input space, the class embeddings and the two class-specific projections preserve the class and all of its input coordinates, together with an additional constant coordinate.

\paragraph{Tokenwise maps.}
The admissible structural rows form a finite set, so any well-defined map on them has a continuous extension to compact neighborhoods of those rows.
The vertex and incident-edge formulas of Appendix~\ref{app:heuristic-proofs} are such maps, since identical rows give identical contributions.
The query indicator is the class-conditioned predicate $q(\tau)=[\tau\text{ is an edge token and }\rho_0(\tau,u)=\rho_0(\tau,v)=1/2]$.
Only the query edge satisfies it in a simple graph, so $\sum_\tau q(\tau)=1$.
A tokenwise feed-forward network can approximate the vector $((\phi_f)_{f\in\mathcal{F}},q)$ to arbitrary accuracy.
Thus, a first transformer block with its attention output set to zero writes this vector into reserved coordinates.

\paragraph{Aggregation and output.}
In a second block, setting the query and key projections to zero makes softmax attention uniform over the actual segment.
The value and output projections write the means of these coordinates into a fresh group of coordinates, whose residual input is zero.
There are at most $\ell_{\max}=n+\binom n2$ distinct vertex and edge tokens, so the exact mean of the query indicator is at least $1/\ell_{\max}$.
Division by that mean is continuous on a compact neighborhood bounded away from zero, and there the second block's feed-forward network approximates the vector of ratios in \eqref{eq:attention-sum}.
For example, errors smaller than $1/(2\ell_{\max})$ in the indicator mean keep the approximate denominator positive.
Uniform continuity and the finite number of coordinates let the preceding approximation errors be chosen so that the final error is at most $\epsilon$ for every admissible query.
A scalar scoring head can select any coordinate, and parallel heads give the simultaneous version of the theorem.
Any additional blocks may be identities.
For RA without context, a tokenwise network approximates $r_2(e_{uv})/r_1(e_{uv})$ directly at the query-edge token, where $r_1(e_{uv})\ge 1/(n-1)^2$.

\paragraph{RMS normalization and gated feed-forward layers.}
The construction also applies to the pre-norm architecture of Section~\ref{sec:model} (Appendix~\ref{app:architecture}).
Reserve a coordinate with value $\kappa>0$, supplied identically by both class embeddings, and set every residual update to that coordinate to zero.
For a hidden vector $(\kappa,z)$ of width $d_{\mathrm{model}}$ with bounded $z$, the RMS-normalized nonconstant coordinates, multiplied by $\kappa/\sqrt{d_{\mathrm{model}}}$, converge uniformly to $z$ as $\kappa$ grows, and the constant coordinate converges to $\sqrt{d_{\mathrm{model}}}$.
Linear weights can absorb this fixed scale, and the nearly constant coordinate supplies the biases a tokenwise network needs.
The same argument handles the final RMS normalization and the linear scoring head.
A gated feed-forward layer can approximate an ordinary SiLU network by using its linear branch as a constant and its activated branch for the hidden units.
SiLU is continuous and nonpolynomial, so its networks approximate continuous functions on compact sets \citep{leshno1993nonpolynomial}.
Choose the tokenwise approximants first, and then take $\kappa$ large enough that the normalization's perturbations fall within their error margins.
Thus, the normalization loses none of the token-count information this construction needs.
This is an existence argument in real arithmetic, not a guarantee of conditioning or of finite-precision behavior, and it gives no bound matching the experimental width.

General results on the approximation power of transformers give broader context \citep{yun2020universal}.
Beyond them, the construction supplies the two things this claim needs, namely the sum over a variable number of tokens and the query marker.

%% file: sections/appendix_depth_three_separates.tex
\section{Depth 3 refines the heuristics}
\label{app:strict-proof}

Appendices~\ref{app:heuristic-proofs} and~\ref{app:transformer-proof} show that the encodings contain the degree-weighted common-neighbor heuristics.
This appendix shows that they contain more, by proving Proposition~\ref{prop:strict} on the two graphs of Figure~\ref{fig:heuristic-separation}.
Then it says what the depth-3 return measures and describes the exact-arithmetic check of the identities of Appendices~\ref{app:heuristic-proofs} to~\ref{app:strict-proof}.

\propstrict*

\input{figures/heuristic_separation}

Let $G_j^-$ have vertices $\{0,\ldots,7,c\}$, cycle edges $\{i,i+1\bmod 8\}$, and edges $\{0,c\},\{j,c\}$, with query $(0,j)$, for $j\in\{3,4\}$.
Both graphs have 9 vertices and 10 edges, identical degree multisets, endpoint degrees three, and one common neighbor of degree two.
Therefore, they agree on every $h_f$, including nonzero CN, AA, and RA, and on the degree-normalized scores of Appendix~\ref{app:heuristic-proofs}.

In $G_j^+$, both endpoints have degree four, and each of their three other neighbors has degree two.
Every length-3 walk from $0$ to $j$ that uses the inserted edge is of one of three kinds, $0,x,0,j$ with $x\ne j$, $0,j,y,j$ with $y\ne0$, or $0,j,0,j$.
There are three walks of each of the first two kinds and one of the last.
After dividing by $d_j^+=4$, their total is
\begin{equation}
  3\frac{1}{4\cdot2\cdot4\cdot4}
  +3\frac{1}{4\cdot4\cdot2\cdot4}
  +\frac{1}{4\cdot4\cdot4\cdot4}
  =\frac{13}{256}.
\end{equation}
For $j=3$ the only other length-3 walk is $0,1,2,3$, of normalized weight $1/(4\cdot2\cdot2\cdot4)=1/64$, and for $j=4$ there is none.
This gives the two values $17/256$ and $13/256$ of Figure~\ref{fig:heuristic-separation}.
The difference lies in the query-edge token's own encoding.
And both graphs have the same $n$, so neither the graph size, the token count, nor a different preprocessing scale explains it.
Taking the disjoint union of $G_3^-$ and $G_4^-$ gives the same separation for two queries within one fixed graph, since inserting either query leaves its component's walk probabilities as calculated above.

\paragraph{What depth 3 measures.}
The return $r_3(e_{uv})$ includes backtracking walks as well as simple three-step paths.
A simple three-step path between the endpoints closes a four-cycle once the query edge is inserted, but $r_3(e_{uv})$ is not a pure four-cycle count.
The example matches the backtracking contribution between the two graphs, so the difference is the path contribution alone.
Thus, the example proves that the depth-3 return strictly refines the family $h_f$.
It does not assert that walk probabilities recover arbitrary motifs or every path-based heuristic.

\paragraph{Finite verification.}
We check the identities in exact rational arithmetic with the accompanying \texttt{check\_heuristic\_identities.py}, on every simple graph of up to five vertices, covering both states of the query edge, isolated vertices, both token sets, $\delta = 2$ and $\delta = 4$, and the ordering of the endpoint sequences.
It also verifies the separation pair and the averaging identity of the query marker.
These finite checks support the algebra, whereas the proofs of Appendices~\ref{app:heuristic-proofs} to~\ref{app:strict-proof} establish the general statements.

%% file: figures/heuristic_separation.tex
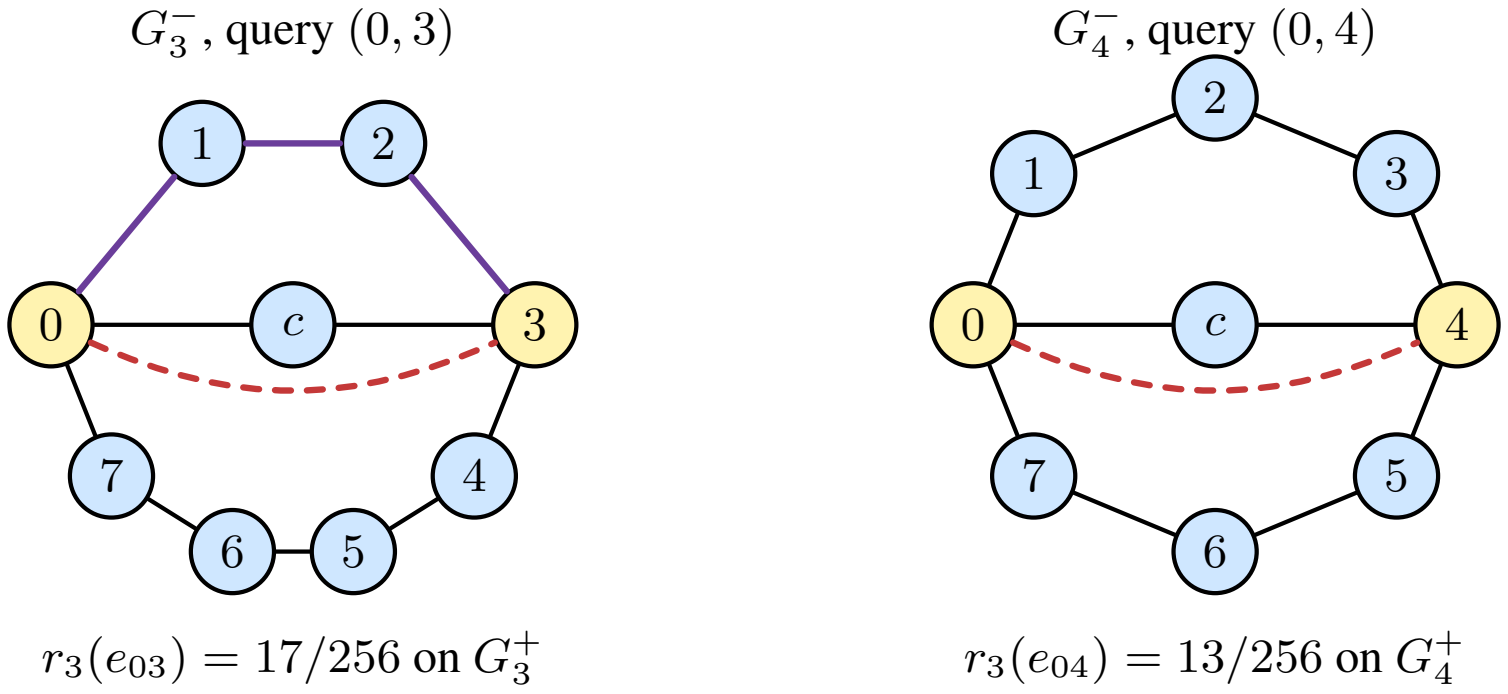
\begin{figure}[H]
  \centering
  \begin{tikzpicture}[x=1cm,y=1cm]
    \begin{scope}
      \node[query vertex] (a0) at (-1.6,0) {$0$};
      \node[vertex] (a1) at (-0.6,1.2) {$1$};
      \node[vertex] (a2) at (0.6,1.2) {$2$};
      \node[query vertex] (a3) at (1.6,0) {$3$};
      \node[vertex] (a4) at (1.2,-1.0) {$4$};
      \node[vertex] (a5) at (0.4,-1.5) {$5$};
      \node[vertex] (a6) at (-0.4,-1.5) {$6$};
      \node[vertex] (a7) at (-1.2,-1.0) {$7$};
      \node[vertex] (ac) at (0,0) {$c$};
      \draw[walk edge] (a0)--(a1)--(a2)--(a3);
      \draw[edge] (a3)--(a4)--(a5)--(a6)--(a7)--(a0) (a0)--(ac)--(a3);
      \draw[negative edge] (a0) to[bend right=24] (a3);
      \node[anchor=south] at (0,1.65) {$G_3^-$, query $(0,3)$};
      \node[anchor=north] at (0,-1.9) {$r_3(e_{03}) = 17/256$ on $G_3^+$};
    \end{scope}
    \begin{scope}[xshift=6.1cm]
      \node[query vertex] (b0) at (-1.6,0) {$0$};
      \node[vertex] (b1) at (-1.2,1.0) {$1$};
      \node[vertex] (b2) at (0,1.5) {$2$};
      \node[vertex] (b3) at (1.2,1.0) {$3$};
      \node[query vertex] (b4) at (1.6,0) {$4$};
      \node[vertex] (b5) at (1.2,-1.0) {$5$};
      \node[vertex] (b6) at (0,-1.5) {$6$};
      \node[vertex] (b7) at (-1.2,-1.0) {$7$};
      \node[vertex] (bc) at (0,0) {$c$};
      \draw[edge] (b0)--(b1)--(b2)--(b3)--(b4)--(b5)--(b6)--(b7)--(b0) (b0)--(bc)--(b4);
      \draw[negative edge] (b0) to[bend right=24] (b4);
      \node[anchor=south] at (0,1.65) {$G_4^-$, query $(0,4)$};
      \node[anchor=north] at (0,-1.9) {$r_3(e_{04}) = 13/256$ on $G_4^+$};
    \end{scope}
  \end{tikzpicture}
  \caption{Two queries that no degree-weighted common-neighbor score can tell apart (Proposition~\ref{prop:strict}).
    Both have endpoint degrees three and the same unique common neighbor $c$, of degree two, so CN is $1$, AA is $1/\log2$, RA is $1/2$, and every $h_f$ equals $f(2)$.
    The dashed query edge is inserted before the walk encodings are computed.
    The line under each graph gives its query edge's depth-3 return on $G_j^+$.
  The purple three-step path is the walk the left query has and the right one lacks, and it adds $1/64$ to the left query's return.}
  \label{fig:heuristic-separation}
\end{figure}

%% file: sections/appendix_shortcut.tex
\section{Editable RWPE removes a shortcut a model can learn}
\label{sec:leak}

This appendix shows why every encoding Vephormer reads is its value on $G^{+}$ rather than on the given graph $G$.
Encodings read on $G$ leak the state of the query edge, and a model can learn that leak as the shortcut of Section~\ref{sec:canonical}.
The first subsection shows the leak exactly on a constructed graph.
The second measures what Vephormer loses when its encodings are read on $G$ and what it keeps when they are corrected onto $G^{+}$, and Appendix~\ref{app:gcn} does the same for a GCN.

\subsection{The leak on a constructed graph}

\input{figures/leak_toy}

Let $G^{+}$ have the five vertices $u$, $v$, $c$, $p_{u}$, and $p_{v}$ and the five edges $\{u, v\}$, $\{u, c\}$, $\{v, c\}$, $\{u, p_{u}\}$, and $\{v, p_{v}\}$, so that the query $(u, v)$ has one common neighbor $c$ and one private neighbor on each side (Figure~\ref{fig:leak}).
For a training positive the given graph is $G = G^{+}$, since the query edge is one of its edges.
For a negative, and for a held-out positive, it is $G = G^{-} = G^{+} - (u, v)$.
Hence $d_{u}$ is 3 on $G^{+}$ and 2 on $G^{-}$, and every walk probability that a token reads differs between the two.
At depth 1, $(P)_{uv}$ is $1/d_{u} = 1/3$ for a positive and $0$ for a negative.
At depth 2, $(P^{2})_{uv}$ sums the walk through $c$ alone, which is $\frac{1}{3} \cdot \frac{1}{2} = \frac{1}{6}$ on $G^{+}$ and $\frac{1}{2} \cdot \frac{1}{2} = \frac{1}{4}$ on $G^{-}$.
The return $(P^{2})_{uu}$ sums the walks out to $c$, $p_{u}$, and $v$ and back, which is $\frac{1}{6} + \frac{1}{3} + \frac{1}{9} = \frac{11}{18}$ on $G^{+}$, whereas on $G^{-}$ the walk through $v$ is missing and the others are heavier, $\frac{1}{4} + \frac{1}{2} = \frac{3}{4}$.
The two-step walk $u \to v \to p_{v}$ crosses the query edge, so $(P^{2})_{u p_{v}}$ is $\frac{1}{3} \cdot \frac{1}{3} = \frac{1}{9}$ on $G^{+}$ and $0$ on $G^{-}$.
Last, the query-edge token's depth-1 return $(P)_{uv} / d_{v}$ is $\frac{1}{9}$ on $G^{+}$ and $0$ on $G^{-}$.

Thus, the depth-1 entry alone separates the training set perfectly, and a model reaches near-zero training loss by reading it.
But at test time every positive is absent from $G$, so the entry reads zero for all of them, and the model ranks them as negatives.
The deeper entries leak the same way, through the endpoints' degrees and through every walk that crosses the edge.
Read on $G^{+}$, by contrast, the negative's entries are the positive's, the last column of Figure~\ref{fig:leak}, so the two cases can differ only through the rest of the neighborhood.

SEAL and PENCIL close the leak by deleting the edge from each extracted subgraph.
This works because they compute their structural inputs inside the subgraph, once per query.
But walks computed once on the whole graph cannot be edited that way.
Instead, Propositions~\ref{prop:correction} and~\ref{prop:invariance} replace the deletion, with the same exactness, for the whole graph's walk probabilities.

\subsection{Vephormer with its encodings read on \texorpdfstring{$G$}{G}}
\label{app:leak-vephormer}

Table~\ref{tab:leak} trains Vephormer three times, with no walk encoding at any token, with every encoding read on $G$, and with every encoding corrected onto $G^{+}$.
Each version is the reported configuration otherwise, trained without graph dropout, so that its versions differ in the encodings alone.
The reported configuration adds graph dropout on the Planetoid graphs (Appendix~\ref{app:runs}), so the scores here differ from those of Table~\ref{tab:results}.

\input{tables/leak}

\paragraph{Read on $G$, the encodings cost Vephormer on the Planetoid graphs.}
Vephormer's training loss falls to nearly zero on every Planetoid graph.
Its test MRR falls by 1.73, 10.81, and 7.46 points against the corrected encodings on cora, citeseer, and pubmed, and its validation MRR by 1.27, 12.43, and 6.52, and it is lower on every seed.
On citeseer and pubmed it falls below its scores with no walk encoding, so there the shortcut costs more than the encodings give.
For this reason, every encoding a token of Vephormer reads is its value on $G^{+}$.
We checked each one against the kernels run on the edited graph.

\paragraph{Corrected, the encodings raise Vephormer's scores on every graph.}
Against no walk encoding, the corrected encodings raise Vephormer's validation and test MRR by 2.85 and 1.89 points on cora, 1.45 and 0.40 on citeseer, and 3.18 and 3.51 on pubmed.
On citeseer the two gains lie within about one standard deviation over seeds.

%% file: figures/leak_toy.tex
\begin{figure}[t]
  \centering
  \begin{minipage}[c]{0.40\textwidth}
    \centering
    \begin{tikzpicture}[x=1cm,y=1cm]
      \node[query vertex] (u) at (0,0) {$u$};
      \node[query vertex] (v) at (2.6,0) {$v$};
      \node[vertex] (c) at (1.3,1.2) {$c$};
      \node[vertex] (pu) at (-1.2,-0.9) {$p_u$};
      \node[vertex] (pv) at (3.8,-0.9) {$p_v$};
      \draw[edge] (u)--(c) (v)--(c) (u)--(pu) (v)--(pv);
      \draw[positive edge] (u) -- (v);
      \node[font=\scriptsize,text=positive,anchor=north] at (1.3,-0.12) {query edge $e_{uv}$};
    \end{tikzpicture}
  \end{minipage}\hfill
  \begin{minipage}[c]{0.57\textwidth}
    \centering
    \small
    \setlength{\tabcolsep}{4pt}
    \begin{tabular}{lccc}
      \toprule
      entry            & positive, on $G$ & negative, on $G$ & either, on $G^{+}$ \\
      \midrule
      $d_u$            & $3$              & $2$              & $3$ \\
      $(P)_{uv}$       & $1/3$            & $0$              & $1/3$ \\
      $(P^2)_{uv}$     & $1/6$            & $1/4$            & $1/6$ \\
      $(P^2)_{uu}$     & $11/18$          & $3/4$            & $11/18$ \\
      $(P^2)_{u p_v}$  & $1/9$            & $0$              & $1/9$ \\
      $(P)_{uv} / d_v$ & $1/9$            & $0$              & $1/9$ \\
      \bottomrule
    \end{tabular}
  \end{minipage}
  \caption{The leak on a constructed graph of five vertices.
    A query $(u, v)$ has one common neighbor $c$ and one private neighbor each, $p_u$ and $p_v$, and is drawn with the query edge $e_{uv}$ added, as on $G^{+}$.
    On $G$ the edge is present for a training positive and absent for a negative or a held-out positive.
    Below the degree of $u$, each row is an entry of a power of $P$ on the graph its column names.
    By Proposition~\ref{prop:incidence} these are entries of the incidence walk, namely the return of the vertex token $u$, the relative walk probabilities between the tokens, and, in the last row, the query-edge token's depth-1 return.}
  \label{fig:leak}
\end{figure}

%% file: tables/leak.tex
\begin{table}[H]
  \centering
  \footnotesize
  \setlength{\tabcolsep}{3pt}
  \caption{Vephormer with no walk encoding, with its encodings read on $G$, and with them corrected onto $G^{+}$, without graph dropout, over seeds \seeds{0}{4}.
    The scores are HeaRT MRR as mean$_{\pm\text{std}}$, and the loss is the training loss at the last epoch.}
  \label{tab:leak}
  \resizebox{\linewidth}{!}{%
  \begin{tabular}{lccccccccc}
    \toprule
                & \multicolumn{3}{c}{no walk encoding} & \multicolumn{3}{c}{read on $G$} & \multicolumn{3}{c}{corrected onto $G^{+}$} \\
    \cmidrule(lr){2-4}\cmidrule(lr){5-7}\cmidrule(lr){8-10}
    graph       & valid (\%) & test (\%) & loss & valid (\%) & test (\%) & loss & valid (\%) & test (\%) & loss \\
    \midrule
    cora        & 15.99$_{\pm\!1.30}$ & 15.19$_{\pm\!0.72}$ & 0.010 & 17.57$_{\pm\!0.34}$ & 15.35$_{\pm\!0.37}$ & 0.0001 & 18.84$_{\pm\!1.07}$ & 17.08$_{\pm\!0.29}$ & 0.011 \\
    citeseer    & 26.37$_{\pm\!0.43}$ & 24.84$_{\pm\!0.64}$ & 0.006 & 15.39$_{\pm\!0.67}$ & 14.43$_{\pm\!0.32}$ & 0.0001 & 27.82$_{\pm\!1.44}$ & 25.24$_{\pm\!0.71}$ & 0.007 \\
    pubmed      & 7.93$_{\pm\!0.44}$ & 8.50$_{\pm\!0.37}$ & 0.009 & 4.59$_{\pm\!0.20}$ & 4.55$_{\pm\!0.26}$ & 0.0000 & 11.11$_{\pm\!0.50}$ & 12.01$_{\pm\!0.23}$ & 0.018 \\
    \bottomrule
  \end{tabular}}
\end{table}

%% file: sections/appendix_gcn.tex
\section{RWPE with GCN}
\label{app:gcn}

This appendix gives editable RWPE to a GCN link predictor, a model with no transformer, and measures it in the three situations of Appendix~\ref{app:leak-vephormer}, with no walk encoding, with the encodings read on $G$, and with them corrected onto $G^{+}$.

\subsection{How we build the GCN}

The GCN is the GCN link predictor of the HeaRT benchmark \citep{heart2023}, with HeaRT's tuned hyperparameters for each graph.
Its encoder applies GCN layers \citep{kipf2017gcn} of width 256 to the vertex attributes as given, with a ReLU and dropout between layers, one layer on the Planetoid graphs and three on ogbl-collab and ogbl-ppa.
Its decoder is HeaRT's MLP over the endpoints' product $h_{u} \odot h_{v}$, with ReLU and dropout, with two hidden layers of width 256 on cora, ogbl-collab, and ogbl-ppa and one on citeseer and pubmed.
The dropout is 0.5 on cora and citeseer, 0.3 on pubmed and ogbl-ppa, and 0 on ogbl-collab.
On the Planetoid graphs, each training batch's positive edges are removed from the graph the encoder convolves over, as in HeaRT's training loop.
On ogbl-collab and ogbl-ppa the encoder convolves over the whole training graph at every step, as in HeaRT's loop for those graphs.
On ogbl-collab, the test pairs read the training graph with the validation edges added, as in HeaRT's setting for that graph.

We train the GCN in our trainer, with Adam at a constant learning rate, 0.001 on cora and ogbl-collab and 0.01 on the other graphs, and a weight decay of $10^{-7}$ on citeseer and none elsewhere.
A batch holds HeaRT's 1,024 positives on the Planetoid graphs and 65,536 on ogbl-collab and ogbl-ppa, beside as many negatives.
Our sampler draws the negatives uniformly among the training graph's non-edges every epoch, from a pool of eight per positive on ogbl-collab and ogbl-ppa.
The gradients are clipped at norm 1, the forward pass runs in bf16 arithmetic, and each GCN layer's weight starts Xavier-uniform with a zero bias, as in HeaRT's implementation.
On every graph a run stops after 32 epochs without a gain in validation, in place of HeaRT's stopping rule.
A run trained under HeaRT's longer stop is read from its training history at the epoch where the shorter one would have stopped it.
No run uses graph dropout.

\subsection{How editable RWPE enters the GCN}

The GCN reads walk encodings only for the query pair, the query edge's relative encodings to its endpoints $u$ and $v$ at depths 0 to 3, the same ones Vephormer's query-edge token reads (Section~\ref{sec:cells}).
They are walk probabilities between $u$ and $v$ (Proposition~\ref{prop:heuristics}), which a model over vertices alone can also be given, so this appendix tests editable RWPE and not incidence RWPE, whose encodings of the other edges the GCN does not read.
They are standardized and projected linearly as the query-edge token's encodings are in Vephormer (Appendix~\ref{app:architecture}), and the projection $h_{e}$ enters the decoder beside the endpoints' product, which reads $[h_{u} \odot h_{v},\, h_{e}]$.
The encoder and the decoder are otherwise unchanged.
With no walk encoding, the decoder reads $h_{u} \odot h_{v}$ alone, so the model is HeaRT's GCN.
Read on $G$, the encodings are the walk probabilities of the given graph, so a training positive's encodings show its own edge.
Corrected onto $G^{+}$, they are the walk probabilities of the graph with the query edge added, carried there by Proposition~\ref{prop:correction}, so a training positive and a held-out pair read the same graph.
Without the correction, exact encodings on each query's $G^{+}$ would need the walks recomputed for every query, $K$ sparse products over the whole graph each, whereas the correction adds $O(K^{2})$ arithmetic per query to walks computed once on $G$ (Corollary~\ref{cor:cost}).

\subsection{Results}

Table~\ref{tab:gcn} gives the GCN in the three situations on the Planetoid graphs, ogbl-collab, and ogbl-ppa.

\input{tables/gcn}

\paragraph{With no walk encoding, the GCN scores near HeaRT's GCN.}
Its test scores lie within 0.56 points of HeaRT's GCN in Table~\ref{tab:results} on the Planetoid graphs, and 1.87 and 2.74 points below it on ogbl-collab and ogbl-ppa.

\paragraph{Read on $G$, the encodings cost the GCN on every graph.}
The GCN's training loss falls to at most 0.003 on every graph, and it scores below both its other versions on validation and test.
Against the corrected encodings, its test score falls by 10.80, 14.98, and 8.40 points of MRR on cora, citeseer, and pubmed, 4.62 points of Hits@50 on ogbl-collab, and 37.45 points of Hits@100 on ogbl-ppa, and its validation score by 9.31, 12.25, 7.38, 6.58, and 38.32 points.
On ogbl-collab the GCN trains on the edges of the graph its encodings read, so every training positive shows its own edge there, and the encodings read on $G$ cost it as on the other graphs.

\paragraph{Corrected, the encodings leave the GCN level on cora and citeseer and raise it on the larger graphs.}
On cora and citeseer the corrected encodings leave the GCN within about one standard deviation of its version with no walk encoding, at most 0.89 points lower on validation and 0.50 on test.
On pubmed they raise its validation and test MRR by 5.24 and 5.47 points, on ogbl-collab its Hits@50 by 1.61 and 1.11, and on ogbl-ppa its Hits@100 by 10.41 and 11.81.
On ogbl-ppa both seeds gain, but the two corrected seeds lie 12.35 and 10.80 points apart on validation and test, so two seeds do not measure the size of the gain.

%% file: tables/gcn.tex
\begin{table}[H]
  \centering
  \footnotesize
  \setlength{\tabcolsep}{3pt}
  \caption{The GCN with no walk encoding, with the pair's walk encodings read on $G$, and with them corrected onto $G^{+}$, over seeds \seeds{0}{4}, on ogbl-ppa \seeds{0}{1}.
    The scores are HeaRT MRR on the Planetoid graphs, Hits@50 on ogbl-collab, and Hits@100 on ogbl-ppa, the last two under the original protocol, as mean$_{\pm\text{std}}$, each at the checkpoint selected under a stop after 32 epochs without a gain in validation, and the loss is the training loss at that stop.}
  \label{tab:gcn}
  \resizebox{\linewidth}{!}{%
  \begin{tabular}{lccccccccc}
    \toprule
                & \multicolumn{3}{c}{no walk encoding} & \multicolumn{3}{c}{read on $G$} & \multicolumn{3}{c}{corrected onto $G^{+}$} \\
    \cmidrule(lr){2-4}\cmidrule(lr){5-7}\cmidrule(lr){8-10}
    graph       & valid (\%) & test (\%) & loss & valid (\%) & test (\%) & loss & valid (\%) & test (\%) & loss \\
    \midrule
    cora        & 18.79$_{\pm\!0.78}$ & 17.17$_{\pm\!0.60}$ & 0.022 & 8.59$_{\pm\!0.77}$ & 5.87$_{\pm\!0.56}$ & 0.0000 & 17.90$_{\pm\!0.41}$ & 16.67$_{\pm\!0.19}$ & 0.027 \\
    citeseer    & 20.99$_{\pm\!0.50}$ & 21.54$_{\pm\!0.52}$ & 0.022 & 8.48$_{\pm\!0.45}$ & 6.32$_{\pm\!0.61}$ & 0.003 & 20.73$_{\pm\!0.55}$ & 21.30$_{\pm\!0.33}$ & 0.019 \\
    pubmed      & 6.83$_{\pm\!0.38}$ & 7.15$_{\pm\!0.47}$ & 0.038 & 4.69$_{\pm\!0.33}$ & 4.22$_{\pm\!0.35}$ & 0.0000 & 12.07$_{\pm\!0.68}$ & 12.62$_{\pm\!0.90}$ & 0.036 \\
    ogbl-collab & 54.33$_{\pm\!1.06}$ & 53.09$_{\pm\!1.38}$ & 0.042 & 49.36$_{\pm\!0.42}$ & 49.58$_{\pm\!0.39}$ & 0.0000 & 55.94$_{\pm\!0.65}$ & 54.20$_{\pm\!0.66}$ & 0.015 \\
    ogbl-ppa    & 28.98$_{\pm\!0.83}$ & 26.83$_{\pm\!2.48}$ & 0.039 & 1.07$_{\pm\!1.39}$ & 1.19$_{\pm\!1.56}$ & 0.0000 & 39.39$_{\pm\!8.73}$ & 38.64$_{\pm\!7.64}$ & 0.073 \\
    \bottomrule
  \end{tabular}}
\end{table}

%% file: sections/appendix_rank_two_correction.tex
\section{The rank-two correction for the query edge}
\label{app:correction}

This appendix proves Proposition~\ref{prop:correction}, the rank-two edit that carries the walks on $G$ onto each query's $G^{+}$, which Appendix~\ref{sec:leak} shows to be needed.

\propcorrection*

\begin{proof}[Proof of Proposition~\ref{prop:correction}]
  Row $t$ of $P^{+}$ is $(A_{t \cdot} + \mathbf{1}_{\bar{t}}^{\top}) / (d_t + 1)$, and every other row is unchanged.
  Subtracting $P_{t \cdot} = A_{t \cdot} / d_t$ gives $\Delta$.
  The telescoping sum $\sum_{j=0}^{k-1} (P^{+})^{k-1-j} (P^{+} - P) P^{j} = (P^{+})^{k} - P^{k}$ becomes \eqref{eq:correction} once $\Delta P^{j}$ is written row by row.
  The dependence follows by induction on $k$, since each $((P^{+})^{k-1-j})_{xt}$ is itself given by the identity at a smaller depth.
\end{proof}

%% file: sections/appendix_walk_polynomials.tex
\section{Other walk encodings under the same correction}
\label{app:walk-alternatives}

Editable RWPE is not specific to the walk powers that Vephormer reads.
This appendix shows that the correction of Proposition~\ref{prop:correction} carries every polynomial in the walk operator onto the query's graph $G^{+}$, at the same cost per token.
It then defines three such encodings that the literature uses in place of the powers, namely the Chebyshev polynomials, which change the basis of the powers, and a truncated personalized PageRank and a truncated heat kernel, which each sum a window into one coordinate, and it gives each in its corrected form.
Last, it compares the three with the walk powers on the Planetoid graphs and on Chameleon.

\subsection{Every polynomial in the walk operator is editable}

A token's encodings are entries of the walk powers $P^{k}$, each divided by a degree for an edge token (Corollary~\ref{cor:cells}), read over a window $W$ of depths.
An encoding in the same family replaces the powers by polynomials in $P$.
For a polynomial $p(z) = \sum_{k \in W} c_{k} z^{k}$ with fixed coefficients, its entry for the pair $(x, y)$ on $G^{+}$ is
\begin{equation*}
  p(P^{+})_{xy} = \sum_{k \in W} c_{k} \big((P^{+})^{k}\big)_{xy}.
\end{equation*}

\begin{proposition}[Walk polynomials are editable]
  \label{prop:polynomial-correction}
  Let $p(z) = \sum_{k \in W} c_{k} z^{k}$ with $\max W = K$.
  Then for every pair $(x, y)$ the entry $p(P^{+})_{xy}$ is a function of the uncorrected entries that Proposition~\ref{prop:correction} reads through depth $K$ and of $d_u$ and $d_v$, and given them it costs $O(K^{2})$ operations, as the powers themselves do.
  The same holds for an edge token's entries, which divide those of a vertex pair by a degree of $G^{+}$.
\end{proposition}
\begin{proof}
  Proposition~\ref{prop:correction} gives each $((P^{+})^{k})_{xy}$ for $k \le K$ from those entries in $O(K^{2})$ operations in all.
  The polynomial is a fixed linear combination of them, which adds $O(K)$ operations.
  An edge token's entries are such entries divided by a degree of $G^{+}$, which the query changes only at $u$ and $v$.
\end{proof}

Hence an encoding is editable at Vephormer's cost whenever it is a fixed linear combination of the walk powers through a finite depth.
A kernel that sums the powers without end, such as the resolvent $(I - (1 - \alpha) P)^{-1}$, enters only through its truncation.

\subsection{Three alternatives and their corrected forms}

Each alternative reads the same windows as the walk powers of the reported configuration, depths 1 to 3 for the returns and 0 to 3 for the relative encodings, and it differs only in how it combines the powers within a window.

\paragraph{Chebyshev polynomials.}
The polynomials $T_{0}(z) = 1$, $T_{1}(z) = z$, and $T_{k+1}(z) = 2 z T_{k}(z) - T_{k-1}(z)$ are bounded by one on $[-1, 1]$.
The spectrum of $P^{+}$ lies in $[-1, 1]$, since $P^{+}$ is similar to the symmetric matrix $(D^{+})^{-1/2} A^{+} (D^{+})^{-1/2}$, so $P^{+}$ needs no rescaling, and a window reads one coordinate $T_{k}(P^{+})_{xy}$ for each depth $k$ in it.

\paragraph{Truncated personalized PageRank.}
With restart probability $\alpha$, a window reads the single coordinate
\begin{equation*}
  \mathrm{PPR}_{\alpha}(P^{+})_{xy} = \sum_{k \in W} \alpha (1 - \alpha)^{k} \big((P^{+})^{k}\big)_{xy},
\end{equation*}
the personalized PageRank of $y$ from $x$, cut to the window.
We fix $\alpha = 0.15$, the usual default.

\paragraph{Truncated heat kernel.}
With diffusion time $t$, a window reads the single coordinate
\begin{equation*}
  H_{t}(P^{+})_{xy} = e^{-t} \sum_{k \in W} \frac{t^{k}}{k!} \big((P^{+})^{k}\big)_{xy},
\end{equation*}
the continuous-time walk's probability of being at $y$ at time $t$, cut to the window.
We fix $t = 1$.

\paragraph{What each keeps.}
The Chebyshev coordinates of a window are an invertible affine map of the powers' coordinates, so they carry the same information in other coordinates.
On a window from depth 0, such as the relative encodings' 0 to 3, the map is linear, since $T_{0}, \dots, T_{K}$ span the polynomials of degree at most $K$.
On the returns' window 1 to 3, $T_{2}(z) = 2 z^{2} - 1$ also reads the depth-0 entry $(P^{0})_{xy} = [x = y]$, a constant that needs no walk, so the map is affine, and it stays invertible, since each $T_{k}$ has leading coefficient $2^{k-1}$.
The truncated PageRank and heat kernel each project a window onto one coordinate, so they carry less, a weighted sum in place of the sequence.
All three are fixed linear combinations of the walk powers, so Proposition~\ref{prop:polynomial-correction} corrects each onto $G^{+}$ from the same walks on $G$, at the same cost.

\subsection{Experiments}

Table~\ref{tab:walk-alternatives} replaces the walk powers of the reported configuration with each alternative, every other setting kept.

\input{tables/walk_alternatives}

On the Planetoid graphs the alternatives tie with the walk powers, within 1.8 points of them on both splits, mostly within the spread over seeds.
On cora all three are level with them on test.
On citeseer all three read lower on test, by 0.8 to 1.4 points.
On pubmed all three read slightly above them on both splits.
On Chameleon all three read lower on test, by 6.2 to 11.3 points, the truncated PageRank the most.
Thus, the choice among these encodings of the same cost matters little on the Planetoid graphs, whereas on Chameleon the walk powers score highest on test.
There the two kernels that keep a single coordinate per window lose the most.

%% file: tables/walk_alternatives.tex
\begin{table}[H]
  \centering
  \footnotesize
  \setlength{\tabcolsep}{1.5pt}
  \caption{Alternative walk encodings in place of Vephormer's $P^{k}$ terms, MRR over seeds \seeds{0}{4}.
    RWPE gives each power $P^{k}$ of a window its own coordinate, as do the Chebyshev polynomials, whereas the truncated personalized PageRank and heat kernel each sum the window into one coordinate, with every other setting the reported configuration's.
    The first row is the reported configuration over the same five seeds, so its Planetoid cells differ from the 10-seed means of Table~\ref{tab:results}.
    The Planetoid graphs are under HeaRT's protocol, and each cell is mean$_{\pm\text{std}}$.
    Every Chameleon run averages its weights, as the reported configuration does there.}
  \label{tab:walk-alternatives}
  \resizebox{\linewidth}{!}{%
  \begin{tabular}{lr@{}lr@{}lr@{}lr@{}lr@{}lr@{}lr@{}lr@{}l}
    \toprule
    & \multicolumn{4}{c}{cora, MRR (\%)} & \multicolumn{4}{c}{citeseer, MRR (\%)} & \multicolumn{4}{c}{pubmed, MRR (\%)} & \multicolumn{4}{c}{Chameleon, MRR (\%)} \\
    \cmidrule(lr){2-5}\cmidrule(lr){6-9}\cmidrule(lr){10-13}\cmidrule(lr){14-17}
    walk encoding & \multicolumn{2}{c}{valid} & \multicolumn{2}{c}{test} & \multicolumn{2}{c}{valid} & \multicolumn{2}{c}{test} & \multicolumn{2}{c}{valid} & \multicolumn{2}{c}{test} & \multicolumn{2}{c}{valid} & \multicolumn{2}{c}{test} \\
    \midrule
    RWPE (Vephormer) & 18.94 & $_{\pm\!1.24}$ & 17.65 & $_{\pm\!1.15}$ & 28.04 & $_{\pm\!1.10}$ & 27.09 & $_{\pm\!0.61}$ & 10.51 & $_{\pm\!0.34}$ & 11.38 & $_{\pm\!0.63}$ & 91.51 & $_{\pm\!1.50}$ & 88.27 & $_{\pm\!3.20}$ \\
    Chebyshev basis & 18.71 & $_{\pm\!0.72}$ & 17.27 & $_{\pm\!0.68}$ & 28.08 & $_{\pm\!0.74}$ & 25.81 & $_{\pm\!1.39}$ & 10.90 & $_{\pm\!0.36}$ & 11.76 & $_{\pm\!0.37}$ & 91.52 & $_{\pm\!0.90}$ & 82.04 & $_{\pm\!8.61}$ \\
    PageRank, $\alpha = 0.15$ & 20.08 & $_{\pm\!0.40}$ & 18.00 & $_{\pm\!0.62}$ & 26.28 & $_{\pm\!0.81}$ & 26.31 & $_{\pm\!1.05}$ & 10.72 & $_{\pm\!0.17}$ & 11.58 & $_{\pm\!0.40}$ & 88.56 & $_{\pm\!0.81}$ & 76.97 & $_{\pm\!6.08}$ \\
    heat kernel, $t = 1$ & 20.13 & $_{\pm\!0.76}$ & 17.46 & $_{\pm\!0.76}$ & 26.45 & $_{\pm\!0.83}$ & 25.66 & $_{\pm\!1.52}$ & 11.08 & $_{\pm\!0.28}$ & 11.70 & $_{\pm\!0.48}$ & 88.04 & $_{\pm\!2.03}$ & 79.81 & $_{\pm\!6.40}$ \\
    \bottomrule
  \end{tabular}%
  }
\end{table}

%% file: sections/appendix_query_tokens.tex
\section{The query's tokens: distance and budget}
\label{app:token-budget}

This appendix defines the token set of Section~\ref{sec:tokens} exactly.
It gives the token set as a distance on the incidence graph of a ball around the query and defines the walk mass that ranks the ball's vertices where a budget binds.
Then it proves that the token set and its encodings do not depend on the state of the query edge, and it lists the steps from a query to its encoded tokens.

\paragraph{The ball and the distance.}
For a query $(u, v)$ and a radius $\gamma \ge 1$, the ball $\mathcal{B}_{\gamma}(u, v)$ is the subgraph of $G^{+}$ induced by the vertices within distance $\gamma$ of $u$ or $v$, which holds the query edge.
Since an edge between $u$ and $v$ shortens no path to the pair $\{u, v\}$, these distances are the same on $G$, $G^{-}$, and $G^{+}$.
The token set at a distance $\delta \ge 1$ is
\begin{equation}
  \mathcal{T}_{\gamma, \delta}(u, v) = \big\{\tau \in V(\mathcal{B}_{\gamma}) \sqcup E(\mathcal{B}_{\gamma}) : \operatorname{dist}_{\mathcal{L}(\mathcal{B}_{\gamma})}(e_{uv}, \tau) \le \delta\big\},
  \label{eq:token-set}
\end{equation}
where $\mathcal{L}(\mathcal{B}_{\gamma})$ is the incidence graph of $\mathcal{B}_{\gamma}$.
We call $2\delta$ the extent, the name the code and the configurations use.
On the ball's vertices and edges this distance equals the distance in $\mathcal{L}(G^{+})$, which Section~\ref{sec:tokens} uses, since a shortest path from the query edge to any of them stays inside the ball.
In $\mathcal{L}(G^{+})$ a vertex at distance $j$ from $\{u, v\}$ lies at distance $2j + 1$ from the query edge, and an edge leaving $\mathcal{B}_{\gamma}$ at distance $2\gamma + 2$.
Hence for $\delta \le 2\gamma + 1$ the token set is the whole distance-$\delta$ neighborhood of the query edge in $\mathcal{L}(G^{+})$, and a larger distance adds only what lies within the ball.

Every configuration of this paper uses the one-hop ball, $\gamma = 1$, and distances up to $\delta = 4$.
Write $B = (N(u) \cup N(v)) \setminus \{u, v\}$ for the neighbors of the endpoints, each $x \in B$ with its two incidence bits $[x \sim u]$ and $[x \sim v]$, so that $\mathcal{B}_{1} = G^{+}[\{u, v\} \cup B]$.
In $\mathcal{L}(\mathcal{B}_{1})$ the query edge is at distance one from $u$ and $v$, two from an edge joining an endpoint to $B$, three from a vertex of $B$, and four from an edge within $B$.
Hence $\mathcal{T}_{1, 1}$ is the query tokens, $\mathcal{T}_{1, 2}$ adds the edges incident to $u$ or $v$, $\mathcal{T}_{1, 3}$ the vertices of $B$, and $\mathcal{T}_{1, 4}$ is the whole of $\mathcal{L}(\mathcal{B}_{1})$.
Where a budget binds, $B$ is first cut to the vertices it keeps, and an edge is kept only with both of its endpoints.

\paragraph{The walk mass.}
Where a budget of $\beta$ vertices binds, the vertices of $B$ are ranked by the mass of the closed walks from an endpoint that each of them lies on,
\begin{equation}
  \begin{aligned}
    \mu(x) = {} & \frac{[x \sim u] + [x \sim v]}{d_x} + \frac{[x \sim u]\,[x \sim v]}{d_x} \\
    & + \frac{1}{d_x} \sum_{y \in B} [x \sim y] \,\frac{[x \sim u]\,[y \sim v] + [x \sim v]\,[y \sim u]}{d_{y}},
  \end{aligned}
  \label{eq:mass}
\end{equation}
whose three terms are three kinds of closed walk from an endpoint that pass through $x$ and meet $u$ and $v$ only at their ends: the walk $u, x, u$ or $v, x, v$ that steps out to $x$ and back, the triangle $u, x, v, u$, counted once, and the four-cycle $u, x, y, v, u$ or $v, x, y, u, v$ through an edge $\{x, y\}$ inside the ball that joins the two sides.
The last two return to their start through the query edge, whereas the first does not use it.
Each walk is weighted by its random-walk probability with the factors $1/d_u$ and $1/d_v$ of its steps from the endpoints dropped, so that it weighs the inverse degrees of the vertices of $B$ it leaves.
On a neighbor of one endpoint with no edge to the other endpoint or its neighbors only the first term is nonzero, and the mass is $1/d_x$, the resource-allocation weight of $x$.
Hence, where $B$ holds no edge joining the two sides, these neighbors are ranked in the resource-allocation order.
A common neighbor collects the first term from both endpoints and the triangle once besides, and so has at least three times the mass of a one-sided neighbor of the same degree with no edge to the other side, and an edge joining the two sides raises the mass of both its ends.
Thus, the mass favors common neighbors and the vertices on edges between the two sides without a hand-written rule.
But it does not guarantee that every common neighbor outranks every one-sided neighbor, since a one-sided neighbor of low degree or with many edges to the other side can outrank a common neighbor of high degree.
At evaluation we keep the top of the list, whereas in training the same weights draw the set without replacement, each draw in proportion to the mass among the vertices left.
As a result, the training cut is a weighted sample.
The cut proceeds in two stages.
The first two terms, which need only the incidence bits and the degrees, keep $2\beta$ vertices, and then the full mass, its last term summed over the edges among these, keeps $\beta$, so that the search for the edges inside $B$ stays linear in the degrees of the kept vertices.
An edge token survives only while both its endpoints do.
Where no budget binds, as on the Planetoid graphs, nothing is cut, and the token set is a function of the graph and the query alone.

With or without a cut, the input does not depend on whether the query edge is in $G$, which is what removes the leak of Appendix~\ref{sec:leak}.

\begin{proposition}[Invariance to the state of the query edge]
  \label{prop:invariance}
  Let $G^{-} = G - (u, v)$.
  The token set of a query $(u, v)$, every encoding its tokens carry, and every other input of the model, conditional on fixed attributes, preprocessing, and sampling randomness, are functions of $(G^{-}, u, v)$, whether or not $(u, v)$ is an edge of $G$, so a training positive on $G$ and the same pair held out of $G^{-}$ are one input.
\end{proposition}
\begin{proof}
  The ball, its bits, its degrees, and the mass \eqref{eq:mass} exclude the other endpoint from each neighborhood, and so they read $G^{-}$.
  The query edge is a token in either case, every encoding is read on $G^{+} = G^{-} + (u, v)$, and the attributes are the dataset's.
\end{proof}

\paragraph{Batches and the algorithm.}
The tokens of a batch are one flat list with segment offsets.
Attention runs per segment on a variable-length flash kernel, so a batch costs the sum of its balls' sizes rather than a rectangle padded to the largest ball.
Algorithm~\ref{alg:query} lists the steps from the query to its encoded tokens.

\begin{algorithm}[t]
  \caption{The tokens of a query $(u, v)$ and their encodings, every probability exact on $G^{+}$}
  \label{alg:query}
  \begin{algorithmic}[1]
    \Require $G$ with walk operator $P$ and degrees $d$; largest power $K$; context budget $\beta$; the distance $\delta$;
    tables $\mathrm{ret}_V[x,k]=(P^k)_{xx}$ and $\mathrm{ret}_E[\{a,b\},
    k]=(P^k)_{ab}/d_b$ for existing edges and $k\in[1,K]$
    \State $\mathrm{row}_t\gets(\mathbf{1}_t^\top P^j)_{j\in[0,K]}$ for $t\in\{u,
    v\}$ \Comment{batched over query endpoints}
    \State $B\gets(N(u)\cup N(v))\setminus\{u,v\}$; compute its incidence bits and mass $\mu$ from \eqref{eq:mass}
    \State retain up to $\beta$ vertices: highest mass at evaluation, weighted sampling in training
    \State tokens $\gets e_{uv},u,v$, then retained ball vertices and induced edges within distance $\delta$
    \State $d_t^+\gets d_t+[(u,v)\notin E]$ for $t\in\{u,v\}$; other degrees unchanged
    \ForAll{tokens $\tau$}
    \State gather base vertex returns and pair probabilities from $\mathrm{ret}_V,\mathrm{ret}_E$,
    or from $\mathrm{row}_u,\mathrm{row}_v$ for the query
    \State gather each constituent vertex's walk probabilities to the query endpoints by reversibility
    \State if $(u,v) \notin E$, carry these vertex-to-vertex probabilities onto $G^+$ using \eqref{eq:correction}
    \State form the token's relative walk probabilities and its return using Corollary~\ref{cor:cells},
    with degrees $d^+$
    \State order whole endpoint sequences lexicographically; apply $\log(1+n\rho)$, except to a vertex return,
    and standardize
    \EndFor
    \State \Return the token list with its encodings, one segment of the batch's flat sequence
  \end{algorithmic}
\end{algorithm}

Three cases in Algorithm~\ref{alg:query} need care.
First, a vertex isolated in $G$ has its row set to zero at positive depths and to the identity at depth 0, rather than divided by its degree in the reversibility step.
Second, for a query absent from $G$, the base pair probability is gathered from the endpoint rows, since the table has no row for an edge that does not exist.
Third, the constituent probabilities are corrected before they are averaged or divided by the degrees on $G^+$.

\subsection{The token sets form one chain}
\label{app:token-chain}

This subsection shows that the two parameters of \eqref{eq:token-set} act one at a time and that the token sets they give form one nested sequence.
Write $\mathcal{N}_{r}$ for the vertices and edges within distance $r$ of the query edge in $\mathcal{L}(G^{+})$, $\mathcal{B}_{\gamma}$ also for the set of the ball's vertices and edges, and $h(x)$ for the distance in $G^{+}$ from a vertex $x$ to $\{u, v\}$.
Then $\mathcal{T}_{\gamma, \delta} = \mathcal{B}_{\gamma} \cap \mathcal{N}_{\delta}$.
A vertex $x$ lies at distance $2h(x) + 1$ from the query edge, since a path in $\mathcal{L}(G^{+})$ alternates vertices and edges, so that each hop in $G^{+}$ takes two steps after the first step to $u$ or $v$.
An edge $\{a, b\}$ other than $e_{uv}$ lies one step past its nearer endpoint, at distance $2\min(h(a), h(b)) + 2$, and its two endpoints differ in $h$ by at most one.

\begin{proposition}[The two regimes]
  \label{prop:token-regimes}
  For $\delta \le 2\gamma + 1$ the ball cuts nothing, $\mathcal{T}_{\gamma, \delta} = \mathcal{N}_{\delta}$.
  For $\delta \ge 2\gamma + 2$ the distance cuts nothing, $\mathcal{T}_{\gamma, \delta} = \mathcal{B}_{\gamma}$.
\end{proposition}
\begin{proof}
  The two cases cover every distance, since $\delta$ is an integer.
  In the first case a vertex of $\mathcal{N}_{\delta}$ has $2h + 1 \le 2\gamma + 1$, so $h \le \gamma$.
  An edge of $\mathcal{N}_{\delta}$ has $2\min(h(a), h(b)) + 2 \le 2\gamma + 1$, so its nearer endpoint has $h \le \gamma - 1$ and its farther one $h \le \gamma$, and the edge lies in the induced ball.
  Hence $\mathcal{N}_{\delta} \subseteq \mathcal{B}_{\gamma}$.
  In the second case a vertex of the ball lies at distance at most $2\gamma + 1$, and an edge of the ball, both of whose endpoints have $h \le \gamma$, at most $2\gamma + 2$, so $\mathcal{B}_{\gamma} \subseteq \mathcal{N}_{\delta}$.
\end{proof}

So every token set is a neighborhood $\mathcal{N}_{r}$ or a whole ball $\mathcal{B}_{\gamma}$, and each of these is a token set, $\mathcal{N}_{r} = \mathcal{T}_{\gamma, r}$ for any $\gamma \ge (r - 1)/2$ and $\mathcal{B}_{\gamma} = \mathcal{T}_{\gamma, 2\gamma + 2}$.
They form one chain,
\begin{equation}
  \mathcal{N}_{1} \subseteq \mathcal{N}_{2} \subseteq \mathcal{N}_{3} \subseteq \mathcal{B}_{1} \subseteq \mathcal{N}_{4} \subseteq \mathcal{N}_{5} \subseteq \mathcal{B}_{2} \subseteq \mathcal{N}_{6} \subseteq \cdots,
  \label{eq:token-chain}
\end{equation}
with each ball $\mathcal{B}_{\gamma}$ between $\mathcal{N}_{2\gamma + 1}$ and $\mathcal{N}_{2\gamma + 2}$.
This is because the three sets hold the same vertices, those with $h \le \gamma$, and differ only in their edges.
The neighborhood $\mathcal{N}_{2\gamma + 1}$ holds the edges whose nearer endpoint has $h \le \gamma - 1$, $\mathcal{B}_{\gamma}$ adds the edges among the vertices with $h = \gamma$, and $\mathcal{N}_{2\gamma + 2}$ adds the edges leaving them, to vertices with $h = \gamma + 1$.
Each inclusion is strict on a graph that has the vertices or edges it adds.
Table~\ref{tab:token-chain} lists the sets for the first two radii, and Figure~\ref{fig:token-chain} draws the chain up to $\mathcal{N}_{4}$.

Neither distance alone gives this chain.
The incidence distance reaches an edge from its nearer endpoint, so it places the edges among the vertices with $h = \gamma$ and the edges leaving them at the same distance, $2\gamma + 2$.
The ball, in contrast, admits an edge only if its farther endpoint is inside, so it adds the vertices with $h = \gamma$ together with the edges among them.
Thus, on a graph with an edge among its vertices at $h = \gamma$, the ball $\mathcal{B}_{\gamma}$ is no neighborhood $\mathcal{N}_{r}$, and $\mathcal{N}_{2\gamma + 1}$ is no ball.
For this reason the definition takes one parameter for each distance, although the sets it gives form one sequence.

Closed walks from the query edge do not give this chain either, on either incidence graph of Section~\ref{sec:method}, but each gives part of it.
On the undirected incidence graph of $G^{+}$ a walk may turn back at an edge, so a closed walk from the query edge through a vertex or edge at distance $r$ needs at least $2r$ steps, and going there and back takes exactly $2r$.
Hence the closed walks of length at most $2r$ visit $\mathcal{N}_{r}$, which gives every neighborhood of \eqref{eq:token-chain} and, on a graph with an edge among its vertices at $h = \gamma$, not the ball $\mathcal{B}_{\gamma}$.
On the directed incidence graph of $G^{+}$ a walk crosses every edge it enters.
So a closed walk that leaves the query edge by one of its arcs and returns to either is a walk of some length $\ell$ in $G^{+}$ from $u$ or $v$ to $u$ or $v$, read as $2\ell + 2$ steps.
It passes through a vertex $x$ only if $\ell \ge 2h(x)$, and through an edge $\{a, b\}$ only if $\ell \ge h(a) + h(b) + 1$, and going out along a shortest path and back attains both bounds.
Hence the closed walks of length at most $4\gamma + 2$ visit $\mathcal{N}_{2\gamma + 1}$, those of length at most $4\gamma + 4$ visit $\mathcal{B}_{\gamma}$, and on a graph where the chain is strict no length gives $\mathcal{N}_{2\gamma}$.
The chain \eqref{eq:token-chain} is thus the union of the two sequences.
At $\gamma = 1$ the walks that may turn back give $\mathcal{N}_{1}$, $\mathcal{N}_{2}$, and $\mathcal{N}_{3}$ at lengths 2, 4, and 6, but at length 8 they also visit the edges leaving the ball.
The walks that cross give $\mathcal{B}_{1}$ at length 8, but they reach the edges incident to $u$ or $v$ at length 6, together with the vertices of $B$, so $\mathcal{N}_{2}$ is lost.

Every configuration of this paper uses $\gamma = 1$, where $\delta = 1$, 2, and 3 give $\mathcal{N}_{1}$, $\mathcal{N}_{2}$, and $\mathcal{N}_{3}$, and $\delta = 4$ gives $\mathcal{B}_{1}$, the first four sets of \eqref{eq:token-chain}.

\begin{table}[h]
  \centering
  \small
  \caption{Token sets $\mathcal{T}_{\gamma, \delta}$ of the first two radii.
    Up to $\delta = 2\gamma + 1$ each is a neighborhood of the query edge, and from $\delta = 2\gamma + 2$ on it is the whole ball.}
  \label{tab:token-chain}
  \begin{tabular}{lcccccc}
    \toprule
    & $\delta = 1$ & $2$ & $3$ & $4$ & $5$ & $6$ \\
    extent $2\delta$ & $2$ & $4$ & $6$ & $8$ & $10$ & $12$ \\
    \midrule
    $\gamma = 1$ & $\mathcal{N}_{1}$ & $\mathcal{N}_{2}$ & $\mathcal{N}_{3}$ & $\mathcal{B}_{1}$ & $\mathcal{B}_{1}$ & $\mathcal{B}_{1}$ \\
    $\gamma = 2$ & $\mathcal{N}_{1}$ & $\mathcal{N}_{2}$ & $\mathcal{N}_{3}$ & $\mathcal{N}_{4}$ & $\mathcal{N}_{5}$ & $\mathcal{B}_{2}$ \\
    \bottomrule
  \end{tabular}
\end{table}

\input{figures/token_chain}

%% file: figures/token_chain.tex
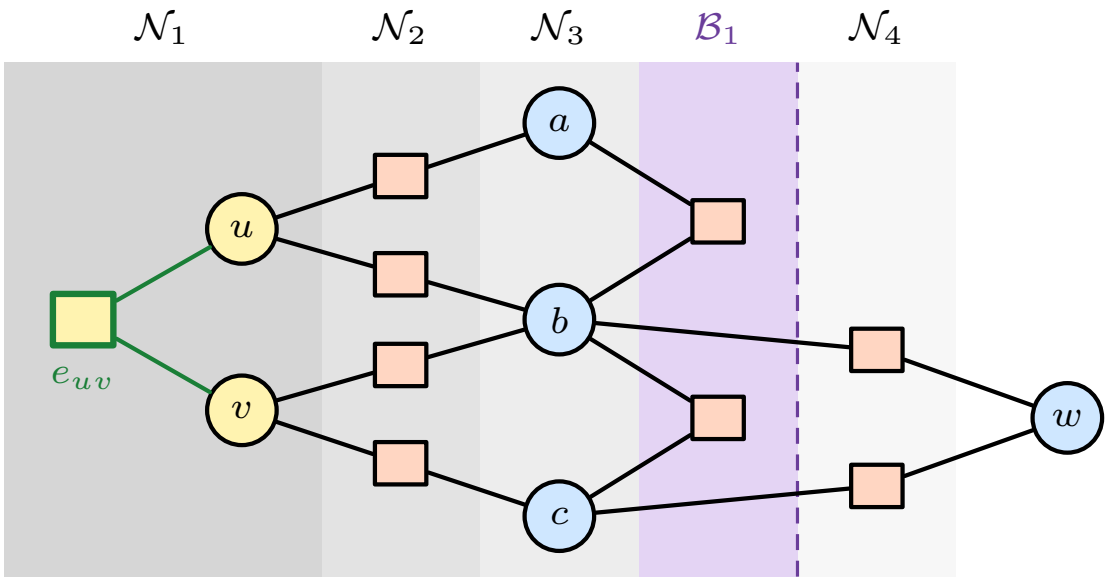
\begin{figure}[h]
  \centering
  \begin{tikzpicture}[x=1.05cm,y=0.5cm,
      vertex/.append style={minimum size=4.6mm,font=\scriptsize},
      edge vertex/.append style={minimum width=3.4mm,minimum height=2.8mm}]
    \begin{scope}[on background layer]
      \foreach \x/\shade in {1.5/11,2.5/7,4.5/3} {
        \fill[black!\shade] (\x,-3.4) rectangle ++(1,6.8);
      }
      \fill[black!16] (-0.5,-3.4) rectangle (1.5,3.4);
      \fill[walkfill] (3.5,-3.4) rectangle (4.5,3.4);
      \draw[walkink,densely dashed,line width=0.6pt] (4.5,-3.4) -- (4.5,3.4);
    \end{scope}
    \node[font=\scriptsize,anchor=south] at (0.5,3.4) {$\mathcal{N}_{1}$};
    \node[font=\scriptsize,anchor=south] at (2,3.4) {$\mathcal{N}_{2}$};
    \node[font=\scriptsize,anchor=south] at (3,3.4) {$\mathcal{N}_{3}$};
    \node[font=\scriptsize,anchor=south,text=walkink] at (4,3.4) {$\mathcal{B}_{1}$};
    \node[font=\scriptsize,anchor=south] at (5,3.4) {$\mathcal{N}_{4}$};
    \node[query vertex] (u) at (1,1.2) {$u$};
    \node[query vertex] (v) at (1,-1.2) {$v$};
    \node[vertex] (a) at (3,2.6) {$a$};
    \node[vertex] (b) at (3,0) {$b$};
    \node[vertex] (c) at (3,-2.6) {$c$};
    \node[vertex] (w) at (6.2,-1.3) {$w$};
    \node[query edge vertex,minimum width=4mm,minimum height=3.4mm] (euv) at (0,0) {};
    \draw[edge,draw=positive] (u)--(euv)--(v);
    \foreach \a/\b/\x/\y in {u/a/2/1.9,u/b/2/0.6,v/b/2/-0.6,v/c/2/-1.9,a/b/4/1.3,b/c/4/-1.3,b/w/5/-0.4,c/w/5/-2.2} {
      \node[edge vertex] (e\a\b) at (\x,\y) {};
      \draw[edge] (\a)--(e\a\b)--(\b);
    }
    \node[font=\scriptsize,anchor=north,text=positive] at (euv.south) {$e_{uv}$};
  \end{tikzpicture}
  \caption{The chain of token sets of a small graph, drawn as its incidence graph.
    Each edge is a box joined to its two endpoints, $a$ and $c$ are private neighbors of $u$ and $v$, $b$ is a common one, and $w$ lies two hops away.
    Each column holds the vertices and edges that a set of the chain adds, so each set holds its own column and every column to its left.
    The ball $\mathcal{B}_{1}$ keeps the edges among the neighbors, whereas $\mathcal{N}_{4}$ also adds the edges leaving them to $w$, which enters only $\mathcal{N}_{5}$.}
  \label{fig:token-chain}
\end{figure}

%% file: sections/appendix_datasets_and_protocols.tex
\section{Datasets and evaluation protocols}
\label{app:data}

This appendix gives the eight graphs as they are loaded and the protocol each is evaluated under, so that every number of Tables~\ref{tab:results} and~\ref{tab:wikipedia} can be read against its split, its negatives, and its metric.
It supports the setup of Section~\ref{sec:results}, where every result is scored over the whole pool of negatives after selection on validation.
The graphs fall into three groups, each evaluated under the protocol its literature uses (Tables~\ref{tab:datasets} and~\ref{tab:protocols}).

\input{tables/datasets}
\input{tables/protocols}

\paragraph{Planetoid.}
The Planetoid graphs cora, citeseer, and pubmed \citep{planetoid2016} are evaluated under HeaRT's split and its per-positive hard negatives \citep{heart2023}, which rank each positive against 500 non-edges that the heuristics score high.

\paragraph{OGB.}
The OGB graphs ogbl-collab, ogbl-ppa, and ogbl-citation2 \citep{ogb2020} are evaluated under their original protocol, with the evaluator and the negatives OGB releases.
On ogbl-collab we keep the edges dated 2007 or later, as the leaderboard's entries do.
Validation reads the graph of the training edges, and test reads that graph with the validation edges added.
For training, the positives are the 46,684 pairs that collaborated in 2017 among the authors of 2007 to 2016, read on the graph of those years.
This mirrors OGB, which drew the validation and test pairs from the years after the training span.
On the graph before them, these pairs split into 0.49 repeat collaborations, 0.17 at distance two, 0.11 at distance three, and 0.23 farther, against the test pairs' 0.46, 0.20, 0.14, and 0.21.
Each edge token reads its pair's history on the graph its query reads, namely the pair's number of collaborations, their summed weight, and the years since the last of them.
On ogbl-citation2 the query split is directed, and each edge is stored once as (source, target), whereas the walk graph is symmetrized, as the theory assumes.
During training, each evaluation scores a fixed sample of the pool of 1,000 negatives per positive, drawn once under a seed of its own so that every seed reads the same sample.
The run stops and selects its checkpoint on that sample.
Afterwards it scores the selected checkpoint over the whole pool.

\paragraph{Wikipedia.}
Chameleon and Squirrel are the Wikipedia networks of \citet{musae2021}, evaluated as Link-MoE's Table~10 evaluates them \citep{linkmoe2024}.
The graph is undirected without repeated edges, and its attributes are the bag-of-words vectors of the Geom-GCN release \citep{pei2020geomgcn}.
The edges are split 85/5/10 once, and the split stays fixed.
Each validation or test positive adds one uniform non-edge to a shared pool, against which every positive is ranked by MRR.
Link-MoE publishes neither its split nor its negatives.
Therefore, every cell in the \emph{ours} columns of Table~\ref{tab:wikipedia}, for every method, is our own run of the method's released code on our split, over seeds 0 to 4 (Appendix~\ref{app:wikipedia}).

%% file: tables/datasets.tex
\begin{table}[H]
  \centering
  \small
  \setlength{\tabcolsep}{3.5pt}
  \caption{The eight graphs as loaded.
    The columns give the vertices, the distinct undirected edges of the training graph and its mean degree, the width of the vertex attributes, the held-out positives of each split, and the negatives each positive is ranked against under its group's protocol (Table~\ref{tab:protocols}).}
  \label{tab:datasets}
  \begin{tabular}{lrrrrrrl}
    \toprule
                   &           & training   & mean   &            & validation & test      & \\
    graph          & vertices  & edges      & degree & attributes & positives  & positives & negatives \\
    \midrule
    \multicolumn{8}{l}{\emph{Planetoid}} \\
    cora           & 2,708     & 4,488      & 3.3    & 1,433      & 263        & 527       & 500 per positive \\
    citeseer       & 3,327     & 3,870      & 2.3    & 3,703      & 227        & 455       & 500 per positive \\
    pubmed         & 19,717    & 37,676     & 3.8    & 500        & 2,216      & 4,432     & 500 per positive \\
    \addlinespace
    \multicolumn{8}{l}{\emph{OGB}} \\
    ogbl-collab    & 235,868   & 671,442    & 5.7    & 128        & 60,084     & 46,329    & 100,000, shared \\
    ogbl-ppa       & 576,289   & 21,231,931 & 73.7   & 58         & 6,062,562  & 3,031,780 & 3,000,000, shared \\
    ogbl-citation2 & 2,927,963 & 30,351,880 & 20.7   & 128        & 86,596     & 86,596    & 1,000 per positive \\
    \addlinespace
    \multicolumn{8}{l}{\emph{Wikipedia}} \\
    Chameleon      & 2,277     & 26,666     & 23.4   & 2,325      & 1,568      & 3,137     & one per positive, shared \\
    Squirrel       & 5,201     & 168,601    & 64.8   & 2,089      & 9,917      & 19,835    & one per positive, shared \\
    \bottomrule
  \end{tabular}
\end{table}

%% file: tables/protocols.tex
\begin{table}[H]
  \centering
  \small
  \setlength{\tabcolsep}{3pt}
  \caption{The three protocols of Tables~\ref{tab:results} and~\ref{tab:wikipedia}.
    Every run selects its checkpoint at the epoch of its best validation score under the protocol it reports, and that checkpoint's test score is the one tabled.}
  \label{tab:protocols}
  \begin{tabular}{*{4}{>{\raggedright\arraybackslash}p{3.1cm}}}
    \toprule
    group                                        & split                                                                  & negatives                                                                                  & metric \\
    \midrule
    Planetoid, HeaRT \citep{heart2023}           & HeaRT's released 85/5/10 split                                         & HeaRT's 500 hard negatives for each positive, drawn by heuristic and released              & MRR over each positive's own pool \\
    \addlinespace
    OGB, original \citep{ogb2020}                & the official split each dataset is released with & the released pools: one shared by every positive on collab and ppa, 1,000 per positive on citation2 & Hits@50 (collab), Hits@100 (ppa), MRR (citation2) \\
    \addlinespace
    Wikipedia, Link-MoE \citep[Table~10]{linkmoe2024} & one 85/5/10 split of the unique edges, drawn once and fixed        & one uniform non-edge for each evaluation positive, in a pool every positive is ranked against & MRR over the shared pool \\
    \bottomrule
  \end{tabular}
\end{table}

%% file: sections/appendix_main_results.tex
\section{Main results in full}
\label{app:main-results}

This appendix is the reference for the main results, Vephormer's cells of Tables~\ref{tab:results} and~\ref{tab:wikipedia}.
It gives each benchmark's protocol and seeds, the reported configuration that every cell runs and the hardware it ran on, and every cell in full, seed by seed, so that each cell can be reproduced and each difference the main text reads can be judged against the spread of the seeds.
Appendix~\ref{app:data} describes the datasets and the protocols in detail, and Appendix~\ref{app:methods} the methods Vephormer is compared with.

\subsection{Protocols and seeds}

Each benchmark keeps the protocol its field reports (Table~\ref{tab:protocols}).
The Planetoid graphs follow HeaRT's protocol, scored by MRR against each positive's own 500 hard negatives \citep{heart2023}.
The OGB graphs follow the original protocol, with OGB's splits, negatives, and evaluator, scored by Hits@50 on ogbl-collab, Hits@100 on ogbl-ppa, and MRR on ogbl-citation2 \citep{ogb2020}.
Chameleon and Squirrel follow Link-MoE's protocol, scored by MRR against a shared pool of uniform non-edges \citep{linkmoe2024}.
Under every protocol a run selects its checkpoint at the epoch of its best validation score, and that checkpoint's test score is the one reported.

A run is one seed, and every result we report is the mean over consecutive seeds from seed 0.
We write the seeds of a result as the set of them, such as \seeds{0}{4} for the five seeds 0 to 4.
Every main result is over \seeds{0}{9} on the Planetoid graphs and \seeds{0}{4} on the others, and within a graph every seed runs the same configuration.
Table~\ref{tab:seeds} gives the seeds behind every result of the paper.

\input{tables/seeds}

\subsection{The reported configuration}
\label{app:runs}

Section~\ref{sec:results} calls Vephormer's configuration on each graph the reported configuration, and every ablation of Appendix~\ref{app:ablations} changes it in one respect.
The configurations share the model of Section~\ref{sec:model} and the walk windows of Section~\ref{sec:cells}, and they differ in the token budget, the regularization, and the batch (Table~\ref{tab:settings}).

\input{tables/settings}

Where a dataset's vertices carry attributes, the reported configuration reads them with the symmetric edge lift of Appendix~\ref{app:architecture}.
On ogbl-collab it reads none, the setting PENCIL reports as ``w/o Features'' \citep{pencil2026}.
Instead, it gives each edge token its own pair's history (Appendix~\ref{app:data}).
There the reported configuration also trains under the logistic pairwise loss at dropout 0.5.
We chose the dropout, the loss, and the inputs on validation among a few configurations.
On the Planetoid graphs the reported configuration trains under graph dropout (Appendix~\ref{app:graphdrop}).
On Chameleon and Squirrel it averages its weights over training with decay 0.999.

\paragraph{Hardware.}
On the OGB graphs a seed trains on four GPUs of one node, one process per GPU with the batch split among them.
On the other graphs it trains on one GPU.
On ogbl-ppa a seed's median epoch takes about 1,220 seconds on four RTX PRO 6000 Blackwell GPUs, and its evaluation about 470 more.
Thus, a seed of 56 to 64 epochs takes 26 to 30 hours on the node that Table~\ref{tab:cost} times.
The checkpoint is selected at epochs 21 to 31 on ogbl-ppa and 7.4 to 9.9 on ogbl-citation2, against PENCIL's 15 epochs on ogbl-ppa and half an epoch on ogbl-citation2 \citep[Table 5]{pencil2026}.

\subsection{Results}
\label{app:full-results}

Table~\ref{tab:vephormer-full} gives every main result with its protocol, metric, and seeds, validation beside test, and Table~\ref{tab:vephormer-seeds} gives every seed.
In particular, they support the reading of Section~\ref{sec:results} that Vephormer matches GraphGPT on ogbl-citation2 within the seed spread.

\input{tables/vephormer_full}

On the Planetoid and OGB graphs the test spread is below one point.
It is 3.20 on Chameleon and widest on Squirrel, where test ranges from 44.77 to 71.06 while validation stays between 84.30 and 91.07.

\input{tables/vephormer_seeds}

%% file: tables/seeds.tex
\begin{table}[H]
  \centering
  \footnotesize
  \setlength{\tabcolsep}{2.5pt}
  \caption{Seeds behind every result we trained.
    Every cell of a result uses its seeds.
    The ablation and walk-depth rows count every row but the reported configuration's, whose seeds are the first row's.
    A dash is a graph the result does not cover.}
  \label{tab:seeds}
  \resizebox{\linewidth}{!}{%
  \begin{tabular}{lcccccccc}
    \toprule
    result & cora & citeseer & pubmed & \begin{tabular}[b]{@{}c@{}}ogbl-\\collab\end{tabular} & \begin{tabular}[b]{@{}c@{}}ogbl-\\ppa\end{tabular} & \begin{tabular}[b]{@{}c@{}}ogbl-\\citation2\end{tabular} & Chameleon & Squirrel \\
    \midrule
    Vephormer (Tables~\ref{tab:results}, \ref{tab:wikipedia})& \seeds{0}{9}   & \seeds{0}{9}       & \seeds{0}{9}     & \seeds{0}{4}           & \seeds{0}{4}        & \seeds{0}{4}              & \seeds{0}{4}         & \seeds{0}{4} \\
    ablations (Table~\ref{tab:ablations})                           & \seeds{0}{9}   & \seeds{0}{9}       & \seeds{0}{9}     & \seeds{0}{4}           & \seeds{0}{1}        & --             & \seeds{0}{4}         & -- \\
    walk depth (Figure~\ref{fig:depth})                             & \seeds{0}{9}   & \seeds{0}{9}       & \seeds{0}{9}     & \seeds{0}{4}           & \seeds{0}{1}        & --             & \seeds{0}{4}         & -- \\
    shortcut (Table~\ref{tab:leak})                                 & \seeds{0}{4}    & \seeds{0}{4}        & \seeds{0}{4}      & \seeds{0}{4}           & --       & --             & --        & -- \\
    RWPE with GCN (Table~\ref{tab:gcn})                             & \seeds{0}{4}    & \seeds{0}{4}        & \seeds{0}{4}      & \seeds{0}{4}           & \seeds{0}{1}       & --             & --        & -- \\
    graph dropout (Table~\ref{tab:graph-dropout})                   & \seeds{0}{4}    & \seeds{0}{4}        & \seeds{0}{4}      & --          & --       & --             & --        & -- \\
    edge history (Table~\ref{tab:collab-history})                   & --   & --       & --     & \seeds{0}{4}           & --       & --             & --        & -- \\
    walk alternatives (Table~\ref{tab:walk-alternatives})  & \seeds{0}{4}    & \seeds{0}{4}        & \seeds{0}{4}      & --          & --       & --             & \seeds{0}{4}         & -- \\
    other models (Table~\ref{tab:wikipedia})                        & --   & --       & --     & --          & --       & --             & \seeds{0}{4}         & \seeds{0}{4} \\
    no weight average (Appendix~\ref{app:wikipedia})               & --   & --       & --     & --          & --       & --             & \seeds{0}{4}         & \seeds{0}{4} \\
    \bottomrule
  \end{tabular}}
\end{table}

%% file: tables/settings.tex
\begin{table}[H]
  \centering
  \footnotesize
  \setlength{\tabcolsep}{2pt}
  \caption{Vephormer's hyperparameters and their search ranges on each graph of Tables~\ref{tab:results} and~\ref{tab:wikipedia}, and how its seeds ran.
    A cell gives the search range, and where it holds several values, the reported configuration's is in bold.
    On every graph, each token reads its returns at depths 1 to 3 and its relative walk probabilities at depths 0 to 3.
    The trunk is four unmasked pre-norm blocks of width 256 with four heads, RMS normalization, and a gated feed-forward layer four times as wide.
    Training uses AdamW at a learning rate of $10^{-3}$, warmed up over the steps the table gives and decayed by a cosine to a hundredth of it, with gradients clipped at norm 1, bf16 autocast, and one uniformly drawn non-edge of the training graph for each training positive.
    A seed stops once its validation has not improved for 32 evaluations, one an epoch, or at epoch 256, whereas ogbl-citation2 evaluates eight times an epoch and stops after 24 such evaluations or 12 epochs.
  On ogbl-collab each epoch's negatives come from a pool of 16 times its positives.
  Graph dropout draws 0.4 of the vertices each epoch and hides 0.2 of the training edges among them (Appendix~\ref{app:graphdrop}).
  The Planetoid seeds ran on one GPU each, an A100, A40, RTX PRO 6000, RTX 6000 Ada, or RTX 4090, and ogbl-citation2's on four RTX PRO 6000 Blackwell GPUs (seeds \seeds{0}{1}), four H200 (seeds \seeds{2}{3}), and four H100 (seed 4).
  Every configuration uses the one-hop ball, $\gamma = 1$.
  The extent is $2\delta$, twice the distance of Section~\ref{sec:tokens}, so extents 4, 6, and 8 are $\delta = 2$, 3, and 4.
  Where fewer neighbors are kept than the ball holds, they are chosen by walk mass (Section~\ref{sec:tokens}).
  The weight average is an exponential moving average of the weights.
  The two epoch rows give the range over the seeds of the last epoch run and of the epoch the checkpoint was selected at, read from each seed's training history.}
  \label{tab:settings}
  \resizebox{\linewidth}{!}{%
  \begin{tabular}{lcccccccc}
    \toprule
                                   & cora      & citeseer  & pubmed    & ogbl-collab           & ogbl-ppa              & ogbl-citation2        & Chameleon & Squirrel \\
    \midrule
    extent                     & 4, 6, \textbf{8} & 4, 6, \textbf{8} & 4, 6, \textbf{8} & \textbf{4}, 6 & 4 & 4 & 4, \textbf{8} & 4 \\
    neighbors kept             & all & all & all & 300 & 150 & 300 & all & all \\
    attributes, edge lift      & yes & yes & yes & no & yes & yes & yes & yes \\
    edge history               & no & no & no & yes & no & no & no & no \\
    dropout                    & 0.1, \textbf{0.3} & 0.1, \textbf{0.3} & 0.1 & 0.1, 0.3, \textbf{0.5} & 0.1 & 0.1 & 0.3 & 0.3 \\
    weight decay               & 0.01, \textbf{0.1} & 0.01, \textbf{0.1} & 0.01 & 0.01 & 0.01 & 0.01 & 0.1 & 0.1 \\
    effective batch size       & 2,048 & 2,048 & 2,048 & \textbf{2,048}, 16,384 & 16,384 & 16,384 & 2,048 & 2,048 \\
    warm-up steps              & 500 & 500 & 500 & \textbf{100}, 500 & 500 & 500 & 500 & 500 \\
    negatives drawn each       & epoch & epoch & epoch & epoch & seed & seed & epoch & epoch \\
    graph dropout              & no, \textbf{yes} & no, \textbf{yes} & no, \textbf{yes} & no & no & no & no & no \\
    weight average decay       & -- & -- & -- & -- & -- & -- & --, \textbf{0.999} & --, \textbf{0.999} \\
    \midrule
    epochs run                     & 57--149   & 55--96    & 62--125   & 72--140          & 56--64           & 10.5--12         & 68--109   & 44--127 \\
    epoch selected                 & 24--116   & 19--63    & 29--84    & 39--107          & 21--31           & 7.4--9.9         & 35--76    & 11--94 \\
    GPUs per seed & 1 & 1 & 1 & 4 A100 & 4 PRO 6000 & 4 & 1 A100, A40 & 1 A100, A40 \\
    \bottomrule
  \end{tabular}%
  }

\end{table}

%% file: tables/vephormer_full.tex
\begin{table}[H]
  \centering
  \footnotesize
  \setlength{\tabcolsep}{2.5pt}
  \caption{Vephormer's cells of Tables~\ref{tab:results} and~\ref{tab:wikipedia} in full, each with its protocol, metric, and seeds, and validation beside test.
    Each cell gives mean$_{\pm\text{std}}$, the median, and the range over the seeds.}
  \label{tab:vephormer-full}
  \resizebox{\linewidth}{!}{%
  \begin{tabular}{llllcccccc}
    \toprule
                   &          &           &       & \multicolumn{3}{c}{validation}           & \multicolumn{3}{c}{test} \\
    \cmidrule(lr){5-7}\cmidrule(lr){8-10}
    graph          & protocol & metric    & seeds & mean        & median & range           & mean        & median & range \\
    \midrule
    cora & HeaRT & MRR (\%) & \seeds{0}{9} & 19.21$_{\pm\!1.24}$ & 19.75 & [17.21, 20.48] & 17.48$_{\pm\!0.85}$ & 17.25 & [16.62, 19.41] \\
    citeseer & HeaRT & MRR (\%) & \seeds{0}{9} & 28.34$_{\pm\!0.89}$ & 28.57 & [26.64, 29.43] & 27.29$_{\pm\!0.70}$ & 27.14 & [26.34, 28.80] \\
    pubmed & HeaRT & MRR (\%) & \seeds{0}{9} & 10.62$_{\pm\!0.29}$ & 10.64 & [10.07, 11.08] & 11.46$_{\pm\!0.57}$ & 11.27 & [10.56, 12.54] \\
    ogbl-collab & OGB & Hits@50 (\%) & \seeds{0}{4} & 71.14$_{\pm\!0.23}$ & 71.18 & [70.81, 71.39] & 70.96$_{\pm\!0.43}$ & 71.09 & [70.27, 71.40] \\
    ogbl-ppa & OGB & Hits@100 (\%) & \seeds{0}{4} & 86.75$_{\pm\!0.50}$ & 86.64 & [86.13, 87.43] & 84.27$_{\pm\!0.45}$ & 84.36 & [83.51, 84.73] \\
    ogbl-citation2 & OGB & MRR (\%) & \seeds{0}{4} & 92.92$_{\pm\!0.06}$ & 92.91 & [92.87, 93.02] & 92.98$_{\pm\!0.05}$ & 92.99 & [92.90, 93.04] \\
    Chameleon & Link-MoE & MRR (\%) & \seeds{0}{4} & 91.51$_{\pm\!1.50}$ & 90.56 & [90.40, 93.73] & 88.27$_{\pm\!3.20}$ & 89.11 & [83.43, 91.27] \\
    Squirrel & Link-MoE & MRR (\%) & \seeds{0}{4} & 87.55$_{\pm\!3.25}$ & 86.49 & [84.30, 91.07] & 59.35$_{\pm\!10.37}$ & 63.57 & [44.77, 71.06] \\
    \bottomrule
  \end{tabular}}
\end{table}

%% file: tables/vephormer_seeds.tex
\begin{table}[H]
  \centering
  \footnotesize
  \setlength{\tabcolsep}{3.5pt}
  \caption{Every seed of Vephormer's rows in Tables~\ref{tab:results} and~\ref{tab:wikipedia}, validation and test at the epoch validation selected, seeds \seeds{0}{9} on the Planetoid graphs and \seeds{0}{4} on the others.
    The metric is HeaRT MRR (\%) on the Planetoid graphs, Hits@50 (\%) on ogbl-collab, Hits@100 (\%) on ogbl-ppa, and MRR (\%) on ogbl-citation2, Chameleon, and Squirrel.
    Table~\ref{tab:settings} gives the GPUs each seed ran on.}
  \label{tab:vephormer-seeds}
  \begin{tabular}{llcccccccccc}
    \toprule
    graph & split & seed 0 & seed 1 & seed 2 & seed 3 & seed 4 & seed 5 & seed 6 & seed 7 & seed 8 & seed 9 \\
    \midrule
    cora & valid & 20.48 & 20.08 & 18.25 & 18.04 & 17.86 & 20.20 & 17.21 & 20.21 & 20.36 & 19.41 \\
     & test & 17.42 & 16.72 & 16.62 & 19.41 & 18.09 & 17.97 & 16.86 & 17.66 & 16.97 & 17.08 \\
    \addlinespace
    citeseer & valid & 27.29 & 29.43 & 28.59 & 28.25 & 26.64 & 28.55 & 27.66 & 29.01 & 29.08 & 28.95 \\
     & test & 26.34 & 27.10 & 26.92 & 28.03 & 27.04 & 27.34 & 28.80 & 27.45 & 26.70 & 27.19 \\
    \addlinespace
    pubmed & valid & 10.36 & 10.07 & 10.48 & 10.96 & 10.70 & 10.60 & 10.63 & 10.65 & 10.66 & 11.08 \\
     & test & 11.22 & 10.56 & 11.58 & 12.30 & 11.23 & 11.23 & 11.26 & 11.33 & 11.29 & 12.54 \\
    \addlinespace
    ogbl-collab & valid & 71.28 & 71.03 & 70.81 & 71.18 & 71.39 \\
     & test & 70.86 & 71.15 & 70.27 & 71.09 & 71.40 \\
    \addlinespace
    ogbl-ppa & valid & 86.51 & 86.13 & 86.64 & 87.03 & 87.43 \\
     & test & 84.40 & 84.73 & 84.36 & 84.34 & 83.51 \\
    \addlinespace
    ogbl-citation2 & valid & 93.02 & 92.87 & 92.91 & 92.92 & 92.90 \\
     & test & 93.04 & 92.90 & 92.99 & 93.00 & 92.95 \\
    \addlinespace
    Chameleon & valid & 90.47 & 90.40 & 90.56 & 92.40 & 93.73 \\
     & test & 91.27 & 89.11 & 90.68 & 83.43 & 86.83 \\
    \addlinespace
    Squirrel & valid & 90.92 & 86.49 & 84.96 & 91.07 & 84.30 \\
     & test & 63.57 & 71.06 & 44.77 & 64.23 & 53.13 \\
    \bottomrule
  \end{tabular}
\end{table}

%% file: sections/appendix_graph_dropout.tex
\section{Graph dropout on the Planetoid graphs}
\label{app:graphdrop}

On the Planetoid graphs the reported configuration adds graph dropout as a regularization, with the same ratios on all three graphs.
Each epoch draws 0.4 of the vertices and hides 0.2 of the training edges among them.
Then the epoch's encodings, token sets, and negatives are computed on the thinned graph, whereas evaluation reads the full one.

\input{tables/graph_dropout}

Table~\ref{tab:graph-dropout} trains the reported configuration with and without graph dropout.
Graph dropout raises test MRR by 0.6 points on cora and 1.9 on citeseer, with validation level on both.
On pubmed it lowers both splits by 0.6 points.
The reported configuration applies it uniformly to all three graphs.

%% file: tables/graph_dropout.tex
\begin{table}[H]
  \centering
  \footnotesize
  \setlength{\tabcolsep}{2.5pt}
  \caption{The reported configuration with and without graph dropout on the Planetoid graphs, over seeds \seeds{0}{4}.
    The scores are HeaRT MRR as mean$_{\pm\text{std}}$.}
  \label{tab:graph-dropout}
  \begin{tabular}{lcccccc}
    \toprule
                                                  & \multicolumn{2}{c}{cora} & \multicolumn{2}{c}{citeseer} & \multicolumn{2}{c}{pubmed} \\
    \cmidrule(lr){2-3}\cmidrule(lr){4-5}\cmidrule(lr){6-7}
                                                  & valid (\%) & test (\%) & valid (\%) & test (\%) & valid (\%) & test (\%) \\
    \midrule
    with graph dropout (as in Table~\ref{tab:results}) & 18.94$_{\pm\!1.24}$ & 17.65$_{\pm\!1.15}$ & 28.04$_{\pm\!1.10}$ & 27.09$_{\pm\!0.61}$ & 10.51$_{\pm\!0.34}$ & 11.38$_{\pm\!0.63}$ \\
    without graph dropout                         & 18.84$_{\pm\!1.07}$ & 17.08$_{\pm\!0.29}$ & 27.82$_{\pm\!1.44}$ & 25.24$_{\pm\!0.71}$ & 11.11$_{\pm\!0.50}$ & 12.01$_{\pm\!0.23}$ \\
    \bottomrule
  \end{tabular}
\end{table}

%% file: sections/appendix_compared_methods.tex
\section{Compared methods}
\label{app:methods}

This appendix sorts the methods that Tables~\ref{tab:results} and~\ref{tab:wikipedia} compare into three groups, by what each is given beside the graph, and gives the source of every number reported for them, so that each cell can be checked against its document.
It supports the comparisons of Section~\ref{sec:results}, among the graph transformers and within the group that reads neither heuristics nor vertex identifiers.

\subsection{Three groups by what a method is given}
\label{app:groups}

Table~\ref{tab:results} groups the compared methods by what they are given beside the graph and the vertex attributes.
\begin{itemize}[leftmargin=*, itemsep=1pt, topsep=2pt]
  \item \emph{Heuristic-informed} methods read an input computed by hand to describe the pair's relation, either common-neighbor counts and their weightings or a labeling of each vertex by its distances to the pair, directly or as an estimate.
    They are SEAL \citep{zhang2018link}, Neo-GNN \citep{neognn2021}, BUDDY \citep{subgraphsketching2023}, NCN and NCNC \citep{ncn2024}, LPFormer \citep{lpformer2024}, and Link-MoE \citep{linkmoe2024}, whose experts include them.
  \item \emph{Identifier-based} methods learn a vector for each vertex or read its identity, so the model's size grows with the graph, and it cannot score a vertex it was not trained on.
    They are MPLP+ \citep{mplp2024}, which learns a vector per vertex on every OGB graph, Optimized GAE \citep{refinedgae2025}, which does so on ogbl-ppa and ogbl-citation2, and GraphGPT \citep{graphgpt}, whose sequences spell each vertex's identity.
  \item \emph{Heuristic-agnostic and identifier-free} methods do neither, since every input they read is computed from the graph's structure and attributes by a rule that names no vertex.
    They are GCN \citep{kipf2017gcn}, SAGE \citep{hamilton2017graphsage}, GAE \citep{kipf2016vgae}, PENCIL \citep{pencil2026}, and Vephormer.
\end{itemize}
Vephormer sits in the last group, since it is given no pairwise count.
Its walk encodings determine the degree-weighted common-neighbor heuristics (Proposition~\ref{prop:heuristics}), and the probe of Appendix~\ref{app:probe} reads them back.
But of the structure, the model is given the walk probabilities alone, so any count it uses it computes itself.

We follow PENCIL's own taxonomy, which places PENCIL in this last group as free of vertex identifiers \citep[Table~1]{pencil2026}.
Yet the placement is borderline.
This is because PENCIL gives each vertex of a sampled subgraph a one-hot identifier, fixing the two endpoints to the first two indices and assigning the other vertices to the remaining ones uniformly at random, afresh within each subgraph.
Such an identifier names no vertex of the graph, so the model's size does not grow with the graph.
But it is not invariant, since the output depends on the draw, and PENCIL shows the predictor to be invariant only in distribution, over the draws \citep[Theorem~4.1]{pencil2026}.
Vephormer, by contrast, draws nothing at evaluation, so its score there is a function of the graph and the query alone.

\subsection{Sources of the numbers}
\label{app:sources}

Table~\ref{tab:sources} gives, for every cell of another method, the document it is read from, the seed count that document reports, and the variant shown.

\input{tables/sources}

%% file: tables/sources.tex
\begin{table}[H]
  \centering
  \small
  \setlength{\tabcolsep}{3pt}
  \caption{The source of every cell of another method in Tables~\ref{tab:results} and~\ref{tab:wikipedia}.
    Each row gives the document, its table and page, the seed count it reports, and the variant shown, which is the better of a method's attributed and structure-only results where both are published.
    Every Chameleon and Squirrel cell of Table~\ref{tab:wikipedia} not marked published is our own run (Appendix~\ref{app:wikipedia}).
    A dash is a seed count the source does not state.
    NCN's ogbl-citation2 number is its Table 7's, which differs from its Table 2's 88.09.
  Optimized GAE sits with the identifier-based rows, as in \citet[Table 1]{pencil2026}, though its ogbl-collab cell reads the attributes alone.}
  \label{tab:sources}
  \begin{tabular}{>{\raggedright\arraybackslash}p{3.5cm}>{\raggedright\arraybackslash}p{4.3cm}l>{\raggedright\arraybackslash}p{4.6cm}}
    \toprule
    row                                               & source                                         & seeds & variant \\
    \midrule
    GCN, SAGE, SEAL, Neo-GNN, BUDDY, NCN, NCNC, GAE, Planetoid & \citet{heart2023}, Table 4, p.\,8              & 10    & attributed \\
    GCN, SAGE, SEAL, Neo-GNN, OGB                     & \citet{heart2023}, Table 2, p.\,5              & 10    & attributed; structure-only on ppa \\
    BUDDY, OGB                                        & \citet{subgraphsketching2023}, Table 2, p.\,10 & --    & attributed; structure-only on ppa \\
    GAE, OGB                                          & \citet{ncn2024}, Table 3, p.\,8                & --    & attributed; HeaRT's Table 2 reads GAE out of memory on the OGB graphs; the population standard deviation \\
    NCN, collab, ppa                                  & \citet{ncn2024}, Table 2, p.\,8                & 10    & attributed \\
    NCN, citation2                                    & \citet{ncn2024}, Table 7, p.\,16               & 10    & attributed \\
    NCNC, OGB                                         & \citet{ncn2024}, Table 2, p.\,8                & 10    & attributed \\
    MPLP+, OGB                                        & \citet{mplp2024}, Table 2, p.\,8               & 10    & attributed on collab; structure-only on ppa, citation2 \\
    MPLP+, Planetoid                                  & our runs, HeaRT's protocol                    & 10    & the release's Coauthor-CS configuration, as no Planetoid one is released; attributed \\
    Optimized GAE, Planetoid                          & our runs, HeaRT's protocol                    & 10    & the release's configuration for each graph, its table's four layers on pubmed where its command gives two; attributed \\
    LPFormer, Planetoid                               & \citet{lpformer2024}, Table 5, p.\,9           & --    & attributed \\
    LPFormer, OGB                                     & \citet{lpformer2024}, Table 2, p.\,7           & --    & attributed \\
    Optimized GAE, OGB                                & \citet{refinedgae2025}, Table 3, p.\,6         & 5     & released as Refined-GAE; attributed, with a learned embedding per vertex on ppa and citation2 and attributes alone on collab (its Table 5) \\
    Link-MoE, OGB                                     & \citet{linkmoe2024}, Table 2, p.\,8            & 10    & attributed; gating trained on a split of the
    validation set \\
    GraphGPT, ppa, citation2                          & OGB leaderboard, 2026-09-09                    & 10    & pretrained; SMTP on ppa, d1n30 on citation2 \\
    PENCIL, Planetoid                                 & \citet{pencil2026}, Table 8, p.\,25            & 5     & structure-only on cora; attributed on
    citeseer, pubmed \\
    PENCIL, OGB                                       & \citet{pencil2026}, Table 7, p.\,24            & 3     & structure-only on collab; attributed on ppa, citation2 \\
    \addlinespace
    Node2Vec, MLP, GCN, BUDDY, Neo-GNN, NCN, NCNC, Link-MoE, Chameleon and Squirrel & \citet{linkmoe2024}, Table 10, p.\,19 & -- & attributed; structure-only for Node2Vec \\
    GCN, BUDDY, NCNC, LPFormer, Chameleon and Squirrel & \citet{lpformer2024}, Table 7, p.\,15 & 5 & attributed \\
    \bottomrule
  \end{tabular}
\end{table}

%% file: sections/appendix_heterophilic_graphs.tex
\section{Heterophilic graphs: Chameleon and Squirrel (MUSAE)}
\label{app:wikipedia}

This appendix compares Vephormer on the heterophilic Wikipedia graphs Chameleon and Squirrel with every baseline we ran there, under the protocol of Appendix~\ref{app:data} (Table~\ref{tab:wikipedia}).
Section~\ref{sec:results} points here for these graphs, and the main text draws no claim from them.
The table also gives the published test rows of Link-MoE's Table~10 \citep{linkmoe2024} and LPFormer's Table~7 \citep{lpformer2024}.
These rows ran the same protocol on splits of their own, which are not released.
But fresh draws of the split move a baseline by up to 15 points on Chameleon's test.
Therefore, we compare the models on our split, where every model reads the same split, attributes, and negatives.

\input{tables/wikipedia}

\paragraph{How each baseline is configured.}
Each baseline runs a configuration that its release or HeaRT's \citep{heart2023} gives, never one we tuned on these graphs.
MLP, GCN, NCN, and NCNC run the line of HeaRT's existing-setting scripts whose test on Chameleon and Squirrel comes closest to Link-MoE's published rows, which is citeseer's for MLP and GCN and cora's for NCN and NCNC.
The other models run a configuration from their own release or HeaRT's.
SAGE, GAE, BUDDY, Neo-GNN, and Node2Vec \citep{grover2016node2vec} run HeaRT's cora line, and Optimized GAE \citep{refinedgae2025} runs its release's command for cora.
LPFormer runs its release's line for these graphs.
And MPLP+ \citep{mplp2024}, whose release has no Planetoid line, runs its line for Coauthor-CS.
Link-MoE's gate reads every expert's scores at the configuration its own grid chooses on validation, over the ranges its appendix gives each graph.
Every model selects its checkpoint on validation MRR under the shared pool.
We did not run SEAL or GraphGPT on either graph.

Two of these configurations may suit the graphs less well than the others.
MPLP+'s Coauthor-CS line was tuned on structure alone, since its release reads that graph without attributes.
Optimized GAE's command trains for 100 epochs, which end with validation still rising on most seeds, so its rows may read below what a longer budget would give.

PENCIL \citep{pencil2026} runs its configuration for cora with its vertex attributes, on Chameleon alone.
At that configuration, 150 epochs of one positive and one negative for each training edge, a Chameleon seed of PENCIL trains in about 100 minutes on four RTX PRO 6000 GPUs.
Squirrel holds 6.3 times as many training samples an epoch, so a seed would take about 10 hours on the same four GPUs, or 40 GPU-hours.
The five seeds that Table~\ref{tab:wikipedia} reports for every other model would take about 200 GPU-hours, and 10 seeds about 400, which we chose not to spend.

\paragraph{Vephormer's weight average.}
The reported configuration averages its weights over training on both graphs, with decay 0.999 (Table~\ref{tab:settings}).
Without the average it reads 91.7 and 80.7 on Chameleon's validation and test, and 88.6 and 53.6 on Squirrel's.

\paragraph{What the table shows.}
On Chameleon Vephormer has the highest test mean, 88.27 against PENCIL's 85.13.
The gap lies within PENCIL's spread of 16.20.
PENCIL leads on validation, at 94.55 against 91.51.
Its test spread comes from one seed, which is selected at epoch 40 and reads 56.2 on test, whereas its other seeds read 85 to 94.
On Squirrel Vephormer leads on both splits.
But its test spread over the seeds is 10.37, against 3.25 on validation.
Validation reads above test for every model but GAE on Squirrel, and often far above it.
One reason is that the validation pool is half the size of the test pool.

\subsection{How homophilous the graphs are}
\label{app:homophily}

Table~\ref{tab:homophily} measures how far the endpoints of an edge share a class or their attributes, on the training graph of every graph we evaluate.
The adjusted homophily $h_{adj}$ of \citet{platonov2022adjusted} corrects $h_{edge}$ for chance given each class's total degree, so that it is 0 on a graph wired at random given its degrees and classes, and 1 on a graph with no edge between classes.
The citation graphs are homophilous by topic, with $h_{adj}$ from 0.67 to 0.77, and ogbl-ppa by species, at 0.74.
On Chameleon and Squirrel $h_{edge}$ sits at the chance level of five near-equal classes, and $h_{adj}$ reads 0.031 and 0.006, so a vertex's class says almost nothing about its neighbors'.
The attributes separate the two groups too.
An edge's endpoints are 3.0 to 4.3 times as alike as a non-edge's on the Planetoid graphs, 1.95 times on Chameleon, and 0.94 times on Squirrel.
The ratio's scale depends on the kind of attribute, however, so it compares graphs only within one kind.

\input{tables/homophily}

%% file: tables/wikipedia.tex
\begin{table}[H]
  \centering
  \footnotesize
  \setlength{\tabcolsep}{0.9pt}
  \caption{Every model on Chameleon and Squirrel by MRR.
    \emph{Ours} is our run of each model's released code on our split, over seeds \seeds{0}{4}, at the epoch validation selects, as mean$_{\pm\text{std}}$.
    \emph{Published} is the test MRR that Link-MoE's Table~10 \citep{linkmoe2024} prints without a deviation and LPFormer's Table~7 \citep{lpformer2024} prints with one, each on its own unreleased split under the same protocol.
  We ran PENCIL on Chameleon alone, since five seeds on Squirrel would take about 200 GPU-hours.
  The rows are sorted by our Chameleon test.}
  \label{tab:wikipedia}
  \begin{tabular}{lcccccccc}
    \toprule
                  & \multicolumn{4}{c}{Chameleon, MRR (\%)}                         & \multicolumn{4}{c}{Squirrel, MRR (\%)} \\
    \cmidrule(lr){2-5}\cmidrule(lr){6-9}
                  & \multicolumn{2}{c}{ours}  & \multicolumn{2}{c}{published, test} & \multicolumn{2}{c}{ours}  & \multicolumn{2}{c}{published, test} \\
    \cmidrule(lr){2-3}\cmidrule(lr){4-5}\cmidrule(lr){6-7}\cmidrule(lr){8-9}
    model         & valid       & test        & Link-MoE    & LPFormer               & valid       & test        & Link-MoE    & LPFormer \\
    \midrule
    Vephormer & 91.51$_{\pm\!1.50}$ & 88.27$_{\pm\!3.20}$ &  &  & 87.55$_{\pm\!3.25}$ & 59.35$_{\pm\!10.37}$ &  &  \\
    PENCIL & 94.55$_{\pm\!1.08}$ & 85.13$_{\pm\!16.20}$ &  &  & \multicolumn{2}{c}{--} &  &  \\
    Optimized GAE & 82.80$_{\pm\!1.62}$ & 62.62$_{\pm\!8.46}$ &  &  & 79.22$_{\pm\!0.96}$ & 39.48$_{\pm\!6.09}$ &  &  \\
    MPLP+ & 80.61$_{\pm\!3.14}$ & 58.21$_{\pm\!9.08}$ &  &  & 45.94$_{\pm\!13.39}$ & 25.25$_{\pm\!5.26}$ &  &  \\
    NCNC & 72.02$_{\pm\!7.14}$ & 48.00$_{\pm\!14.95}$ & 30.87 & 26.24$_{\pm\!3.37}$ & 68.65$_{\pm\!1.36}$ & 34.31$_{\pm\!6.67}$ & 22.25 & 32.37$_{\pm\!5.46}$ \\
    LPFormer & 84.37$_{\pm\!2.92}$ & 46.62$_{\pm\!14.78}$ &  & 28.61$_{\pm\!6.68}$ & 71.72$_{\pm\!9.00}$ & 30.30$_{\pm\!6.23}$ &  & 36.77$_{\pm\!2.77}$ \\
    MLP & 70.37$_{\pm\!1.56}$ & 41.10$_{\pm\!4.38}$ & 34.65 &  & 39.05$_{\pm\!7.83}$ & 15.90$_{\pm\!5.24}$ & 13.66 &  \\
    Link-MoE & 83.86$_{\pm\!5.01}$ & 39.82$_{\pm\!15.45}$ & 41.20 &  & 84.24$_{\pm\!2.69}$ & 20.68$_{\pm\!4.64}$ & 31.98 &  \\
    NCN & 72.76$_{\pm\!4.03}$ & 33.59$_{\pm\!10.52}$ & 35.31 &  & 70.25$_{\pm\!2.15}$ & 40.97$_{\pm\!7.78}$ & 26.97 &  \\
    Neo-GNN & 34.04$_{\pm\!29.51}$ & 32.96$_{\pm\!15.04}$ & 21.63 &  & 69.38$_{\pm\!5.02}$ & 29.00$_{\pm\!2.73}$ & 8.05 &  \\
    BUDDY & 65.87$_{\pm\!6.82}$ & 31.33$_{\pm\!10.40}$ & 10.96 & 6.30$_{\pm\!2.40}$ & 45.16$_{\pm\!5.51}$ & 21.78$_{\pm\!5.24}$ & 3.80 & 9.69$_{\pm\!0.99}$ \\
    GCN & 64.97$_{\pm\!6.53}$ & 30.45$_{\pm\!4.27}$ & 18.44 & 20.74$_{\pm\!8.08}$ & 62.42$_{\pm\!4.21}$ & 28.48$_{\pm\!7.90}$ & 25.22 & 22.77$_{\pm\!4.54}$ \\
    Node2Vec & 73.27$_{\pm\!4.36}$ & 28.61$_{\pm\!5.04}$ & 18.14 &  & 58.01$_{\pm\!4.73}$ & 29.58$_{\pm\!8.95}$ & 10.60 &  \\
    SAGE & 53.42$_{\pm\!4.77}$ & 25.97$_{\pm\!6.15}$ &  &  & 47.41$_{\pm\!7.38}$ & 14.51$_{\pm\!2.15}$ &  &  \\
    GAE & 52.35$_{\pm\!2.45}$ & 21.92$_{\pm\!0.21}$ &  &  & 11.97$_{\pm\!3.89}$ & 12.35$_{\pm\!4.49}$ &  &  \\
    \bottomrule
  \end{tabular}
\end{table}

%% file: tables/homophily.tex
\begin{table}[H]
  \centering
  \small
  \caption{How far an edge's endpoints share a class and their attributes, on the training graph of each graph.
    $h_{edge}$ is the fraction of edges whose endpoints share a class, $h_{adj}$ the adjusted homophily, and chance the fraction expected of two vertices drawn at random, $\sum_k p_k^2$ over the class proportions $p_k$.
    The attribute columns are the mean cosine similarity of the endpoints' attributes over the edges and over every non-edge, and their ratio.
    ogbl-collab and ogbl-citation2 have no classes.}
  \label{tab:homophily}
  \begin{tabular}{lrrrrrrr}
    \toprule
                   &         & \multicolumn{3}{c}{classes} & \multicolumn{3}{c}{attributes, cosine} \\
    \cmidrule(lr){3-5} \cmidrule(lr){6-8}
    graph          & classes & $h_{edge}$ & $h_{adj}$ & chance & edges & non-edges & ratio \\
    \midrule
    cora           & 7       & 0.809      & 0.769     & 0.180  & 0.166 & 0.056     & 2.99 \\
    citeseer       & 6       & 0.738      & 0.674     & 0.178  & 0.191 & 0.044     & 4.32 \\
    pubmed         & 3       & 0.803      & 0.687     & 0.357  & 0.272 & 0.072     & 3.79 \\
    ogbl-collab    &         &            &           &        & 0.956 & 0.804     & 1.19 \\
    ogbl-ppa       & 58      & 0.751      & 0.740     & 0.031  & 0.751 & 0.030     & 24.6 \\
    ogbl-citation2 &         &            &           &        & 0.855 & 0.765     & 1.12 \\
    Chameleon      & 5       & 0.229      & 0.031     & 0.202  & 0.018 & 0.009     & 1.95 \\
    Squirrel       & 5       & 0.222      & 0.006     & 0.200  & 0.017 & 0.018     & 0.94 \\
    \bottomrule
  \end{tabular}
\end{table}

%% file: sections/appendix_ablations.tex
\section{The ablation study: models and results}
\label{app:ablations}

This appendix gives the ablation study of Section~\ref{sec:buy} in full.
It first describes how each ablated model is built from the reported configuration, then reports every model on every graph with validation beside test, and last reads what the attributes and ogbl-collab's edge history add.
The results are read in the order of Section~\ref{sec:buy}, the edge tokens, the walks on the whole graph, the context, the encodings, and message passing.
Appendix~\ref{app:gcn} gives the encodings to a GCN, a model without a transformer.

\subsection{The ablated models}

Each row changes the reported configuration of Table~\ref{tab:results} in the one respect its name gives, and it keeps everything else: the training, the selection of the checkpoint on validation, and, except in the walk-depth rows, walks to depth 3.
In a row's name, $-$ removes, $+$ adds, and $\to$ replaces the walks on the whole graph with walks on each query's subgraph.

\paragraph{$-$ attributes.}
The model reads no vertex attributes, and on ogbl-collab also no edge history, so that its tokens carry their walk encodings alone.

\paragraph{$-$ context tokens.}
The model reads the query tokens alone, $u$, $v$, and the query edge, the token set at $\delta = 1$ (Section~\ref{sec:tokens}).

\paragraph{$-$ edge tokens.}
This row is the standard RWPE model, a transformer over vertex tokens alone.
Its tokens are $u$, $v$, and vertices around them, with no edge token and in particular no query-edge token.
Each vertex token reads the same walk encodings of the whole graph as in the reported configuration, its returns and its relative encoding to the endpoints, corrected onto $G^{+}$.
Since there is no query-edge token to score, the head reads the two endpoint tokens symmetrically.
It takes $[h_{u} + h_{v},\, h_{u} \odot h_{v}]$, normalizes it, and applies one linear map, so the score does not depend on the order of $u$ and $v$.
So that the comparison holds the token count fixed, a query holds at most as many vertex tokens as the reported configuration holds tokens on it.
They are the ball's vertices in the order of the walk mass, followed by vertices at distance two from the endpoints in their own order, and on average they fill 0.91 to 1.00 of the reported configuration's count.

\paragraph{$\to$ subgraph walks.}
The model keeps the reported configuration's vertex and edge tokens but computes every walk encoding on the subgraph its tokens span, rather than on the whole graph.
At $\delta = 4$, on the Planetoid graphs, that subgraph is the one-hop ball, and at $\delta = 2$, on ogbl-collab and ogbl-ppa, it is the star of the edges incident to $u$ or $v$.
The walks use the subgraph's own degrees and include the query edge, as the correction onto $G^{+}$ does, so the encodings remain exact on that subgraph and only their reach shrinks.
It is the local alternative to editable RWPE, the encodings that recomputing per query on the extracted subgraph would give.

\paragraph{$-$ edge tokens, $\to$ subgraph walks.}
The model combines the two changes, vertex tokens alone with every walk encoding computed on the subgraph they induce in $G^{+}$.

\paragraph{$+$ message passing.}
The model adds after every block a learned projection of each token's average with its neighbors on the incidence graph of its tokens.

\paragraph{Walk depth.}
A walk-depth row reads every walk window through $P^{k}$ up to the depth it names, depth 0 being no walk encoding, and depth 3 being the reported configuration.

\subsection{Results}

Tables~\ref{tab:ablations-planetoid} and~\ref{tab:ablations-large} give every row with validation beside test, on the Planetoid graphs and on ogbl-collab, ogbl-ppa, and Chameleon.
On ogbl-ppa every row but the reported configuration holds seeds \seeds{0}{1}, against its \seeds{0}{4} (Table~\ref{tab:seeds}).

\input{tables/ablations_planetoid}
\input{tables/ablations_large}

\paragraph{Edge tokens.}
The rows without edge tokens read below the reported configuration on both splits on the Planetoid graphs, ogbl-collab, and ogbl-ppa.
On Chameleon the row without edge tokens is level with it on test, whereas the row that also computes its walks on the subgraph reads about 10 points below it.

\paragraph{Walks on the whole graph.}
Subgraph walks cost most on ogbl-ppa, where the row $\to$ subgraph walks loses 37.7 and 35.1 points of Hits@100 on validation and test.
There the row without edge tokens as well scores 19.73 points higher on test, since the two rows' subgraphs differ in reach.
At $\delta = 2$ the edge tokens' subgraph is the star of the edges incident to $u$ or $v$, with no edge among the neighbors, whereas the vertex tokens, filling the same budget, induce a subgraph that holds the edges among the neighbors and reaches vertices two hops away.
On Chameleon that row loses 10.6 points on test, against a spread of 6.87 over its seeds.

\paragraph{Context.}
Without the context tokens every graph reads below the reported configuration on both splits, except cora's validation, which is level.
The loss is largest on ogbl-ppa, 21.65 and 19.15 points on validation and test.

\paragraph{Encodings and depth.}
Without walk encodings, every graph reads below the reported configuration's depth 3 on both splits, by 21 and 22 points of Hits@50 on ogbl-collab and 43 to 44 points of Hits@100 on ogbl-ppa.
Past depth 2 the depth matters little on ogbl-collab and the Planetoid graphs, whereas on ogbl-ppa each step up to depth 3 gains on both splits.
On Chameleon, test rises up to depth 3 and stays within the seed spread beyond it.
We did not run depths 7 and 9 on ogbl-collab, since the encoding pass at depth 9 exceeds the memory of the GPUs at the reported configuration's batch.

\paragraph{Message passing.}
On the Planetoid and OGB graphs, message passing moves no score by more than 0.5 points on test.
On validation it moves none by more than 0.4 points except citeseer, which it lowers by 1.1.
On Chameleon it raises test by 0.9 points, well within the spread of 3.20, and lowers validation by 2.7, nearly two of the reported configuration's standard deviations there.

\subsection{Attributes: vertex attributes and edge history}
\label{app:attribute-effects}

This subsection reads what the attributes add, as the reported configuration's score less that of its $-$ attributes row (Tables~\ref{tab:ablations-planetoid} and~\ref{tab:ablations-large}), and what ogbl-collab's edge history adds.
On validation and test the attributes add 1.85 and 3.10 points on cora, 11.51 and 11.87 on citeseer, 3.07 and 3.96 on pubmed, and 1.44 and 1.44 on ogbl-ppa.
On Chameleon they add 0.32 points on validation and 3.45 on test, within the spread of the row without attributes, 6.15 on test.
On ogbl-collab the reported configuration reads no vertex attributes, and its edge tokens read the edges' history.
Accordingly, its row without attributes is the one without the edges' history, 3.47 and 3.27 points below the reported configuration on validation and test.
Like every ablation row on ogbl-ppa, the row without attributes there holds seeds \seeds{0}{1}, which limits what can be concluded about small differences.
These effects measure what the attributes add given the walk encodings, whereas Proposition~\ref{prop:heuristics} concerns the structural input alone.

\label{app:collab-history}
\paragraph{The edge history on ogbl-collab.}
On ogbl-collab an edge token reads its own pair's history, which is the pair's number of collaborations, their summed weight, and the years from the last of them to the last year of the graph its query reads.
Table~\ref{tab:collab-history} starts from a model that reads no edge data, the row $-$ attributes of Table~\ref{tab:ablations}, gives the query-edge token the pair's number of collaborations, adds the history on every edge token, and then drops the query's own count.

\input{tables/collab_history}

The query's count adds 0.9 points on validation and 1.0 on test, and the history 2.5 and 1.8 more, each on every seed and both splits.
Beside it, dropping the query's own count costs nothing, so the reported configuration reads the history alone.
A model without edge tokens has no token for a context edge's history, so on ogbl-collab the edge tokens carry what vertex tokens alone cannot read (Table~\ref{tab:ablations-large}, the rows without edge tokens).

%% file: tables/ablations_planetoid.tex
\begin{table}[H]
  \centering
  \footnotesize
  \setlength{\tabcolsep}{2pt}
  \caption{Ablations and walk depth on the Planetoid graphs, HeaRT MRR over seeds \seeds{0}{9} under graph dropout, validation beside test.
    Each cell is mean$_{\pm\text{std}}$.
    The rows are those of Table~\ref{tab:ablations}, and each walk-depth row reads every walk window through $P^{k}$ up to the depth named.}
  \label{tab:ablations-planetoid}
  \begin{tabular}{lr@{}lr@{}lr@{}lr@{}lr@{}lr@{}l}
    \toprule
                                                  & \multicolumn{4}{c}{cora, MRR (\%)} & \multicolumn{4}{c}{citeseer, MRR (\%)} & \multicolumn{4}{c}{pubmed, MRR (\%)} \\
    \cmidrule(lr){2-5}\cmidrule(lr){6-9}\cmidrule(lr){10-13}
                                                  & \multicolumn{2}{c}{valid} & \multicolumn{2}{c}{test} & \multicolumn{2}{c}{valid} & \multicolumn{2}{c}{test} & \multicolumn{2}{c}{valid} & \multicolumn{2}{c}{test} \\
    \midrule
    Vephormer (as in Table~\ref{tab:results}) & 19.21 & $_{\pm\!1.24}$ & 17.48 & $_{\pm\!0.85}$ & 28.34 & $_{\pm\!0.89}$ & 27.29 & $_{\pm\!0.70}$ & 10.62 & $_{\pm\!0.29}$ & 11.46 & $_{\pm\!0.57}$ \\
    \hspace{1em}$-$ attributes & 17.36 & $_{\pm\!0.70}$ & 14.38 & $_{\pm\!0.50}$ & 16.83 & $_{\pm\!2.07}$ & 15.42 & $_{\pm\!0.48}$ & 7.55 & $_{\pm\!0.29}$ & 7.50 & $_{\pm\!0.20}$ \\
    \hspace{1em}$-$ context tokens & 19.30 & $_{\pm\!1.06}$ & 16.69 & $_{\pm\!0.60}$ & 26.63 & $_{\pm\!0.68}$ & 26.06 & $_{\pm\!0.92}$ & 8.20 & $_{\pm\!0.51}$ & 9.08 & $_{\pm\!0.57}$ \\
    \hspace{1em}$-$ edge tokens & 16.88 & $_{\pm\!0.86}$ & 14.12 & $_{\pm\!0.37}$ & 21.36 & $_{\pm\!1.24}$ & 18.86 & $_{\pm\!1.11}$ & 9.91 & $_{\pm\!0.34}$ & 10.51 & $_{\pm\!0.39}$ \\
    \hspace{1em}$\to$ subgraph walks & 19.19 & $_{\pm\!1.15}$ & 17.22 & $_{\pm\!0.96}$ & 27.04 & $_{\pm\!1.36}$ & 25.52 & $_{\pm\!0.89}$ & 10.50 & $_{\pm\!0.44}$ & 11.11 & $_{\pm\!0.43}$ \\
    \hspace{1em}$-$ edge tokens, $\to$ subgraph walks & 17.43 & $_{\pm\!0.75}$ & 14.03 & $_{\pm\!0.78}$ & 21.11 & $_{\pm\!1.60}$ & 18.60 & $_{\pm\!1.27}$ & 10.08 & $_{\pm\!0.23}$ & 10.56 & $_{\pm\!0.32}$ \\
    \hspace{1em}$+$ message passing & 19.23 & $_{\pm\!0.71}$ & 17.29 & $_{\pm\!0.63}$ & 27.28 & $_{\pm\!0.92}$ & 26.93 & $_{\pm\!0.93}$ & 11.01 & $_{\pm\!0.44}$ & 11.79 & $_{\pm\!0.55}$ \\
    \addlinespace
    \multicolumn{13}{l}{\emph{walk depth}} \\
    0, no walk encoding & 15.88 & $_{\pm\!1.07}$ & 15.13 & $_{\pm\!0.50}$ & 26.24 & $_{\pm\!1.64}$ & 25.13 & $_{\pm\!1.37}$ & 7.42 & $_{\pm\!0.39}$ & 8.02 & $_{\pm\!0.40}$ \\
    1 & 19.38 & $_{\pm\!0.49}$ & 16.81 & $_{\pm\!0.98}$ & 27.40 & $_{\pm\!1.41}$ & 26.73 & $_{\pm\!0.74}$ & 10.88 & $_{\pm\!0.33}$ & 11.65 & $_{\pm\!0.37}$ \\
    2 & 19.85 & $_{\pm\!1.47}$ & 16.83 & $_{\pm\!0.94}$ & 27.94 & $_{\pm\!0.84}$ & 26.46 & $_{\pm\!0.65}$ & 10.92 & $_{\pm\!0.34}$ & 11.74 & $_{\pm\!0.51}$ \\
    3 (as in Table~\ref{tab:results}) & 19.21 & $_{\pm\!1.24}$ & 17.48 & $_{\pm\!0.85}$ & 28.34 & $_{\pm\!0.89}$ & 27.29 & $_{\pm\!0.70}$ & 10.62 & $_{\pm\!0.29}$ & 11.46 & $_{\pm\!0.57}$ \\
    5 & 19.95 & $_{\pm\!0.73}$ & 17.23 & $_{\pm\!0.91}$ & 27.48 & $_{\pm\!0.92}$ & 27.08 & $_{\pm\!0.98}$ & 10.74 & $_{\pm\!0.51}$ & 11.62 & $_{\pm\!0.47}$ \\
    7 & 18.97 & $_{\pm\!0.64}$ & 17.26 & $_{\pm\!0.68}$ & 27.61 & $_{\pm\!1.04}$ & 26.82 & $_{\pm\!0.71}$ & 10.37 & $_{\pm\!0.25}$ & 11.30 & $_{\pm\!0.38}$ \\
    9 & 19.11 & $_{\pm\!0.91}$ & 17.16 & $_{\pm\!1.03}$ & 27.37 & $_{\pm\!0.98}$ & 27.01 & $_{\pm\!0.96}$ & 10.17 & $_{\pm\!0.34}$ & 11.14 & $_{\pm\!0.55}$ \\
    \bottomrule
  \end{tabular}
\end{table}

%% file: tables/ablations_large.tex
\begin{table}[H]
  \centering
  \footnotesize
  \setlength{\tabcolsep}{1.0pt}
  \caption{Ablations and walk depth on ogbl-collab, ogbl-ppa, and Chameleon.
    The layout is that of Table~\ref{tab:ablations-planetoid}.
    Each cell is over seeds \seeds{0}{4} on ogbl-collab and Chameleon, and over the seeds its column gives on ogbl-ppa.
    A dash is a cell not run.
    Every Chameleon run averages its weights, as the reported configuration does there.}
  \label{tab:ablations-large}
  \begin{tabular}{lr@{}lr@{}lr@{}lr@{}lcr@{}lr@{}l}
    \toprule
                                                  & \multicolumn{4}{c}{ogbl-collab, Hits@50 (\%)} & \multicolumn{5}{c}{ogbl-ppa, Hits@100 (\%)} & \multicolumn{4}{c}{Chameleon, MRR (\%)} \\
    \cmidrule(lr){2-5}\cmidrule(lr){6-10}\cmidrule(lr){11-14}
                                                  & \multicolumn{2}{c}{valid} & \multicolumn{2}{c}{test} & \multicolumn{2}{c}{valid} & \multicolumn{2}{c}{test} & seeds & \multicolumn{2}{c}{valid} & \multicolumn{2}{c}{test} \\
    \midrule
    Vephormer (as in Table~\ref{tab:results}) & 71.14 & $_{\pm\!0.23}$ & 70.96 & $_{\pm\!0.43}$ & 86.75 & $_{\pm\!0.50}$ & 84.27 & $_{\pm\!0.45}$ & \seeds{0}{4} & 91.51 & $_{\pm\!1.50}$ & 88.27 & $_{\pm\!3.20}$ \\
    \hspace{1em}$-$ attributes & 67.67 & $_{\pm\!0.21}$ & 67.69 & $_{\pm\!0.46}$ & 85.31 & $_{\pm\!0.67}$ & 82.83 & $_{\pm\!0.39}$ & \seeds{0}{1} & 91.19 & $_{\pm\!0.71}$ & 84.82 & $_{\pm\!6.15}$ \\
    \hspace{1em}$-$ context tokens & 66.00 & $_{\pm\!0.13}$ & 66.35 & $_{\pm\!0.18}$ & 65.10 & $_{\pm\!0.92}$ & 65.12 & $_{\pm\!0.91}$ & \seeds{0}{1} & 89.19 & $_{\pm\!0.31}$ & 75.12 & $_{\pm\!4.60}$ \\
    \hspace{1em}$-$ edge tokens & 67.55 & $_{\pm\!0.18}$ & 67.42 & $_{\pm\!0.53}$ & 85.29 & $_{\pm\!0.06}$ & 83.29 & $_{\pm\!0.52}$ & \seeds{0}{1} & 89.38 & $_{\pm\!1.39}$ & 88.44 & $_{\pm\!1.91}$ \\
    \hspace{1em}$\to$ subgraph walks & 66.32 & $_{\pm\!0.02}$ & 66.63 & $_{\pm\!0.25}$ & 49.09 & $_{\pm\!0.41}$ & 49.15 & $_{\pm\!1.15}$ & \seeds{0}{1} & 90.12 & $_{\pm\!2.28}$ & 77.65 & $_{\pm\!6.87}$ \\
    \hspace{1em}\begin{tabular}[t]{@{}l@{}}$-$ edge tokens,\\ $\to$ subgraph walks\end{tabular} & 68.20 & $_{\pm\!0.18}$ & 67.56 & $_{\pm\!0.52}$ & 68.43 & $_{\pm\!1.18}$ & 68.88 & $_{\pm\!0.52}$ & \seeds{0}{1} & 91.44 & $_{\pm\!1.17}$ & 78.22 & $_{\pm\!9.38}$ \\
    \hspace{1em}$+$ message passing & 70.97 & $_{\pm\!0.47}$ & 70.98 & $_{\pm\!0.52}$ & 86.54 & $_{\pm\!0.31}$ & 84.74 & $_{\pm\!0.08}$ & \seeds{0}{1} & 88.84 & $_{\pm\!2.27}$ & 89.12 & $_{\pm\!2.07}$ \\
    \addlinespace
    \multicolumn{14}{l}{\emph{walk depth}} \\
    0, no walk encoding & 49.81 & $_{\pm\!0.12}$ & 49.03 & $_{\pm\!0.49}$ & 42.61 & $_{\pm\!0.41}$ & 41.26 & $_{\pm\!0.48}$ & \seeds{0}{1} & 82.05 & $_{\pm\!3.50}$ & 57.57 & $_{\pm\!9.07}$ \\
    1 & 65.98 & $_{\pm\!0.41}$ & 66.26 & $_{\pm\!0.68}$ & 58.73 & $_{\pm\!0.14}$ & 58.63 & $_{\pm\!1.25}$ & \seeds{0}{1} & 84.82 & $_{\pm\!5.09}$ & 79.93 & $_{\pm\!8.91}$ \\
    2 & 70.72 & $_{\pm\!0.27}$ & 71.23 & $_{\pm\!0.54}$ & 82.32 & $_{\pm\!0.18}$ & 81.18 & $_{\pm\!0.72}$ & \seeds{0}{1} & 90.31 & $_{\pm\!1.21}$ & 81.67 & $_{\pm\!4.87}$ \\
    3 (as in Table~\ref{tab:results}) & 71.14 & $_{\pm\!0.23}$ & 70.96 & $_{\pm\!0.43}$ & 86.75 & $_{\pm\!0.50}$ & 84.27 & $_{\pm\!0.45}$ & \seeds{0}{4} & 91.51 & $_{\pm\!1.50}$ & 88.27 & $_{\pm\!3.20}$ \\
    5 & 70.90 & $_{\pm\!0.30}$ & 70.74 & $_{\pm\!0.60}$ & \multicolumn{2}{c}{--} & \multicolumn{2}{c}{--} & -- & 91.53 & $_{\pm\!1.07}$ & 88.30 & $_{\pm\!3.05}$ \\
    7 & \multicolumn{2}{c}{--} & \multicolumn{2}{c}{--} & \multicolumn{2}{c}{--} & \multicolumn{2}{c}{--} & -- & 91.84 & $_{\pm\!1.24}$ & 87.72 & $_{\pm\!0.54}$ \\
    9 & \multicolumn{2}{c}{--} & \multicolumn{2}{c}{--} & \multicolumn{2}{c}{--} & \multicolumn{2}{c}{--} & -- & 91.26 & $_{\pm\!1.54}$ & 85.90 & $_{\pm\!3.59}$ \\
    \bottomrule
  \end{tabular}
\end{table}

%% file: tables/collab_history.tex
\begin{table}[H]
  \centering
  \small
  \setlength{\tabcolsep}{4pt}
  \caption{The edges' history on ogbl-collab, by Hits@50 over seeds \seeds{0}{4}.
    Each cell is mean$_{\pm\text{std}}$, and each row's paired difference from the row above is mean$_{\pm\text{se}}$.
    The history is three numbers of an edge token's own pair, read from the graph its query reads, namely the pair's number of collaborations, their summed weight, and the years since the last of them.}
  \label{tab:collab-history}
  \begin{tabular}{lcccc}
    \toprule
                                                  & \multicolumn{2}{c}{Hits@50 (\%)} & \multicolumn{2}{c}{against the row above} \\
    \cmidrule(lr){2-3}\cmidrule(lr){4-5}
    the edges' data                               & valid       & test        & valid & test \\
    \midrule
    no edge data ($-$ attributes in Table~\ref{tab:ablations}) & 67.67$_{\pm\!0.21}$ & 67.69$_{\pm\!0.46}$ &  &  \\
    the query edge's count of collaborations & 68.53$_{\pm\!0.28}$ & 68.71$_{\pm\!0.28}$ & $+0.85_{\pm 0.17}$ & $+1.02_{\pm 0.26}$ \\
    the same, and every edge token's history & 71.07$_{\pm\!0.09}$ & 70.48$_{\pm\!0.31}$ & $+2.54_{\pm 0.11}$ & $+1.77_{\pm 0.24}$ \\
    every edge token's history alone (as in Table~\ref{tab:results}) & 71.14$_{\pm\!0.23}$ & 70.96$_{\pm\!0.43}$ & $+0.07_{\pm 0.10}$ & $+0.47_{\pm 0.32}$ \\
    \bottomrule
  \end{tabular}
\end{table}

%% file: sections/appendix_probe.tex
\section{Probing the encodings for CN, AA, and RA}
\label{app:probe}

This appendix tests whether the heuristics are where Proposition~\ref{prop:heuristics} places them, RA in the query-edge token alone and every degree-weighted score in a sum over the context tokens.
Following PENCIL's heuristic regression \citep{pencil2026}, small MLP probes read each heuristic from the standardized walk inputs the model actually reads.
Table~\ref{tab:probe-main} summarizes the result, and the rest of the appendix gives the probe with every token set, every query, and the context tokens with and without the query tokens beside them, and says how the probes are fitted.

\begin{table}[ht]
  \input{tables/probe_main}
\end{table}

The placement holds.
RA is read almost exactly from the query tokens on every graph.
CN is read from them only in part on the Planetoid graphs, because the query tokens see the common neighbors only through RA's inverse-degree weights, and undoing those weights needs each common neighbor's degree, which only the context tokens carry.
Adding the context closes most of this gap.
The probes also recover AA, and CN on the OGB graphs, from the query tokens, although neither is a function of them alone.
There both correlate with what the tokens hold, above all RA, and a high $R^2$ cannot tell such a correlation from an exact function.

This placement also bears on the context ablation.
On ogbl-ppa the query tokens already carry the heuristics, yet without the context tokens the score falls by nearly a quarter (Table~\ref{tab:ablations}).
Thus, the context likely adds structure beyond the heuristics.
Yet this is an inference, since the probe shows only that the heuristics are readable from the query tokens, not that the model reads them.

\paragraph{Token sets.}
The probe reads the walk encodings of Section~\ref{sec:cells}, without attributes, on two token sets of Section~\ref{sec:tokens}.
The token set at $\delta = 2$, the query tokens and the edges incident to them, is what the reported configuration uses on the OGB graphs, and the one at $\delta = 4$, every vertex and edge of the one-hop ball, is what it uses on the Planetoid graphs.
Table~\ref{tab:probe} reports each graph on the token set of the reported configuration there, and Table~\ref{tab:probe-full} reports the Planetoid graphs on both.

\paragraph{Queries.}
The queries are the test positives, up to 5,000 of them, each with 20 negatives.
On the Planetoid graphs the negatives come from the positive's own row of HeaRT negatives, and on ogbl-collab and ogbl-ppa from the original protocol's shared random pool, with ogbl-collab's queries read on its test graph, the edges dated 2007 or later with the validation edges added.
That is 11,067 queries on cora, 9,555 on citeseer, 93,072 on pubmed, and 105,000 on each OGB graph.
The heuristics are nonzero only for a query with a common neighbor, and on the Planetoid graphs such queries are few, 0.125, 0.082, and 0.292 of the queries, and 0.43, 0.35, and 0.28 of the positives.
On ogbl-collab they are 0.65 of the positives but 0.031 of the queries, and on ogbl-ppa 0.95 and 0.052, since the negatives are random pairs.

\paragraph{Inputs and probes.}
A token's input is its standardized row of walk probabilities, captured as the first block receives it.
We fit five probes to $\log(1 + h)$ for each heuristic $h$ computed on the training graph.
The \emph{query tokens} probe is a two-layer MLP on the rows of the query edge and its two endpoints.
The four set probes pass each context token's row through a shared two-layer MLP, pool over the context tokens by summing or by averaging, and read the pool with a second two-layer MLP.
The \emph{with query} probes give the shared MLP the three query tokens' rows beside each context row, and the \emph{alone} probes give it the context row only.
Every MLP has width 64, and each probe is trained full-batch with Adam at a learning rate of 0.003 for 3,000 steps on 0.8 of the queries and scored on the other 0.2.
Each entry of the tables is the mean over three such splits.

\input{tables/probe}

\paragraph{What the table shows.}
Table~\ref{tab:probe} gives each graph on the token set of the reported configuration there, over the queries with a common neighbor.
The query tokens recover RA at 0.998 to 1.000 on every graph, as the ratio of returns in Proposition~\ref{prop:heuristics} provides.
They do not recover the common-neighbor count on the Planetoid graphs, at 0.71 to 0.80.
This is because the query-edge token's depth-2 return weights each common neighbor by its inverse degree, which the context tokens carry and the query tokens do not.
With the context averaged, the count rises to 0.92 to 0.99, and with it summed to 0.85 to 0.97.
AA lies between the two and is nearly recovered from the query tokens, at 0.93 to 0.99.
On ogbl-collab and ogbl-ppa the query tokens give the count at 0.956 and 0.968, and the context adds at most 0.022 and 0.012.
Averaging the context is at or above summing it in every entry of the table.

\input{tables/probe_full}

\paragraph{What the full table adds.}
Over all queries the query tokens read the count at 0.95 to 0.98 on the Planetoid graphs, well above their 0.71 to 0.80 on the queries with a common neighbor.
They can tell the two kinds of query apart exactly, since resource allocation is zero exactly when the count is.
And on these graphs most queries have no common neighbor.
Therefore, the harder subset is the one Table~\ref{tab:probe} reports.
Over the queries with a common neighbor, the context alone, summed, reads the count at 0.96 to 0.99 at $\delta = 4$.
This probe has the form of Proposition~\ref{prop:heuristics}(ii)(a) at the largest token set, a sum over the context tokens of a function of each token's own walk probabilities.
At $\delta = 2$ the same probe reads 0.72 to 0.88.
The decoder of Appendix~\ref{app:heuristic-proofs} shows that the incident edges' own returns and relative walk probabilities suffice in principle.
Thus, the lower fitted accuracy likely reflects the difficulty of learning that decoder rather than information missing from the complete set of incident edges.
The probe recovers the count more accurately at $\delta = 4$ than at $\delta = 2$, at 0.92 to 0.99 against 0.91 to 0.93 with the query tokens beside each context token and averaged.

%% file: tables/probe_main.tex
\centering
\small
\setlength{\tabcolsep}{2pt}
\caption{Held-out $R^2$ of MLP probes reading each heuristic from the query tokens, and CN also with the context tokens averaged beside them (Appendix~\ref{app:probe}).}
\label{tab:probe-main}
\begin{tabular}[t]{lcccc}
  \toprule
           & \multicolumn{3}{c}{query tokens} & +context \\
  \cmidrule(lr){2-4}\cmidrule(lr){5-5}
  graph    & CN                               & AA    & RA    & CN \\
  \midrule
  cora     & 0.777                            & 0.990 & 0.999 & 0.923 \\
  citeseer & 0.799                            & 0.974 & 0.998 & 0.965 \\
  pubmed   & 0.710                            & 0.932 & 1.000 & 0.989 \\
  collab & 0.956                         & 0.983 & 0.999 & 0.978 \\
  ppa & 0.968                            & 0.982 & 0.999 & 0.980 \\
  \bottomrule
\end{tabular}

%% file: tables/probe.tex
\begin{table}[H]
  \centering
  \small
  \caption{Held-out $R^2$ of probes fitted to $\log(1 + h)$ for each heuristic $h$, over the queries with a common neighbor, each graph on the token set of the reported configuration, $\delta = 4$ on the Planetoid graphs and $\delta = 2$ on ogbl-collab and ogbl-ppa.
    \emph{Query tokens}: an MLP on the rows of the query edge and its two endpoints.
    \emph{Context}: a shared MLP on each context token's row beside the query tokens' rows, summed or averaged over the context tokens, then a second MLP.
  Each entry is the mean over three held-out splits of up to 5,000 test positives with 20 negatives each.
  Table~\ref{tab:probe-full} gives every query, both token sets, and the context alone.}
  \label{tab:probe}
  \begin{tabular}{lccccccccc}
    \toprule
             & \multicolumn{3}{c}{query tokens} & \multicolumn{3}{c}{context, summed} & \multicolumn{3}{c}{context, averaged} \\
    \cmidrule(lr){2-4}\cmidrule(lr){5-7}\cmidrule(lr){8-10}
    graph    & CN                               & AA                                  & RA    & CN    & AA    & RA    & CN    & AA    & RA \\
    \midrule
    cora     & 0.777                            & 0.990                               & 0.999 & 0.848 & 0.982 & 0.993 & 0.923 & 0.995 & 0.999 \\
    citeseer & 0.799                            & 0.974                               & 0.998 & 0.948 & 0.987 & 0.995 & 0.965 & 0.994 & 1.000 \\
    pubmed   & 0.710                            & 0.932                               & 1.000 & 0.973 & 0.987 & 0.996 & 0.989 & 0.993 & 1.000 \\
    ogbl-collab & 0.956 & 0.983 & 0.999 & 0.966 & 0.986 & 0.997 & 0.978 & 0.992 & 1.000 \\
    ogbl-ppa & 0.968                            & 0.982                               & 0.999 & 0.967 & 0.980 & 0.988 & 0.980 & 0.990 & 1.000 \\
    \bottomrule
  \end{tabular}
\end{table}

%% file: tables/probe_full.tex
\begin{table}[H]
  \centering
  \small
  \caption{Held-out $R^2$ of every probe on both token sets of Section~\ref{sec:tokens}, extent 4 ($\delta = 2$) and extent 8 ($\delta = 4$), over all queries and over those with a common neighbor.
    \emph{Query tokens} reads the query edge and its two endpoints.
    \emph{Context with query} reads each context token beside them through a shared network and then sums or averages over the context tokens, and \emph{context alone} does the same without the query tokens beside each context token.
  The target is $\log(1 + h)$ on the training graph, and each entry is the mean over three held-out splits.}
  \label{tab:probe-full}
  \begin{tabular}{lcccccc}
    \toprule
                                       & \multicolumn{3}{c}{all queries} & \multicolumn{3}{c}{with a common neighbor} \\
    \cmidrule(lr){2-4}\cmidrule(lr){5-7}
    probe                              & CN                              & AA    & RA    & CN    & AA    & RA \\
    \midrule
    \multicolumn{7}{l}{\emph{cora, extent 4}} \\
    \quad query tokens                 & 0.983                           & 0.996 & 1.000 & 0.798 & 0.990 & 0.999 \\
    \quad context with query, summed   & 0.985                           & 0.995 & 0.996 & 0.834 & 0.985 & 0.994 \\
    \quad context with query, averaged & 0.992                           & 0.998 & 1.000 & 0.908 & 0.994 & 1.000 \\
    \quad context alone, summed        & 0.961                           & 0.988 & 0.993 & 0.716 & 0.975 & 0.990 \\
    \quad context alone, averaged      & 0.944                           & 0.981 & 0.995 & 0.652 & 0.969 & 0.994 \\
    \midrule
    \multicolumn{7}{l}{\emph{cora, extent 8}} \\
    \quad query tokens                 & 0.981                           & 0.996 & 0.999 & 0.777 & 0.990 & 0.999 \\
    \quad context with query, summed   & 0.986                           & 0.994 & 0.995 & 0.848 & 0.982 & 0.993 \\
    \quad context with query, averaged & 0.993                           & 0.998 & 1.000 & 0.923 & 0.995 & 0.999 \\
    \quad context alone, summed        & 0.996                           & 0.992 & 0.992 & 0.962 & 0.980 & 0.988 \\
    \quad context alone, averaged      & 0.993                           & 0.996 & 0.997 & 0.946 & 0.992 & 0.997 \\
    \midrule
    \multicolumn{7}{l}{\emph{citeseer, extent 4}} \\
    \quad query tokens                 & 0.974                           & 0.992 & 0.999 & 0.795 & 0.974 & 0.999 \\
    \quad context with query, summed   & 0.982                           & 0.990 & 0.997 & 0.858 & 0.968 & 0.996 \\
    \quad context with query, averaged & 0.992                           & 0.997 & 1.000 & 0.931 & 0.988 & 1.000 \\
    \quad context alone, summed        & 0.978                           & 0.989 & 0.995 & 0.870 & 0.973 & 0.993 \\
    \quad context alone, averaged      & 0.961                           & 0.985 & 0.995 & 0.813 & 0.969 & 0.993 \\
    \midrule
    \multicolumn{7}{l}{\emph{citeseer, extent 8}} \\
    \quad query tokens                 & 0.975                           & 0.992 & 0.999 & 0.799 & 0.974 & 0.998 \\
    \quad context with query, summed   & 0.993                           & 0.996 & 0.997 & 0.948 & 0.987 & 0.995 \\
    \quad context with query, averaged & 0.995                           & 0.998 & 1.000 & 0.965 & 0.994 & 1.000 \\
    \quad context alone, summed        & 0.997                           & 0.995 & 0.992 & 0.983 & 0.984 & 0.986 \\
    \quad context alone, averaged      & 0.996                           & 0.997 & 0.998 & 0.978 & 0.991 & 0.997 \\
    \midrule
    \multicolumn{7}{l}{\emph{pubmed, extent 4}} \\
    \quad query tokens                 & 0.955                           & 0.978 & 1.000 & 0.716 & 0.934 & 1.000 \\
    \quad context with query, summed   & 0.986                           & 0.992 & 0.999 & 0.915 & 0.977 & 0.999 \\
    \quad context with query, averaged & 0.988                           & 0.993 & 1.000 & 0.925 & 0.980 & 1.000 \\
    \quad context alone, summed        & 0.971                           & 0.987 & 0.995 & 0.876 & 0.970 & 0.994 \\
    \quad context alone, averaged      & 0.960                           & 0.979 & 0.994 & 0.844 & 0.952 & 0.993 \\
    \midrule
    \multicolumn{7}{l}{\emph{pubmed, extent 8}} \\
    \quad query tokens                 & 0.954                           & 0.977 & 1.000 & 0.710 & 0.932 & 1.000 \\
    \quad context with query, summed   & 0.995                           & 0.995 & 0.997 & 0.973 & 0.987 & 0.996 \\
    \quad context with query, averaged & 0.998                           & 0.998 & 1.000 & 0.989 & 0.993 & 1.000 \\
    \quad context alone, summed        & 0.999                           & 0.997 & 0.996 & 0.993 & 0.992 & 0.994 \\
    \quad context alone, averaged      & 0.997                           & 0.997 & 0.999 & 0.986 & 0.992 & 0.998 \\
    \midrule
    \multicolumn{7}{l}{\emph{ogbl-collab, extent 4}} \\
    \quad query tokens                 & 0.989                           & 0.994 & 1.000 & 0.956 & 0.983 & 0.999 \\
    \quad context with query, summed   & 0.992                           & 0.995 & 0.999 & 0.966 & 0.986 & 0.997 \\
    \quad context with query, averaged & 0.995                           & 0.997 & 1.000 & 0.978 & 0.992 & 1.000 \\
    \quad context alone, summed        & 0.990                           & 0.994 & 0.995 & 0.962 & 0.983 & 0.990 \\
    \quad context alone, averaged      & 0.987                           & 0.993 & 0.998 & 0.949 & 0.981 & 0.997 \\
    \midrule
    \multicolumn{7}{l}{\emph{ogbl-ppa, extent 4}} \\
    \quad query tokens                 & 0.993                           & 0.994 & 0.999 & 0.968 & 0.982 & 0.999 \\
    \quad context with query, summed   & 0.992                           & 0.993 & 0.993 & 0.967 & 0.980 & 0.988 \\
    \quad context with query, averaged & 0.996                           & 0.997 & 1.000 & 0.980 & 0.990 & 1.000 \\
    \quad context alone, summed        & 0.987                           & 0.989 & 0.983 & 0.950 & 0.969 & 0.968 \\
    \quad context alone, averaged      & 0.989                           & 0.991 & 0.992 & 0.956 & 0.975 & 0.985 \\
    \bottomrule
  \end{tabular}
\end{table}

%% file: sections/appendix_size_and_cost.tex
\section{Model size, training and inference cost}
\label{app:efficiency}

This appendix sets Vephormer's size and cost beside the published models', since a model with few parameters can still be expensive to run.
It supports the comparisons by size and by scoring time on ogbl-ppa in Section~\ref{sec:results} (Figures~\ref{fig:ppa-params} and~\ref{fig:ppa-time}).
It gives the parameter counts on ogbl-ppa (Appendix~\ref{app:params}), the seconds of inference and training on ogbl-ppa and their operations on every graph (Appendix~\ref{app:cost-models}), what computing the encodings costs (Appendix~\ref{app:cost-encodings}), and the operations to score one pair alone (Appendix~\ref{app:cost-one-pair}).

\subsection{Parameter counts}
\label{app:params}

Figure~\ref{fig:ppa-params} places Vephormer beside the published models on ogbl-ppa by size, at 4.42 million parameters against PENCIL's estimated 13.6 million and GraphGPT's 2.03 billion (Table~\ref{tab:params}).
Unlike the identifier-based models' embeddings, no parameter of Vephormer grows with the number of vertices.
On ogbl-citation2, Vephormer's reported configuration has 4.44 million parameters, against the 133 million of GraphGPT's entry on the OGB leaderboard, whose 93.05 Table~\ref{tab:results} reports.

\input{figures/ppa_params}
\input{tables/params}

\subsection{Inference and training against the published models}
\label{app:cost-models}

A model's parameter count does not determine the operations it spends on each candidate.
A model that encodes the graph once scores each candidate with a small decoder, whereas Vephormer runs its transformer over every candidate's own tokens.
So in Table~\ref{tab:cost-ppa} we time every model on ogbl-ppa through its release's own code at its released configuration, from a random initialization, on one GPU with nothing else running.
We also count the floating-point operations of its network, one multiply-add being two operations, and Table~\ref{tab:cost-graphs} counts them on every graph.
Work outside the network, such as subgraph extraction, sketches, and Vephormer's walk features, is in the times but not in the counts.

\input{tables/cost_ppa}

To score a test set, Vephormer's network spends more operations than every model that encodes the graph once and every heuristic-informed model, on every graph, save SEAL on pubmed and Link-MoE at Planetoid configurations its authors never ran.
For example, on ogbl-ppa it spends 120 times SEAL's, 570 times Optimized GAE's, and 4,200 times GCN's.
But it spends less than the other two transformers over a pair's own sequence, PENCIL on every graph and GraphGPT on the two graphs it has a configuration for.

In time, Vephormer takes about six times NCNC's seconds to score the ogbl-ppa test set, 120 to 180 times those of GCN, SAGE, GAE, and NCN, and 560 times Optimized GAE's.
But it takes a third of PENCIL's, a quarter of SEAL's, and a sixtieth of GraphGPT's.
Of its 1,120 seconds, the network takes 166, and the rest goes to the walks computed once on the graph and to the encodings of each candidate.
Figure~\ref{fig:ppa-time} plots each model's mean seconds against its test Hits@100 in Table~\ref{tab:results}.

In training, an epoch is the unit to compare, since the epochs of a run are set by each release's schedule or early stop rather than by its network.
On one RTX 4090 an epoch of Vephormer takes 7,646 seconds, against 28,432 for PENCIL and 194 for Optimized GAE (Figure~\ref{fig:ppa-params}, bottom right).
Its network does $1.59 \times 10^{17}$ operations in an epoch, against $1.21 \times 10^{18}$ and $1.21 \times 10^{15}$ (bottom left).
Over a run, Vephormer's 60 epochs take 127.4 hours on that GPU, against 118.5 for PENCIL's 15 and 43.2 for Optimized GAE's 800.
On the four RTX PRO 6000 GPUs that trained Vephormer, its 60 epochs take about 20 hours.
These hours count the training epochs alone, without evaluation.

\input{tables/cost_graphs}

\subsection{The cost of computing the encodings}
\label{app:cost-encodings}

Everything the encodings cost is in the first three rows of Table~\ref{tab:cost}, 641 seconds on a run that trained Vephormer on ogbl-ppa without attributes, which the encodings do not read.
That is half of one training epoch and 0.007 of the run.
And it is stored on disk under the graph, the edge set, the encodings' specification, and the code that computes them, so a second run on the same graph pays none of it.
PENCIL judges positional encodings such as these often infeasible for link prediction, ``because they are processed offline or require entire graph structure'' \citep{pencil2026}.
Yet editable RWPE reads the whole graph once, at the cost above, rather than once per query.
PENCIL also times the per-subgraph alternative on a synthetic graph of 10,000 vertices of mean degree 15 \citep[Table 14]{pencil2026}.
There a two-hop subgraph of up to 1,862 vertices takes 60 ms to extract with its depth-8 random-walk encoding.
The time grows 8.6-fold from 7 ms at 842 vertices, against the 10.8-fold that $O(K s^{3})$ predicts for that growth in size.
At that rate, computed once per query on such a two-hop subgraph at PENCIL's one negative per positive, the encodings of the 42 million training queries of one ogbl-ppa epoch would take a month at depth 8 and about 11 days at the depth 3 used here.
And the training graph of ogbl-ppa, of mean degree 73.7, is five times as dense as the synthetic graph.

\input{tables/cost}

\subsection{The network's cost of scoring one pair}
\label{app:cost-one-pair}

Table~\ref{tab:cost-one-pair} counts the operations of each model's network to score one ogbl-ppa pair when no other pair is scored, as Table~\ref{tab:cost-ppa} counts them, with the work outside the network left out for every model.
A model whose network encodes the whole graph makes that pass even for one pair, so its count is its operations once for the graph plus its operations per pair.
A model whose network makes no pass over the whole graph spends its operations per pair alone, with no batch to pad.

\input{tables/cost_one_pair}

Thus, whether a pass over the whole graph saves operations depends on how many pairs share it.
Over a whole test set, as in Table~\ref{tab:cost-ppa}, millions of pairs share it, and the models that make it spend far fewer operations than Vephormer.
But when only a few pairs are asked about, such as which of two candidate links is the more likely, the pass dominates.
Vephormer's network then spends fewer operations than that of every model that makes one, until the pass is shared by about 24 pairs for GAE, NCN, NCNC, and LPFormer, 180 to 280 for GCN, Neo-GNN, MPLP+, and SAGE, 550 for Optimized GAE, and 1,500 for Link-MoE.
And every one of these models scores below Vephormer on ogbl-ppa (Table~\ref{tab:results}).

%% file: figures/ppa_params.tex
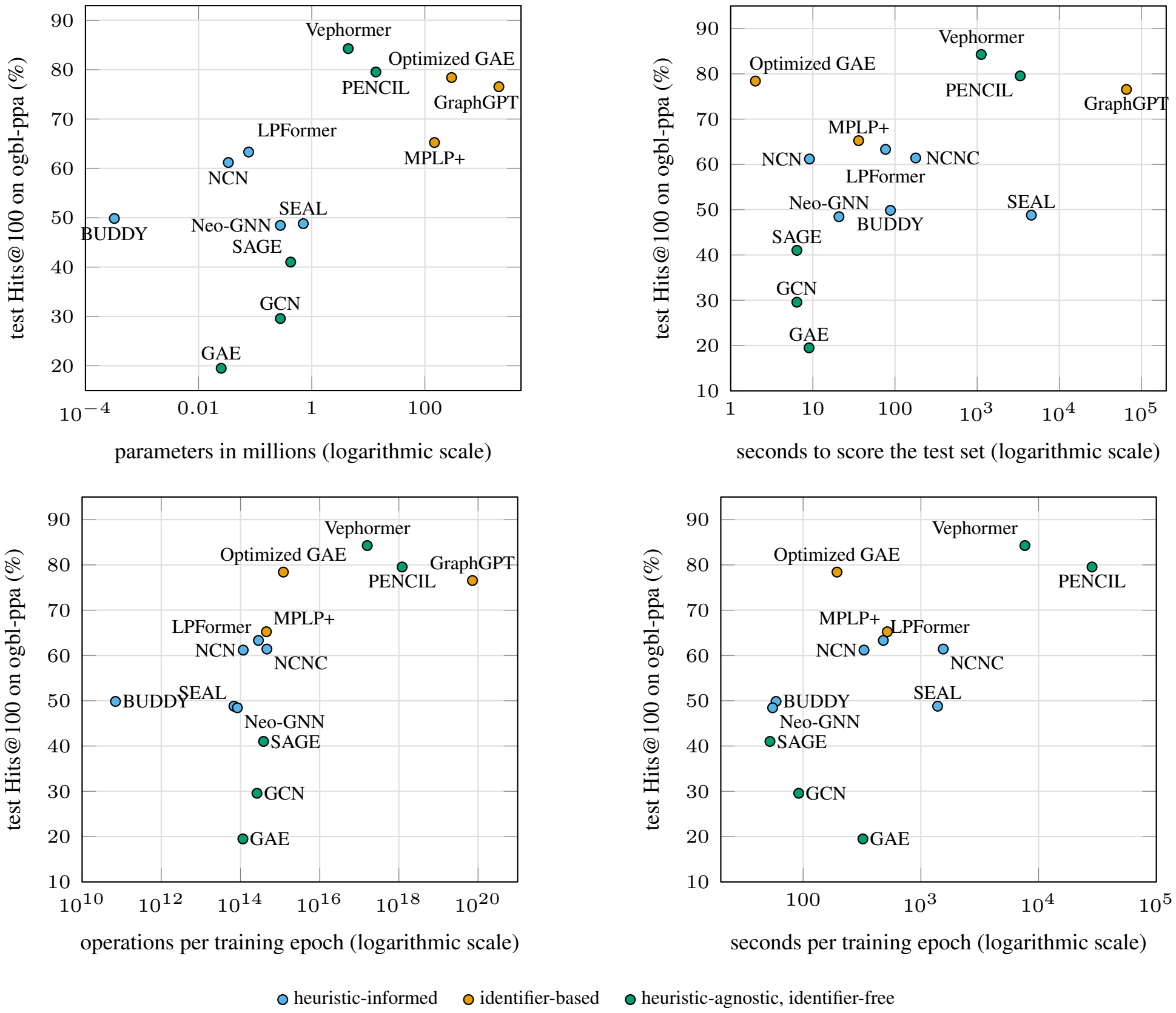
\begin{figure}[H]
  \centering
  \definecolor{okabesky}{HTML}{56B4E9}\definecolor{okabeorange}{HTML}{E69F00}\definecolor{okabegreen}{HTML}{009E73}
  \def\ppaplotwidth{4.75cm}\def\ppaplotheight{4.2cm}
  \begin{minipage}[t]{0.495\linewidth}
    \centering
    \input{figures/ppa_params_plot}
  \end{minipage}\hfill
  \begin{minipage}[t]{0.495\linewidth}
    \centering
    \def\ppanolegend{}\input{figures/ppa_time_plot}
  \end{minipage}

  \medskip
  \begin{minipage}[t]{0.495\linewidth}
    \centering
    \def\ppanolegend{}\input{figures/ppa_flops_plot}
  \end{minipage}\hfill
  \begin{minipage}[t]{0.495\linewidth}
    \centering
    \def\ppanolegend{}\input{figures/ppa_train_plot}
  \end{minipage}

  \smallskip
  \ref*{ppalegend}
  \caption{Test Hits@100 on ogbl-ppa against parameter count (top left), the seconds to score the test set (top right, as Figure~\ref{fig:ppa-time}), and the operations (bottom left) and the seconds (bottom right) of one training epoch.
    Vephormer has 4.42 million parameters.
    A model missing from a panel lacks that measurement.
    (Tables~\ref{tab:params} and~\ref{tab:cost-ppa} give every number, and Appendix~\ref{app:cost-models} says how each model was timed.)}
  \label{fig:ppa-params}
\end{figure}

%% file: figures/ppa_params_plot.tex
\definecolor{okabesky}{HTML}{56B4E9}
\definecolor{okabeorange}{HTML}{E69F00}
\definecolor{okabegreen}{HTML}{009E73}
\begin{tikzpicture}
  \begin{axis}[
      scale only axis, width=\ppaplotwidth, height=\ppaplotheight,
      xmode=log, log basis x=10, xmin=0.0001, xmax=5000,
      xtick={0.0001,0.01,1,100}, xticklabels={$10^{-4}$,$0.01$,$1$,$100$},
      ymin=15, ymax=93, ytick={20,30,40,50,60,70,80,90},
      grid=both, grid style={draw=gray!25}, minor grid style={draw=gray!12},
      tick label style={font=\fontsize{6}{7}\selectfont}, label style={font=\scriptsize},
      xlabel={parameters in millions (logarithmic scale)}, ylabel={test Hits@100 on ogbl-ppa (\%)},
      nodes near coords, point meta=explicit symbolic,
      visualization depends on={value \thisrow{anchor} \as \labelanchor},
      visualization depends on={value \thisrow{yshift} \as \labelyshift},
      visualization depends on={value \thisrow{xshift} \as \labelxshift},
      every node near coord/.append style={font=\fontsize{6}{7}\selectfont, anchor=\labelanchor, xshift=\labelxshift,
      yshift=\labelyshift, inner sep=2.5pt},
      clip=false,
      legend to name=ppalegend, legend columns=3, legend style={font=\fontsize{6}{7}\selectfont, draw=none, /tikz/every even column/.append style={column sep=6pt}},
      legend cell align=left,
      informed/.style={only marks, mark=*, mark size=1.5pt, color=black, fill=okabesky},
      idbased/.style={only marks, mark=*, mark size=1.5pt, color=black, fill=okabeorange},
      plain/.style={only marks, mark=*, mark size=1.5pt, color=black, fill=okabegreen},
    ]
    \addlegendimage{only marks, mark=*, mark size=1.5pt, color=black, fill=okabesky}\addlegendentry{heuristic-informed}
    \addlegendimage{only marks, mark=*, mark size=1.5pt, color=black, fill=okabeorange}\addlegendentry{identifier-based}
    \addlegendimage{only marks, mark=*, mark size=1.5pt, color=black, fill=okabegreen}\addlegendentry{heuristic-agnostic, identifier-free}
    \addplot[informed, forget plot] table[x=params_m, y expr=100*\thisrow{hits}, meta=method, col sep=tab, discard if
    not={group}{informed}] {figures/ppa_params.tsv};
    \addplot[idbased, forget plot] table[x=params_m, y expr=100*\thisrow{hits}, meta=method, col sep=tab, discard if
    not={group}{id}] {figures/ppa_params.tsv};
    \addplot[plain, forget plot] table[x=params_m, y expr=100*\thisrow{hits}, meta=method, col sep=tab, discard if
    not={group}{plain}] {figures/ppa_params.tsv};
  \end{axis}
\end{tikzpicture}

%% file: figures/ppa_flops_plot.tex
\definecolor{okabesky}{HTML}{56B4E9}
\definecolor{okabeorange}{HTML}{E69F00}
\definecolor{okabegreen}{HTML}{009E73}
\begin{tikzpicture}
  \begin{axis}[
      scale only axis, width=\ppaplotwidth, height=\ppaplotheight,
      xmode=log, log basis x=10, xmin=1e10, xmax=1e21,
      xtick={1e10,1e12,1e14,1e16,1e18,1e20},
      xticklabels={$10^{10}$,$10^{12}$,$10^{14}$,$10^{16}$,$10^{18}$,$10^{20}$},
      ymin=10, ymax=95, ytick={10,20,30,40,50,60,70,80,90},
      grid=both, grid style={draw=gray!25}, minor grid style={draw=gray!12},
      tick label style={font=\fontsize{6}{7}\selectfont}, label style={font=\scriptsize},
      xlabel={operations per training epoch (logarithmic scale)}, ylabel={test Hits@100 on ogbl-ppa (\%)},
      nodes near coords, point meta=explicit symbolic,
      visualization depends on={value \thisrow{anchor} \as \labelanchor},
      visualization depends on={value \thisrow{yshift} \as \labelyshift},
      visualization depends on={value \thisrow{xshift} \as \labelxshift},
      every node near coord/.append style={font=\fontsize{6}{7}\selectfont, anchor=\labelanchor, xshift=\labelxshift,
      yshift=\labelyshift, inner sep=2pt},
      clip=false,
      legend style={at={(0.97,0.03)}, anchor=south east, font=\fontsize{6}{7}\selectfont, cells={anchor=west}},
      legend cell align=left,
      informed/.style={only marks, mark=*, mark size=1.5pt, color=black, fill=okabesky},
      idbased/.style={only marks, mark=*, mark size=1.5pt, color=black, fill=okabeorange},
      plain/.style={only marks, mark=*, mark size=1.5pt, color=black, fill=okabegreen},
      table/ppa time/.style={x=flops, y expr=100*\thisrow{hits}, meta=method, col sep=tab, comment chars={\#}},
    ]
\ifdefined\ppanolegend\else
    \addlegendimage{informed}\addlegendentry{heuristic-informed}
    \addlegendimage{idbased}\addlegendentry{identifier-based}
    \addlegendimage{plain}\addlegendentry{\shortstack[l]{heuristic-agnostic,\\identifier-free}}
\fi
    \addplot[informed, forget plot] table[ppa time, discard if not={group}{informed}] {figures/ppa_flops.tsv};
    \addplot[idbased, forget plot] table[ppa time, discard if not={group}{id}] {figures/ppa_flops.tsv};
    \addplot[plain, forget plot] table[ppa time, discard if not={group}{plain}] {figures/ppa_flops.tsv};
  \end{axis}
\end{tikzpicture}

%% file: figures/ppa_train_plot.tex
\definecolor{okabesky}{HTML}{56B4E9}
\definecolor{okabeorange}{HTML}{E69F00}
\definecolor{okabegreen}{HTML}{009E73}
\begin{tikzpicture}
  \begin{axis}[
      scale only axis, width=\ppaplotwidth, height=\ppaplotheight,
      xmode=log, log basis x=10, xmin=20, xmax=100000,
      xtick={100,1000,10000,100000},
      xticklabels={$100$,$10^{3}$,$10^{4}$,$10^{5}$},
      ymin=10, ymax=95, ytick={10,20,30,40,50,60,70,80,90},
      grid=both, grid style={draw=gray!25}, minor grid style={draw=gray!12},
      tick label style={font=\fontsize{6}{7}\selectfont}, label style={font=\scriptsize},
      xlabel={seconds per training epoch (logarithmic scale)}, ylabel={test Hits@100 on ogbl-ppa (\%)},
      nodes near coords, point meta=explicit symbolic,
      visualization depends on={value \thisrow{anchor} \as \labelanchor},
      visualization depends on={value \thisrow{yshift} \as \labelyshift},
      visualization depends on={value \thisrow{xshift} \as \labelxshift},
      every node near coord/.append style={font=\fontsize{6}{7}\selectfont, anchor=\labelanchor, xshift=\labelxshift,
      yshift=\labelyshift, inner sep=2pt},
      clip=false,
      legend style={at={(0.97,0.03)}, anchor=south east, font=\fontsize{6}{7}\selectfont, cells={anchor=west}},
      legend cell align=left,
      informed/.style={only marks, mark=*, mark size=1.5pt, color=black, fill=okabesky},
      idbased/.style={only marks, mark=*, mark size=1.5pt, color=black, fill=okabeorange},
      plain/.style={only marks, mark=*, mark size=1.5pt, color=black, fill=okabegreen},
      table/ppa time/.style={x=seconds, y expr=100*\thisrow{hits}, meta=method, col sep=tab, comment chars={\#}},
    ]
\ifdefined\ppanolegend\else
    \addlegendimage{informed}\addlegendentry{heuristic-informed}
    \addlegendimage{idbased}\addlegendentry{identifier-based}
    \addlegendimage{plain}\addlegendentry{\shortstack[l]{heuristic-agnostic,\\identifier-free}}
\fi
    \addplot[informed, forget plot] table[ppa time, discard if not={group}{informed}] {figures/ppa_train.tsv};
    \addplot[idbased, forget plot] table[ppa time, discard if not={group}{id}] {figures/ppa_train.tsv};
    \addplot[plain, forget plot] table[ppa time, discard if not={group}{plain}] {figures/ppa_train.tsv};
  \end{axis}
\end{tikzpicture}

%% file: tables/params.tex
\begin{table}[H]
  \centering
  \small
  \setlength{\tabcolsep}{4pt}
  \caption{Parameter counts on ogbl-ppa, the points of Figure~\ref{fig:ppa-params}.
    Each row gives the model's count, its test Hits@100 at the variant shown, and where the count comes from.
    Every count but PENCIL's is exact, from a run record, the OGB leaderboard's parameter column as retrieved on 2026-09-09 and 2026-11-07, or the released code instantiated at the command that produced the number.
    PENCIL's is interpolated between its own two figures, which it measures at its $(1, 75)$ configuration rather than ogbl-ppa's $(1, 150)$.
    The configurations of GCN and SAGE released with \citet{heart2023} are the OGB reference architectures, whose leaderboard counts they reproduce to the parameter, at the Hits@100 that paper reports under the original protocol.
    Optimized GAE's leaderboard entry, 295,848,449, carries no convolution weights and scores 73.74, so we count the paper's command instead.
  Link-MoE and NCNC publish no count and are omitted.}
  \label{tab:params}
  \begin{tabular}{lrrp{6.4cm}}
    \toprule
    model              & parameters       & Hits@100 (\%) & source of the count \\
    \midrule
    Vephormer          & 4,420,213        & 84.27   & the run record \\
    PENCIL             & about 13,600,000 & 79.54   & \citet[Table 13]{pencil2026}: 10.2 M at three layers, 27.3 M at
    eight; four by interpolation \\
    GraphGPT           & 2,032,859,200    & 76.55   & OGB leaderboard, entry SMTP \\
    Optimized GAE      & 296,636,417      & 78.41   & the released ogbl-ppa command, counted: a 512-wide embedding per
    vertex, two convolutions, and a five-layer predictor \\
    MPLP+              & 147,794,531      & 65.24   & OGB leaderboard, entry MPLP \\
    SEAL               & 709,122          & 48.80   & OGB leaderboard \\
    SAGE               & 424,449          & 41.02   & the ogbl-ppa command released with \citet{heart2023}, counted; the OGB leaderboard's GraphSAGE entry \\
    GCN                & 278,529          & 29.57   & the ogbl-ppa command released with \citet{heart2023}, counted; the OGB leaderboard's GCN entry \\
    Neo-GNN            & 278,944          & 48.45   & the released ogbl-ppa model (\texttt{main\_ppa.py} defaults), counted: three convolutions, the overlap functions, and a three-layer predictor \\
    LPFormer           & 76,829           & 63.32   & the released ogbl-ppa command, counted, its scoring network included \\
    GAE                & 25,089           & 19.49   & NCN's release at its ogbl-ppa command with the predictor \texttt{cn0}, counted: the parameters its forward reaches, of the 33,538 it builds \\
    NCN                & 33,538           & 61.19   & OGB leaderboard \\
    BUDDY              & 324              & 49.85   & the released ogbl-ppa model, counted \\
    \bottomrule
  \end{tabular}
\end{table}

%% file: tables/cost_ppa.tex
\begin{table}[H]
  \centering
  \footnotesize
  \setlength{\tabcolsep}{2.5pt}
  \caption{The cost of each model on ogbl-ppa, sorted by the operations of a training run.
    \emph{Inference} gives the seconds to score the test set's 6,031,780 candidates through each release's own test path on one RTX 4090, as the mean and standard deviation over two runs, and the floating-point operations of the network to score them.
    SEAL's, PENCIL's, and GraphGPT's seconds are sampled and extrapolated.
    \emph{Training} gives the network's operations for one epoch, the epochs of one run, the operations of the run, the seconds of one epoch on one RTX 4090, and the hours of a run at that rate.
    A run's operations are the epoch's times the epochs, except GraphGPT's, which add its pre-training, and Link-MoE's, which add its experts' training.
    The epoch's seconds are extrapolated from a few minutes of steps, as the mean and standard deviation over two runs.
    Vephormer's epochs are its five seeds' mean, and SAGE, GCN, and MPLP+ train the fewest epochs their releases' early stop allows.
    Link-MoE's training columns, except the operations of a run, are its gate alone, since its experts are 0.998 of its operations and are not timed.}
  \label{tab:cost-ppa}
  \begin{tabular}{lr@{}lrrrrr@{}lr}
    \toprule
                  & \multicolumn{3}{c}{inference}           & \multicolumn{6}{c}{training} \\
    \cmidrule(lr){2-4}\cmidrule(lr){5-10}
    model         & \multicolumn{2}{c}{seconds} & operations & operations & epochs & operations & \multicolumn{2}{c}{seconds} & hours \\
                  & \multicolumn{2}{c}{}        &            & an epoch   &        & a run      & \multicolumn{2}{c}{an epoch} & a run \\
    \midrule
    GraphGPT      & 65,681 & $_{\pm\!515}$  & 6.9e18  & 7.23e19  & 16  & 1.85e21  & does not fit   &                & -- \\
    PENCIL        & 3,345  & $_{\pm\!37}$   & 5.80e16 & 1.21e18  & 15  & 1.81e19  & 28,432 & $_{\pm\!556}$  & 118.5 \\
    Vephormer     & 1,120  & $_{\pm\!16}$   & 7.68e15 & 1.59e17  & 60  & 9.53e18  & 7,646  & $_{\pm\!44}$   & 127.4 \\
    Optimized GAE & 2.0    & $_{\pm\!0.0}$  & 1.34e13 & 1.21e15  & 800 & 9.66e17  & 194    & $_{\pm\!0}$    & 43.2 \\
    Link-MoE      & --             &                & 1.74e15 & 3.14e11  & 500 & 9.20e17  & 2.0    & $_{\pm\!0.0}$  & 0.3 \\
    SAGE          & 6.4    & $_{\pm\!0.0}$  & 1.95e12 & 3.82e14  & 102 & 3.90e16  & 52.3   & $_{\pm\!0.0}$  & 1.5 \\
    GCN           & 6.4    & $_{\pm\!0.0}$  & 1.82e12 & 2.61e14  & 102 & 2.66e16  & 91.8   & $_{\pm\!0.0}$  & 2.6 \\
    LPFormer      & 76.8   & $_{\pm\!0.3}$  & 1.39e13 & 2.84e14  & 75  & 2.13e16  & 480    & $_{\pm\!0}$    & 10.0 \\
    NCNC          & 179    & $_{\pm\!0}$    & 4.98e13 & 4.64e14  & 25  & 1.16e16  & 1,549  & $_{\pm\!0}$    & 10.8 \\
    MPLP+         & 36.1   & $_{\pm\!0.0}$  & 1.14e13 & 4.51e14  & 21  & 9.48e15  & 519    & $_{\pm\!0}$    & 3.0 \\
    Neo-GNN       & 20.8   & $_{\pm\!0.2}$  & 1.82e12 & 8.34e13  & 50  & 4.17e15  & 55.1   & $_{\pm\!0.0}$  & 0.8 \\
    NCN           & 9.1    & $_{\pm\!0.2}$  & 2.38e11 & 1.17e14  & 25  & 2.93e15  & 329    & $_{\pm\!0}$    & 2.3 \\
    GAE           & 9.0    & $_{\pm\!0.1}$  & 1.31e11 & 1.15e14  & 25  & 2.87e15  & 322    & $_{\pm\!0}$    & 2.2 \\
    SEAL          & 4,568  & $_{\pm\!263}$  & 6.46e13 & 6.83e13  & 20  & 1.37e15  & 1,388  & $_{\pm\!0}$    & 7.7 \\
    BUDDY         & 88.1   & $_{\pm\!0.4}$  & 3.29e9  & 6.96e10  & 100 & 6.96e12  & 58.9   & $_{\pm\!0.7}$  & 1.6 \\
    \bottomrule
  \end{tabular}
\end{table}

%% file: tables/cost_graphs.tex
\begin{table}[H]
  \centering
  \footnotesize
  \setlength{\tabcolsep}{3pt}
  \caption{Floating-point operations of each model's network on each graph, in the order of ogbl-ppa's inference.
    Inference is the scoring of the test set as each release runs it.
    Training is one run, its epochs times one epoch's forward and backward passes over its training pairs and negatives, plus GraphGPT's pre-training and Link-MoE's training of its experts.
    A dash is a graph with no released configuration, and Link-MoE's and Optimized GAE's Planetoid cells apply a configuration their authors did not run there.}
  \label{tab:cost-graphs}
  \begin{tabular}{lrrrrrr}
    \toprule
    model         & cora & citeseer & pubmed & ogbl-collab & ogbl-ppa & ogbl-citation2 \\
    \midrule
    \multicolumn{7}{l}{\emph{inference, one test set}} \\
    GraphGPT & -- & -- & -- & -- & 6.9e18 & 6.5e18 \\
    PENCIL & 7.92e14 & 1.1e15 & 1.6e16 & 1.0e15 & 5.80e16 & 1.6e17 \\
    Vephormer & 8.90e13 & 5.00e13 & 1.12e15 & 4.38e13 & 7.68e15 & 3.58e16 \\
    Link-MoE & 3.26e14 & 2.61e14 & 1.70e15 & 6.31e12 & 1.74e15 & 2.28e15 \\
    SEAL & 8.77e13 & 1.08e13 & 1.67e15 & 2.42e12 & 6.46e13 & 7.11e14 \\
    NCNC & 2.02e12 & 1.33e12 & 2.43e13 & 1.86e11 & 4.98e13 & 6.65e13 \\
    LPFormer & 3.93e11 & 2.69e11 & 3.08e12 & 4.32e11 & 1.39e13 & 5.99e12 \\
    Optimized GAE & 1.67e12 & 5.04e11 & 1.18e12 & 2.78e12 & 1.34e13 & 4.70e13 \\
    MPLP+ & -- & -- & -- & 1.31e11 & 1.14e13 & 2.55e13 \\
    SAGE & 1.94e10 & 4.27e10 & 5.99e11 & 1.95e11 & 1.95e12 & 6.31e12 \\
    GCN & 7.14e10 & 3.64e10 & 2.98e11 & 1.20e11 & 1.82e12 & 6.05e12 \\
    Neo-GNN & 7.19e10 & 3.69e10 & 5.93e11 & 1.20e11 & 1.82e12 & 3.15e12 \\
    NCN & 1.43e11 & 1.58e11 & 1.26e12 & 1.67e10 & 2.38e11 & 6.64e13 \\
    GAE & 2.13e9 & 6.43e9 & 8.87e9 & 6.58e9 & 1.31e11 & 1.50e12 \\
    BUDDY & 4.22e11 & 8.94e11 & 1.43e12 & 3.84e11 & 3.29e9 & 4.83e13 \\
    \addlinespace
    \multicolumn{7}{l}{\emph{training, one run}} \\
    GraphGPT & -- & -- & -- & -- & 1.85e21 & 1.12e20 \\
    PENCIL & 1.77e16 & 4.99e16 & 7.44e17 & 4.22e17 & 1.81e19 & 1.64e17 \\
    Vephormer & 6.57e14 & 2.92e14 & 1.03e16 & 9.85e15 & 9.53e18 & 1.77e18 \\
    Link-MoE & 8.92e14 & 7.39e14 & 4.10e15 & 7.48e15 & 9.20e17 & 2.36e17 \\
    SEAL & 2.77e14 & 3.49e13 & 4.45e15 & 3.77e14 & 1.37e15 & 7.92e14 \\
    NCNC & 5.28e12 & 6.94e12 & 1.89e14 & 3.19e14 & 1.16e16 & 9.01e15 \\
    LPFormer & 2.09e13 & 1.78e13 & 1.41e14 & 2.22e15 & 2.13e16 & 2.14e16 \\
    Optimized GAE & 4.11e13 & 1.25e13 & 5.44e13 & 1.16e17 & 9.66e17 & 4.39e17 \\
    MPLP+ & -- & -- & -- & 2.59e14 & 9.48e15 & 4.20e15 \\
    SAGE & 1.90e12 & 9.27e12 & 1.05e14 & 1.05e15 & 3.90e16 & 4.19e16 \\
    GCN & 2.22e12 & 4.73e12 & 3.57e13 & 6.37e14 & 2.66e16 & 2.40e16 \\
    Neo-GNN & 4.72e12 & 9.94e12 & 1.08e14 & 4.97e15 & 4.17e15 & 3.45e15 \\
    NCN & 3.24e12 & 5.08e12 & 1.07e14 & 8.24e13 & 2.93e15 & 8.87e15 \\
    GAE & 1.03e12 & 2.16e12 & 3.72e13 & 3.18e13 & 2.87e15 & 3.47e15 \\
    BUDDY & 2.58e12 & 5.47e12 & 8.74e12 & 1.28e15 & 6.96e12 & 3.05e16 \\
    \bottomrule
  \end{tabular}
\end{table}

%% file: tables/cost.tex
\begin{table}[H]
  \centering
  \small
  \caption{The cost of the encodings in one training run, Vephormer without attributes on ogbl-ppa at seed 0 on four RTX PRO 6000 GPUs.
    The times come from the run's phase timer.
    The first three rows are every pass that reads a walk probability, and the remaining setup, loading the data and building the model, takes 120 seconds.
  The propagation from the endpoints inside each of the first and third rows takes 152 seconds.
  The 46.4 million pairs of the first row are the training positives, the evaluation pairs of both OGB's protocol and HeaRT's, and a sample of 0.1 million that fits the standardization.}
  \label{tab:cost}
  \begin{tabular}{lr}
    \toprule
    phase                                                                                     & seconds \\
    \midrule
    exact walk probabilities of the 46.4 M evaluation and training-positive pairs, to depth 3 & 248 \\
    walks on the whole graph                                                                  & 167 \\
    exact walk probabilities of the 21.2 M training negatives, to depth 3                     & 226 \\
    \midrule
    one training epoch, median of 54                                                          & 1221 \\
    one evaluation tick, median                                                               & 467 \\
    the run                                                                                   & 91410 \\
    \bottomrule
  \end{tabular}
\end{table}

%% file: tables/cost_one_pair.tex
\begin{table}[H]
  \centering
  \small
  \caption{The operations of each model's network to score one ogbl-ppa pair alone, counted as in Table~\ref{tab:cost-ppa} and sorted by the last column.
    The operations per pair are means over the test set's candidates.}
  \label{tab:cost-one-pair}
  \begin{tabular}{lrrr}
    \toprule
                  & \multicolumn{3}{c}{operations} \\
    \cmidrule(lr){2-4}
    model         & once for the graph & per pair & to score one pair \\
    \midrule
    Link-MoE      & 1.43e12            & 2.88e8   & 1.43e12           \\
    Optimized GAE & 6.92e11            & 2.10e6   & 6.92e11           \\
    GraphGPT      & 0                  & 3.74e11  & 3.74e11           \\
    SAGE          & 3.61e11            & 2.63e5   & 3.61e11           \\
    MPLP+         & 2.83e11            & 2.79e5   & 2.83e11           \\
    Neo-GNN       & 2.36e11            & 2.63e5   & 2.36e11           \\
    GCN           & 2.34e11            & 2.63e5   & 2.34e11           \\
    NCNC          & 3.07e10            & 8.25e6   & 3.07e10           \\
    NCN           & 3.07e10            & 3.44e4   & 3.07e10           \\
    GAE           & 3.07e10            & 1.66e4   & 3.07e10           \\
    LPFormer      & 3.02e10            & 1.37e6   & 3.03e10           \\
    PENCIL        & 0                  & 4.95e9   & 4.95e9            \\
    Vephormer     & 0                  & 1.27e9   & 1.27e9            \\
    SEAL          & 0                  & 1.07e7   & 1.07e7            \\
    BUDDY         & 0                  & 5.46e2   & 5.46e2            \\
    \bottomrule
  \end{tabular}
\end{table}

%% file: sections/appendix_architecture.tex
\section{Architecture and training choices}
\label{app:architecture}

This appendix gives the architecture and the training objective of the model of Section~\ref{sec:model}, which are standard choices rather than contributions.
Table~\ref{tab:settings} gives the width, depth, heads, and every other hyperparameter of each graph's reported configuration (Appendix~\ref{app:runs}).

\paragraph{The input layer.}
Each token class, the vertices and the edges, has its own learned class embedding and its own linear projection of the token's encodings, and a token's input is their sum.
Before the projection, each coordinate of the encodings is standardized by its mean and standard deviation, estimated on a sample of up to 50,000 training positives and as many drawn non-edges.
Where a dataset's vertices carry attributes, a vertex token adds its attribute embedding, which normalizes the vertex's attribute row by layer normalization and then projects it linearly.
An edge token with endpoints $a$ and $b$ adds a linear projection of the concatenation of $x_a + x_b$, $x_a \odot x_b$, and $|x_a - x_b|$, where $x_a$ and $x_b$ are the endpoints' attribute embeddings.
Each of the three terms is symmetric in the endpoints, so the edge token's input does not depend on their order.
Every projection is shared by all tokens of its class, so the query's endpoints and edge read through the same projections as the context tokens.

\paragraph{The trunk.}
The trunk is a stack of pre-norm transformer blocks.
Each block adds to its input a multi-head attention sublayer and then a feed-forward sublayer, each applied to the RMS-normalized hidden state and followed by dropout.
The feed-forward sublayer is gated, mapping a hidden state $h$ to $W_{\mathrm{down}}\bigl(\mathrm{SiLU}(W_{\mathrm{gate}} h) \odot W_{\mathrm{up}} h\bigr)$.
Attention is unmasked within each query's tokens, and no token attends to another query's.
A batch is one list of every query's tokens, which a variable-length attention kernel cuts into the queries' token sets.
Thus, a batch costs the sum of its token sets' sizes rather than the largest size times the number of queries.

\paragraph{The head.}
The score is a linear map of the query-edge token's final hidden state after RMS normalization.

\paragraph{The losses.}
Training reads the training positives beside non-edges drawn from the training graph, one for each positive (Table~\ref{tab:settings}).
Write $s$ for the scores of one micro-batch, the rows one process reads in one forward pass, and $\mathcal{Y}^{+}$ and $\mathcal{Y}^{-}$ for its positive and negative rows.
On every graph but ogbl-collab, training minimizes the binary cross-entropy
\[
  -\frac{1}{|\mathcal{Y}^{+}|+|\mathcal{Y}^{-}|}\Bigl(\sum_{i \in \mathcal{Y}^{+}} \log \sigma(s_i) + \sum_{j \in \mathcal{Y}^{-}} \log\bigl(1 - \sigma(s_j)\bigr)\Bigr).
\]
On ogbl-collab it minimizes the logistic pairwise loss, which compares every positive of a micro-batch with every negative of it,
\[
  \frac{1}{|\mathcal{Y}^{+}|\,|\mathcal{Y}^{-}|} \sum_{i \in \mathcal{Y}^{+}} \sum_{j \in \mathcal{Y}^{-}} \log\bigl(1 + e^{s_j - s_i}\bigr).
\]

%% file: sections/appendix_earlier_walk_heuristics.tex
\section{Earlier formulations of heuristics through walks}
\label{app:prior-heuristics}

This appendix places Proposition~\ref{prop:heuristics} and Theorem~\ref{thm:transformer} among earlier work that expresses the heuristics through walks, so that a reader can see which parts are classical and which are particular to the incidence tokens.

\paragraph{Classical identities.}
The connection between walk probabilities and local heuristics predates their use as positional encodings.
\citet[Sections~5--6]{zhou2009local} introduce the resource-allocation score and use the local-path score $A^2+\epsilon A^3$ to distinguish pairs tied by the common-neighbor count.
Later, \citet[Eq.~(8)]{liu2010localwalk} explicitly identify RA with a degree-scaled two-step random walk.
For our simple undirected graph, the same algebra gives
\begin{equation}
  \mathrm{CN}(u,v)=(A^2)_{uv},\qquad
  \mathrm{RA}(u,v)=(AD^{-1}A)_{uv}=d_u(P^2)_{uv}.
  \label{eq:classical-heuristics}
\end{equation}
More generally, extending $f$ by zero at degrees zero and one, $h_f(u,v)=(A\operatorname{diag}(f(d_x))A)_{uv}$ for distinct endpoints.
These matrix identities are the background to Proposition~\ref{prop:heuristics}.
On $G^+$, inserting the query leaves the common neighbors and their degrees unchanged, so the RA identity becomes the ratio of the query-edge token's two returns.
The proposition adds the vertex and incident-edge formulas under the token coverage and the endpoint ordering that the model uses.

\paragraph{Earlier learned formulations.}
WalkPool learns transition probabilities and reads their powers as node-, link-, and graph-level features \citep[Section~3.2]{walkpool2022}.
HL-GNN gives a formulation through products of differently normalized adjacency matrices, with CN and RA as special cases \citep[Table~2 and Proposition~3.1]{hlgnn2024}.
MPLP derives unbiased estimators of CN and of higher-order connectivity from random node signatures, and rescales their norms by degree for weighted counts \citep[Theorems~3.2--3.3 and Section~4.1]{mplp2024}.
PENCIL proves a corresponding estimation result for its adjacency-row input and evaluates learned heuristic regression \citep[Section~3.3 and Proposition~4.5]{pencil2026}.
Therefore, we claim as new neither the neural recovery of the heuristics nor the use of walks to generalize them.
What we add is a sufficient token coverage, closed-form functions of the exact corrected incidence encodings, and their realization by a variable-length unmasked transformer without supplied vertex identifiers or token counts.

\paragraph{Which random-walk representation?}
Vertex self-returns alone do not give these guarantees.
Every vertex of an eight-cycle has the same self-return sequence at every depth, yet pairs at distance two have one common neighbor and pairs at distance three have none.
Therefore, our input includes relative walk probabilities and edge returns.
Distance encoding and GRIT already establish the use and the expressivity of relative walk probabilities \citep{distance-encoding,pmlr-v202-ma23c}.
Thus, Theorem~\ref{thm:transformer} concerns computing the heuristics from our incidence tokens, not recovering them from any encoding called RWPE.
Likewise, Proposition~\ref{prop:strict} gives a degree-matched separation from the whole family $h_f$ on $G^{+}$, a special case of the established distinction between two- and three-step structure.